\documentclass[10pt,twocolumn,letterpaper]{article}

\usepackage[pagenumbers]{cvpr} 
\usepackage[table]{xcolor}
\usepackage{booktabs}
\usepackage{multirow}
\usepackage{colortbl}
\usepackage{placeins}

\usepackage{cuted} 
\usepackage[most]{tcolorbox} 
\usepackage{soul}
\usepackage{subcaption}
\usepackage{currfile} 
\usepackage{capt-of}
\usepackage{caption} 

\makeatletter
\renewcommand\paragraph{%
  \@startsection{paragraph}{4}{\z@}%
  {0pt}
  {-1em}
  {\normalfont\normalsize\bfseries}%
}
\makeatother

\definecolor{cvprblue}{rgb}{0.21,0.49,0.74}
\usepackage[breaklinks,colorlinks,allcolors=cvprblue]{hyperref}

\def\confName{CVPR}
\def\confYear{2027}

\title{Lost in the Sauce of Clutter: An Overlooked Gap\\
in Multi-Modal Object Detection}

\author{
    Jiasheng Shi$^{1}$ \qquad
    Andrew Lu$^{2}$ \qquad
    Bharath Hariharan$^{1}$ \\
    $^{1}$Cornell University \qquad
    $^{2}$University of Pennsylvania
}

\newcommand{\datasetname}{\texttt{Lost in the Sauce}}

\begin{document}
\raggedbottom

\maketitle

\setlength{\stripsep}{-2pt}
\begin{strip}
\centering
\includegraphics[width=\textwidth]{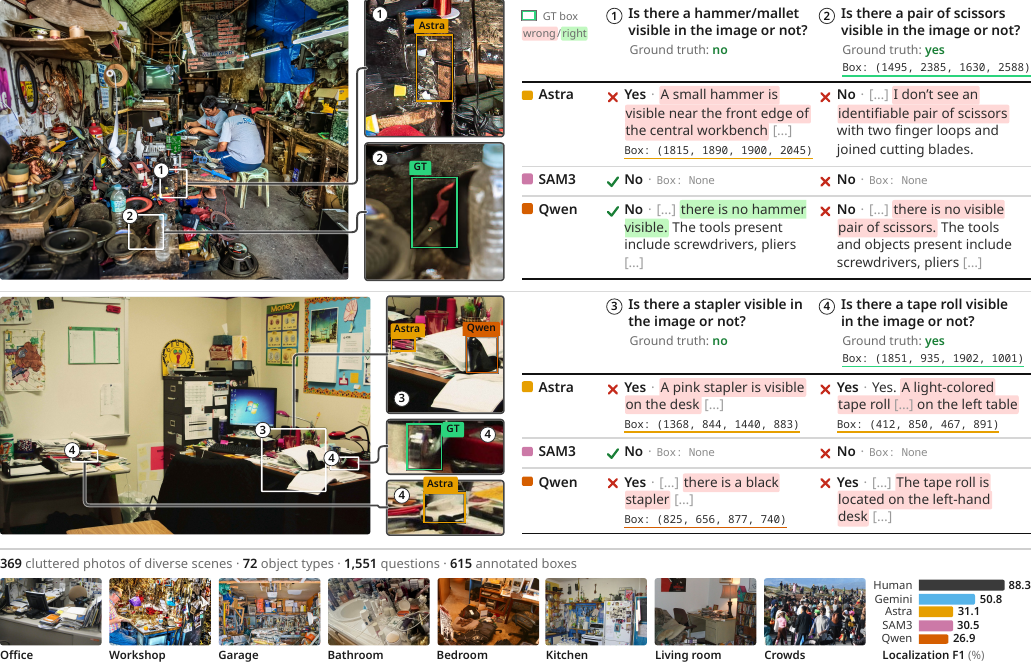}
\captionsetup{hypcap=false}
\captionof{figure}{\datasetname{} exposes an overlooked weakness in the best VLMs and object detectors: their difficulty recognizing and localizing objects in heavily cluttered scenes.}
\label{fig:teaser}
\captionsetup{hypcap=true}
\end{strip}

\begin{abstract}

Finding a specific object in a heavily cluttered scene can be difficult, even for humans. However, humans succeed at this challenging task, while the top vision-language models (VLMs) and object-detector models fall far behind. We introduce \datasetname\footnote{The idiom "lost in the sauce" refers to becoming overwhelmed, confused, or disoriented by a complex situation or an excess of information.}, a benchmark of 1,551 image--object question pairs from 369 heavily cluttered real-world images across 14 scene  types. Each question asks whether an object is present and, if so, where it is located in the image. We deliberately include objects that are expected but absent, as well as objects that are present in unexpected places, stress-testing both hallucinations and missed detections. Our results show that humans (88.26\% F1) way outperform the strongest models -- Gemini 4 Carbon High Thinking (50.76\% F1), GPT-6 Astra High Thinking (31.14\% F1), Qwen3.5-9B (26.85\% F1), and SAM3 (30.52\% F1). This reveals a significant gap in visual search capabilities of these models in cluttered scenes, where models get “lost in the sauce” of clutter.

To better understand these failures, we investigate how the vision encoders of VLMs and object detectors represent the same object under different surrounding clutter. We find that removing clutter substantially reduces object-feature variation across these encoders, with reductions ranging from 27.9\% to 78.5\%. In contrast, DINOv3 shows the smallest reduction at only 21.9\%, indicating that its object features are much less dependent on surrounding clutter. These findings suggest that clutter-sensitive visual representations may contribute to the missed detections and hallucinations observed in our benchmark. More importantly, they highlight DINOv3 as a promising foundation for building VLMs that can recognize and locate objects more reliably in heavily cluttered scenes. Our benchmark is publicly available at
\href{https://huggingface.co/datasets/JiashengShi/Lost-in-the-Sauce-of-Clutter}{Dataset on Hugging Face}.

\end{abstract}

\begin{figure*}[!t]
    \centering
    \includegraphics[width=0.95\textwidth]
        {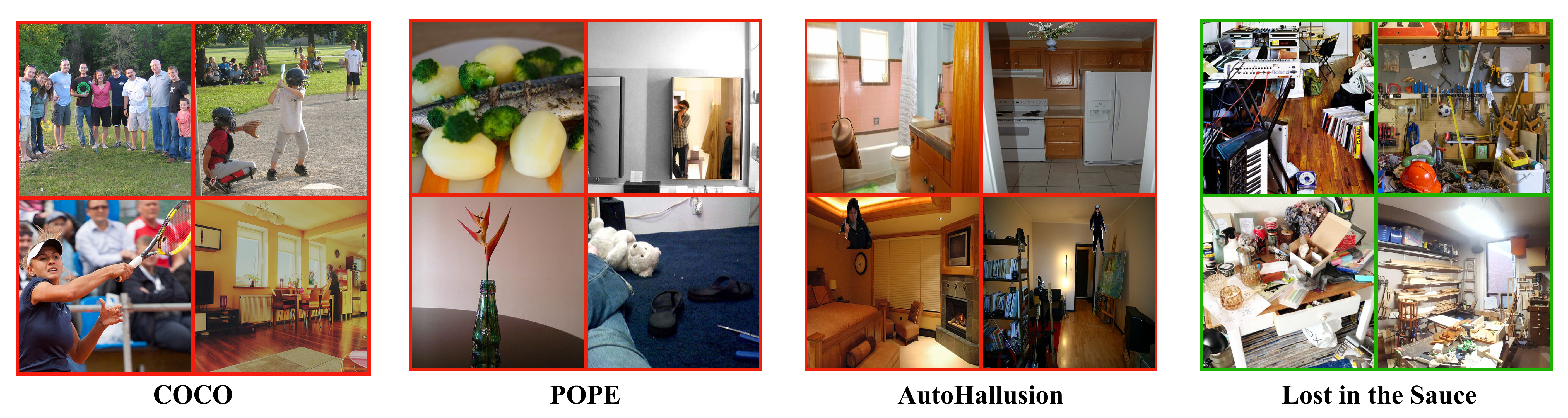}
    \caption{Randomly chosen examples from
        COCO 2017~\cite{coco}, POPE~\cite{pope},
        AutoHallusion~\cite{autohallusion},
        and \datasetname{}, showing clear
        distinctions in clutter level.}
    \label{fig:dataset_comparison}
\end{figure*}

\section{Introduction}
\label{sec:intro}
A common human experience is trying to find a set of keys in a cluttered table, or trying to find a hammer in a disorganized toolshed.
Unlike \emph{pre-attentive} vision, where salient objects pop out rapidly, visual search is difficult, tedious, and can require a serial scan~\cite{visualsearch}.
One would hope that given all the advances in recognition over the past decades, modern  recognition systems would be able to solve this task. 
The question is, do they? Can modern recognition systems detect objects in extremely cluttered scenes?

Interestingly, computer vision systems are rarely evaluated on images with significant clutter.
Standard object detection datasets like COCO~\cite{coco} have uncluttered images, and in fact mark cluttered image regions as ``crowded", considering these as ``don't care" regions for detector evaluation.
VQA benchmarks built on these datasets inherit this limitation.
Classical benchmarks made this design decision to avoid penalizing models for missing tiny slivers of objects hiding behind significant occlusion, but as recognition systems have matured, this decision must be revisited.

While small object detection has been studied recently, cluttered environments offer bigger challenges than small environments alone.
In particular, we identify two distinct dimensions of worst-case scenario difficulty: (1) visual complexity, where extreme clutter, high object density, and small or occluded objects make it difficult to locate objects, and (2) context-induced expectations, where statistical correlations between the queried object and the surrounding scene lead to expectations of object presence / absence that get violated in practice.

To test recognition systems under these challenges, we introduce \datasetname{}, a benchmark that combines extreme visual clutter with hallucination-inducing object queries. Our benchmark consists of 1,551 image-object pairs made from densely cluttered real-world scenes, where models must determine whether a queried object is present and, if so, localize it. We consider two types of hallucination-inducing queries: (1) commonly correlated objects, where an object is absent but is normally expected in the scene, such as a lamp in a bedroom with no lamp, and (2) contextually conflicting objects, where an object is present but appears in an unexpected setting, such as a sponge in a bedroom. The first type tests whether models hallucinate objects based on what they expect to see, while the second tests whether models overlook objects that do not fit the scene. By combining extreme visual clutter with hallucination-inducing object queries, \datasetname{} tests two challenges simultaneously: (1) determining whether an object is actually present despite misleading contextual expectations, and (2) accurately locating that object among dozens of competing objects if it is present. Unlike existing benchmarks that primarily focus on one of these challenges, \datasetname{} evaluates whether models can overcome both.

As shown in Fig.~\ref{fig:dataset_comparison} 
, \datasetname{} evaluates models under much higher levels of clutter than prior benchmarks. Even the strongest models struggle dramatically: Gemini 4 Carbon~\cite{gemini4carbon}, the best-performing model, gets only 50.76\% F1, compared to 88.26\% for humans. GPT-6 Astra~\cite{gpt6astra} frequently hallucinates absent objects, getting only 31.14\% localization F1, while the open-source VLM Qwen3.5-9B~\cite{qwen35} gets 26.85\% F1. Even specialized object detectors such as SAM3~\cite{sam3} perform poorly, achieving just 30.52\% F1. These diverse failures reveal a fundamental weakness in current vision models: despite their strong performance on existing benchmarks, they struggle to reliably find objects in heavily cluttered scenes.

\section{Related Work}
\label{sec:relatedwork}

Existing benchmarks and datasets handle these two dimensions separately. The first dimension, visual complexity, is mainly shown in specialized object detection datasets and remote sensing datasets. Standard object detection datasets such as COCO~\cite{coco}, LVIS~\cite{lvis}, and OpenImages~\cite{openimages}, contain diverse everyday scenes and provide large-scale annotations for evaluating and training object recognition. However, these dataset images are generally well manicured and do not capture real world clutter. Other benchmarks, like DOTA~\cite{dota}, xView~\cite{xview}, and CrowdHuman~\cite{crowdhuman} evaluate object detection in high-resolution aerial imagery or crowds, where targets are often small, densely distributed, and difficult to distinguish from their surroundings. Similarly, remote sensing visual question answering benchmarks such as RSVQA~\cite{rsvqa} and LRS-VQA~\cite{lrsvqa} evaluate models on questions about complex satellite imagery, like presence and number of small objects distributed across large scenes. These datasets highlight the challenge of recognizing small objects in high-resolution images, but the difficulty is mainly in accurately localizing objects that are expected to be present, instead of determining object presence and localization despite misleading contextual associations.

The second dimension, context-induced expectations, is studied through object hallucinations in vision-language models (VLMs). POPE~\cite{pope}, RePOPE~\cite{repope}, and AMBER-Existence~\cite{amber} evaluate object presence through binary questions, including cases involving plausible but absent objects. DASH-B~\cite{dash} targets challenging real-world images that induce false object detections, while AutoHallusion~\cite{autohallusion} generates hallucination-inducing scenes through object insertion and removal. HallusionBench~\cite{hallusionbench} examines failures arising from language priors and visual illusions, whereas ROPE~\cite{rope} evaluates the simultaneous recognition of multiple visually referenced objects. These benchmarks and datasets show how models can over-rely on contextual expectations instead of grounding their predictions in what is in the image. However, the images are well manicured, with limited occlusions, and not cluttered. Consequently, these benchmarks do not fully capture worst case scenarios where models overcome misleading contextual associations and locate objects in visually difficult evidence.

\section{Methods}
\label{sec:methods}

\subsection{Benchmark Construction}
\datasetname{} contains 1,551 image--object pairs drawn from 369 unique images with 459 positive questions
(object present) and 1,092 negative questions
(object absent). Each pair asks whether a particular object is present in an image and, if present, where it is located. The images cover 14 types of cluttered real-world scenes:
kitchens, living rooms, bedrooms, garages, workshops,
offices, desks, music rooms, bathrooms, Halloween
trick-or-treating scenes, ice hockey rinks, car interiors,
classrooms, and locker rooms. We use two types of queries: \emph{commonly correlated objects}, which are expected in a scene but may be absent, and \emph{contextually conflicting objects}, which may be present even though they are unusual for that scene. We also present a balanced subset of \datasetname{} consisting of 886 image--object pairs, with 443 positive questions and 443 negative questions. The subset is balanced both globally and at the object level, ensuring that each queried object has an equal number of positive and negative examples. More benchmark examples are in
(\cref{sec:dataset_examples}). 

\paragraph{Image collection and filtering.}
We collected images from Flickr using searches such as ``messy kitchen'' and ``cluttered garage.'' We then used Qwen3-VL-8B-Instruct~\cite{qwen3vl} to filter out images that did not match their search query, were synthetic, or were too low-resolution. We required a resolution of at least $500\times500$ pixels; the average image resolution in the final benchmark is $1448\times1057$ pixels. To favor densely cluttered scenes, we also asked Qwen3-VL-8B-Instruct to estimate the number of objects in each image and discarded the bottom half of the resulting distribution. In practice, the excluded images generally contained fewer than 50 objects. This filtering pipeline resulted in 5,733 unique Flickr images across all 14 scene types. The image-filtering prompt is in 
(\cref{sec:supp_image_filtering}).

\paragraph{Object-query selection.}
For each of the 14 scene types, we defined a set of objects commonly associated with that setting. For example, queries for offices include computer mouses, headphones, staplers, glasses, etc. We use these lists to test whether models can distinguish objects that are actually visible from those that are merely expected. We also include contextually conflicting objects to test whether models can identify objects in unexpected settings. Table~\ref{tab:object_distribution} gives the distribution of queried objects, including the long tail of less frequently queried objects.

\begin{table}[t]
\centering
\scriptsize
\setlength{\tabcolsep}{2.5pt}
\resizebox{\columnwidth}{!}{%
\begin{tabular}{@{}lr@{\hspace{0.7em}}lr@{\hspace{0.7em}}lr@{}}
\toprule
\textbf{Object} & \textbf{\# Questions} &
\textbf{Object} & \textbf{\# Questions} &
\textbf{Object} & \textbf{\# Questions} \\
\midrule
scissors & 142 & wineglass & 33 & eyedrops & 4 \\
glasses/goggles & 85 & tape roll & 29 & soda can & 4 \\
saw & 78 & shovel & 20 & sticky notes & 4 \\
compact disc/CD & 64 & watering can & 19 & toothbrush & 4 \\
hammer/mallet & 55 & candle & 18 & axe & 2 \\
sponge & 52 & game controller & 17 & basketball & 2 \\
drill & 50 & plant pot & 16 & caulk tube & 2 \\
bike helmet & 46 & clamp & 10 & Eiffel Tower & 2 \\
mannequin & 46 & hockey puck & 10 & fire extinguisher & 2 \\
spoon/utensil & 46 & measuring tape & 10 & funnel & 2 \\
stapler & 46 & screw driver & 10 & hair brush & 2 \\
highlighter & 44 & toothpaste & 10 & jar & 2 \\
wrench & 43 & trash/recycle bin & 10 & rake & 2 \\
paintbrush & 42 & cell phone & 8 & ram skull & 2 \\
gloves & 41 & ear muffs & 8 & razor & 2 \\
headphones & 40 & Jack-o'-lantern & 8 & rubber band & 2 \\
tape dispenser & 40 & mug & 8 & skull & 2 \\
computer mouse & 39 & amp/speaker & 6 & speaker & 2 \\
pliers & 39 & clock & 6 & teddy bear & 2 \\
fan & 38 & pen/pencil & 6 & thermometer & 2 \\
fork & 37 & box cutter & 4 & tire & 2 \\
TV remote & 35 & broom & 4 & tongs & 2 \\
water bottle & 35 & calculator & 4 & unicorn & 2 \\
knife & 34 & dish soap & 4 & witch hat & 2 \\
\midrule
\multicolumn{5}{r}{\textbf{Total}} & \textbf{1,551} \\
\bottomrule
\end{tabular}%
}
\caption{Distribution of 72 object types across
all 1,551 unique image--object pairs in \datasetname{}.}
\label{tab:object_distribution}
\end{table}

\subsection{Ground-Truth Annotation}
All ground-truth labels were obtained from human annotations. We constructed the benchmark in two stages: an initial set of 418 image--object pairs annotated directly by the authors, followed by 1,133 additional pairs assembled through a semi-automated pipeline, annotated by qualified crowdworkers, and verified by the authors.

\paragraph{Stage 1: Manually curated pairs.}
For the 418 pairs, the authors examined images and selected queries for commonly correlated objects and contextually conflicting objects. We maintained an exact 50/50 split between positive questions and negative questions, while also balancing the selection across queried object types. The authors and volunteers checked the ground-truth annotations over multiple rounds. This stage also established the object-query list used for the second stage.

\paragraph{Stage 2: Semi-automated Labelling.}
We used Codex 5.6 Sol High to search the remaining 5,733 Qwen-filtered images, using examples from each scene type in the first stage to select scenes with comparable clutter levels (see \cref{sec:supp_scene_selection} for the prompt). This produced 1,052 total candidate images, with the number of images varying across scene types. We applied the corresponding list of commonly correlated objects to each image, giving candidate image--object pairs. To exclude easy pairs, we ran SAM3~\cite{sam3} with a confidence threshold of 0.6 and removed any candidate pair where SAM3 returned at least one bounding box. The remaining pairs were grouped into batches of 20 images and sent to Prolific~\cite{prolific} for paid human annotation.

\begin{table*}[!t]
\centering
\small
\setlength{\tabcolsep}{4pt}

\resizebox{\textwidth}{!}{%
\begin{tabular}{llccccc}
\toprule
\textbf{Category} & \textbf{Model} &
\textbf{Pos. Acc.} &
\textbf{Neg. Acc.} &
\textbf{Loc. Prec.} &
\textbf{Loc. Rec.} &
\textbf{Loc. F1} \\
\midrule
\rowcolor{blue!5}
Human & & 87.2 & 96.68 & 88.62 & 87.90 &
\shortstack{\textbf{88.26} \\ \scriptsize{(95\% CI: 83.88--92.64)}} \\
\midrule

\multirow{2}{*}{Proprietary Models}
& GPT-6 Astra (High Thinking)~\cite{gpt6astra}
& 98.26 & 24.08 & 23.70 & 45.37 & 31.14 \\
& Gemini 4 Carbon (High Thinking)~\cite{gemini4carbon}
& 74.95 & 87.36 & 47.52 & 54.47 & \underline{50.76} \\
\midrule

\multirow{8}{*}{VLM}
& Qwen3-VL-8B-Instruct~\cite{qwen3vl}
& 68.63 & 73.26& 23.73 & 26.67 & 25.11 \\
& Qwen3-VL-8B-Thinking~\cite{qwen3vl}
& 35.73 & 91.67 & 35.07 & 15.28 & 21.29 \\
& Qwen3.5-9B~\cite{qwen35}
& 42.48 & 92.03 & 43.01 & 19.51 & 26.85\\
& Qwen3.8-27B~\cite{qwen38}
& 71.68 & 69.23 & 21.98 & 29.27 & 25.10 \\
& LLaVA-OneVision-2-8B-Instruct~\cite{LLaVAov2}
& 99.35 & 8.61 & 5.26 & 16.26 & 7.95 \\
& InternVL3.5-8B-Thinking~\cite{internvl35}
& 63.62 & 61.72 & 2.33 & 3.90 & 2.91 \\
& nvidia/EGM-8B~\cite{egm}
& 76.91 & 48.99 & 2.50 & 4.72 & 3.27 \\
& GLM-4.1V-9B-Thinking~\cite{glm45v}
& 21.35 & 94.96 & 41.03 & 10.41 & 16.60 \\
\midrule

\multirow{2}{*}{Visual Agents}
& Thyme-RL-7B~\cite{thyme}
& 86.27 & 36.81 & 8.10 & 19.35 & 11.42 \\
& AdaptVision-7B~\cite{adaptvision}
& 51.85 & 72.62 & 2.48 & 0.98 & 1.40 \\
\midrule

\multirow{4}{*}{Detector}
& SAM3 (1008) ~\cite{sam3}
& 36.17 & 94.69 & 34.07 & 27.64 & 30.52 \\
& YOLOE-26x (1280) ~\cite{yolo26}
& 32.90 & 89.65 & 25.51 & 20.33 & 22.62 \\
& Detic + CenterNet2 + R50 (1536)~\cite{detic,centernet2,resnet}
& 41.61 & 84.98 & 22.55 & 22.11 & 22.33 \\
& Detic + CenterNet2 + Swin-B-FPN (2816)~\cite{detic,centernet2,swin,fpn}
& 37.91 & 92.31 & 38.19 & 24.72 & 30.01 \\

\bottomrule
\end{tabular}%
}
\caption{Performance on the full \datasetname{} benchmark
(1,551 image--object pairs). We report positive and negative
accuracy for object presence/absence predictions, and
precision, recall, and F1 for bounding-box localization.
Human localization F1 is averaged across five participants,
with a 95\% confidence interval computed using a
participant-level $t$-interval. Detector results are reported using the configurations
that maximize localization F1 over the tested input
resolutions, confidence thresholds, and NMS settings,
where applicable.
\textbf{Bold} and \underline{underlined} show the
highest and second-highest localization F1, respectively.
Inference settings and detector configurations are detailed in
\cref{sec:supp_inference_settings,sec:supp_detector_tuning}.}
\label{tab:real_world_bench_eval}
\end{table*}

\subsection{Crowdworker Screening and Quality Control}
\paragraph{Annotator screening.}
Before collecting the additional labels, we administered a 45-minute diagnostic to 210 randomly recruited Prolific respondents. It contained 20 difficult image--object pairs from the initial set: the 10 hardest positive cases and the 10 hardest negative cases, chosen to cover a wide range of object names and scene types. Only respondents who scored 80\% or higher qualified for further annotation; 23 met this threshold.

\paragraph{Annotation assignments.}
We used diagnostic performance to account for differences in annotators' strengths across objects and scene types. For example if an annotator got all of the scissor and glasses questions correct, they would be prioritized to label office- and desk-related questions, not the garage-related questions. Each task batch contained 20 images, with approximately 5--12 queried objects per image. We budgeted one minute for every 2.5 image--object pairs, resulting in annotation sessions lasting 40--90 minutes depending on the scene type and number of queries. Each task batch session was completed by three different respondents to reduce the impact of missed objects and annotator disagreement. In total, the second stage comprised eight sessions involving 16 unique annotators. Diagnostic and annotation instructions, along with the
annotation interface, are provided in the supplement
(\cref{sec:human_evaluation_instructions}).

\paragraph{Inter-annotator agreement.}
For negative responses, agreement requires all three annotators per task batch to mark the object as absent. For positive responses, all annotators must provide bounding boxes for the same common instance with IoU $\geq 0.5$. Under this criterion, 872 of 1,133 pairs (76.9\%) got unanimous agreement, with 814 unanimous negatives and 58 positives with matching bounding boxes. Of the remaining 261 pairs, 216 involved disagreement on object presence, while 45 had unanimous positive responses but insufficient bounding-box overlap. Aggregated by scene type, agreement ranged from 67.3\% for kitchens to 81.0\% for workshops.

\paragraph{Final verification.}
The authors manually reviewed all annotations for the 1,133 Prolific image-object pairs, primarily to remove false positives and poorly localized bounding boxes. If there were multiple valid bounding boxes for the same
physical object, the largest one was retained as ground
truth. Bounding boxes for distinct object instances were
preserved. Because verifying a proposed label is significantly faster and less mentally taxing than searching an image from scratch, reviewing all 1,133 pairs took approximately four hours for each author. Apart from the crowdworker annotations and this final review, the candidate-selection and task-preparation pipeline was automated.

\paragraph{Annotation cost.}
We spent approximately \$1,300 on the diagnostic to identify qualified annotators and \$350 on annotating the additional 1,133 pairs. The latter corresponds to approximately \$0.30 per image--object pair for the annotation stage alone, excluding the one-time screening cost. More budget and more time would allow us to extend to label questions for the remaining 1,052 - 160 = 892 images. Assuming an average of 7-8 object questions per image, this would increase the total number of labelled cluttered images to (892 $\times$ 7.5) + 1,551 = 8,241 (image, question) pairs, costing \$2,007 more than what we have already spent.

\section{Evaluation}

\paragraph{Evaluation protocol.}
We evaluate humans and models on the full \datasetname{}
benchmark, shown in Table~\ref{tab:real_world_bench_eval}. We report positive accuracy (Pos. Acc.) and negative accuracy (Neg. Acc.), which
measure how often models correctly identify an object
as present or absent. 

For localization, predicted boxes are greedily matched
to ground-truth boxes, with each ground-truth box
matched at most once. A match is accepted if IoU
$\geq 0.4$, or if at least 70\% of the predicted box
lies inside the ground-truth box and its area is at
least 10\% of the ground-truth box's area. We use
this generous criterion because some models produce
very tight boxes that correctly locate an object
despite having low IoU. The 10\% minimum prevents tiny predictions from
being counted as correct. Near-duplicate predictions
(IoU $\geq 0.9$) are removed. Unmatched predictions
and ground-truth boxes count as false positives (FP)
and false negatives (FN), respectively. Further details on evaluation metrics and output handling
are provided in \cref{sec:evaluation_protocol}.

\paragraph{Human evaluation.}
We recruited five participants with varied backgrounds:
three undergraduate engineering students, one
accountant, and one computer science professor.
Participants completed the full evaluation in multiple sessions
of approximately 90 minutes over 9 days, totaling 128 participant-hours. Despite the difficulty of searching densely cluttered scenes, human annotators achieved 88.26\% mean localization
F1, demonstrating that the benchmark is challenging but doable for humans.

\paragraph{Model inference and detector tuning.}
We use model-specific prompts and decoding settings:
greedy decoding for Qwen3-VL, Qwen3.5, Qwen3.8-27B, and LLaVA;
sampling for GLM, InternVL3.5, and EGM; and high
reasoning modes for proprietary models. Visual agents
use their respective inference workflows. Given the
prevalence of small objects in our benchmark, we evaluate
detectors across a wide range of input resolutions,
confidence thresholds, and NMS settings, where applicable,
and report the configuration maximizing localization F1
on \datasetname{}. Prompts, inference configs, and detector hyperparameter sweeps are provided in
\cref{sec:supp_inference_settings,sec:supp_detector_tuning}.

\paragraph{Overall results.}
Table~\ref{tab:real_world_bench_eval} reveals a large
human--model gap: the best model, Gemini 4 Carbon,
achieves only 50.76\% localization F1, 37.49 points
below humans (88.26\%). Models fail in different
ways: GPT-6 Astra and LLaVA both hallucinate absent object very heavily, both with 99\% positive accuracy and very low negative accuracy, though Astra's bounding box localization is much better than LLaVA's. Qwen3.5 and GLM tend
to miss objects by overly predicting absence. InternVL3.5, EGM, and the agentic AdaptVision have reasonable presence/absence accuracy
but almost no successful localization (2.91\%, 
3.27\%, and 1.4\% F1). Interestingly, Qwen3VL-8B with thinking does worse than the instruct version, mainly because it overthinks and second guesses its initial predictions based on the output logs. The strongest detectors, SAM3 and Detic Swin-B, outperform all evaluated open-weight VLMs in localization F1, though their configurations were optimized specifically for this benchmark.

\begin{figure}[!htbp]
    \centering
    \includegraphics[width=\columnwidth]
          {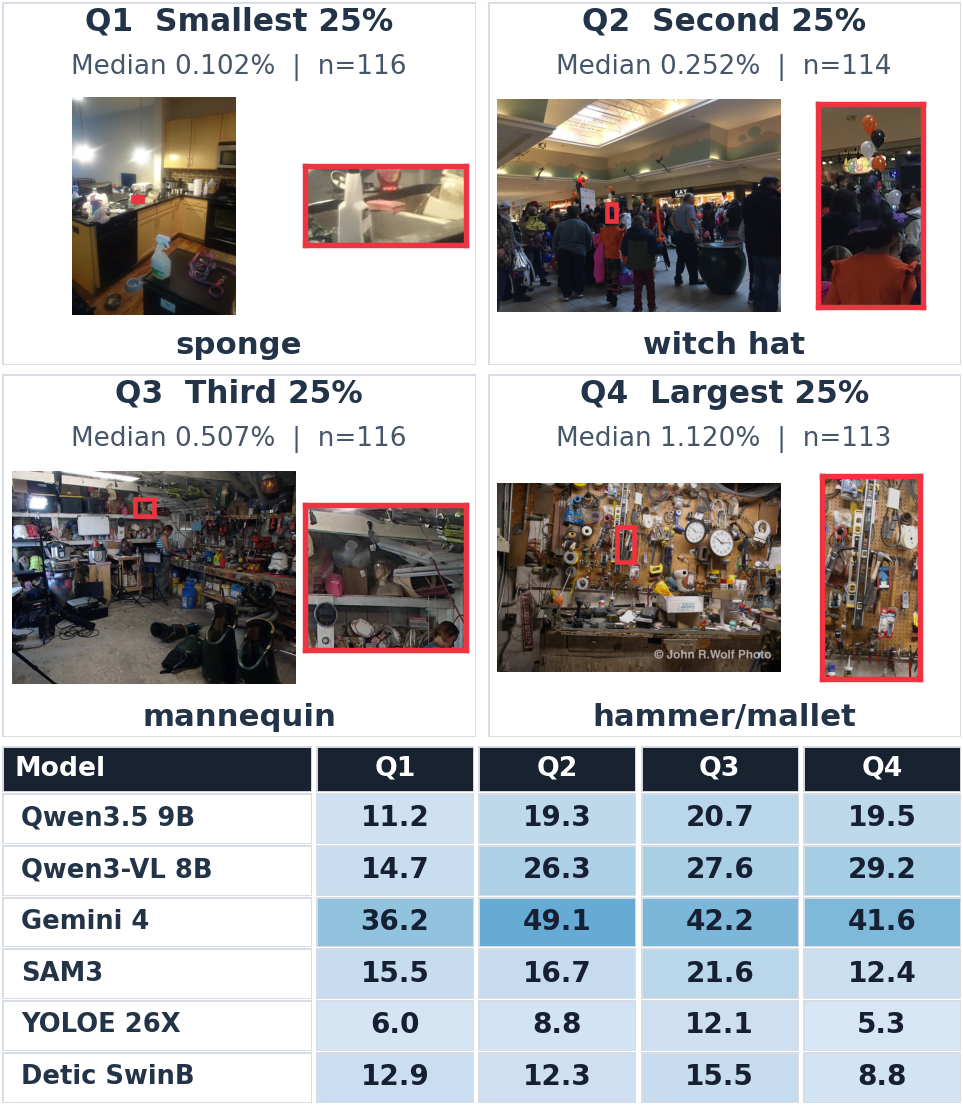}
\caption{\textbf{Localization accuracy by object size.}
Positive questions are divided into four quartiles based on
ground-truth bounding-box area relative to image area.
For each quartile, ``Median'' denotes the median percentage
of image area occupied by the ground-truth box, and $n$
denotes the number of image--object pairs. The blue heatmap reports localization accuracy (\%). Red boxes are padded for visualization only, not evaluation.}
    \label{fig:localization_by_object_size}
\end{figure}

Figure~\ref{fig:localization_by_object_size} shows
how localization failures cannot be explained by object size alone. 
All three VLMs struggle most with the smallest objects, but
accuracy does not consistently improve with size.
Qwen3-VL performs best on the largest quartile,
while Qwen3.5 peaks in the third and Gemini in the
second. Surprisingly, all three detectors also peak
in the third quartile and perform worse on the
largest objects. This decline is not simply a result of the paper's bounding-box evaluation: detectors frequently fail to identify the target altogether or localize unrelated regions. These results
suggest that object size alone cannot explain
localization failures, with surrounding clutter likely contributing to the
difficulty.

\section{Experiments}

\begin{figure*}[!t]
    \centering
    \includegraphics[width=0.9\textwidth]
        {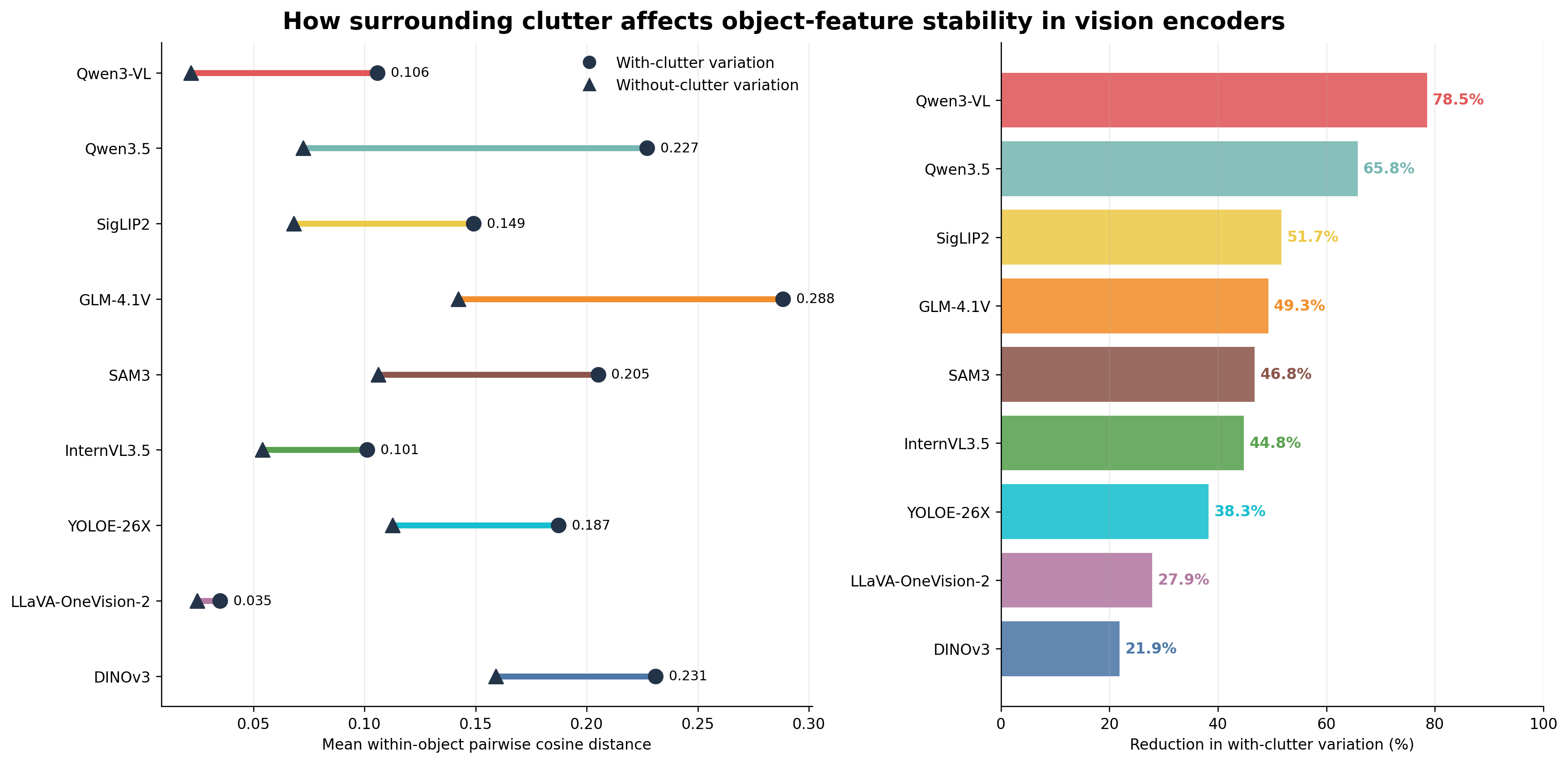}
\caption{\textbf{Effect of surrounding clutter on crop-to-crop object-feature variation.}
\textbf{Left:} Circles show the average \textbf{with-clutter variation} across 125 objects; triangles show the average \textbf{without-clutter variation}. Variation is measured using mean pairwise cosine distance between the same object's features across different crops (lower means more consistent features). \textbf{Right:} Percentage reduction in mean pairwise
cosine distance after replacing surrounding clutter with
white, computed separately for each object and then
averaged across objects. A larger reduction means the encoder's object features become more consistent when clutter is removed.}
    \label{fig:rawcosine}
\end{figure*}

\begin{figure}[!htbp]
    \centering
    \captionsetup{skip=4pt}

\includegraphics[width=0.48\columnwidth]{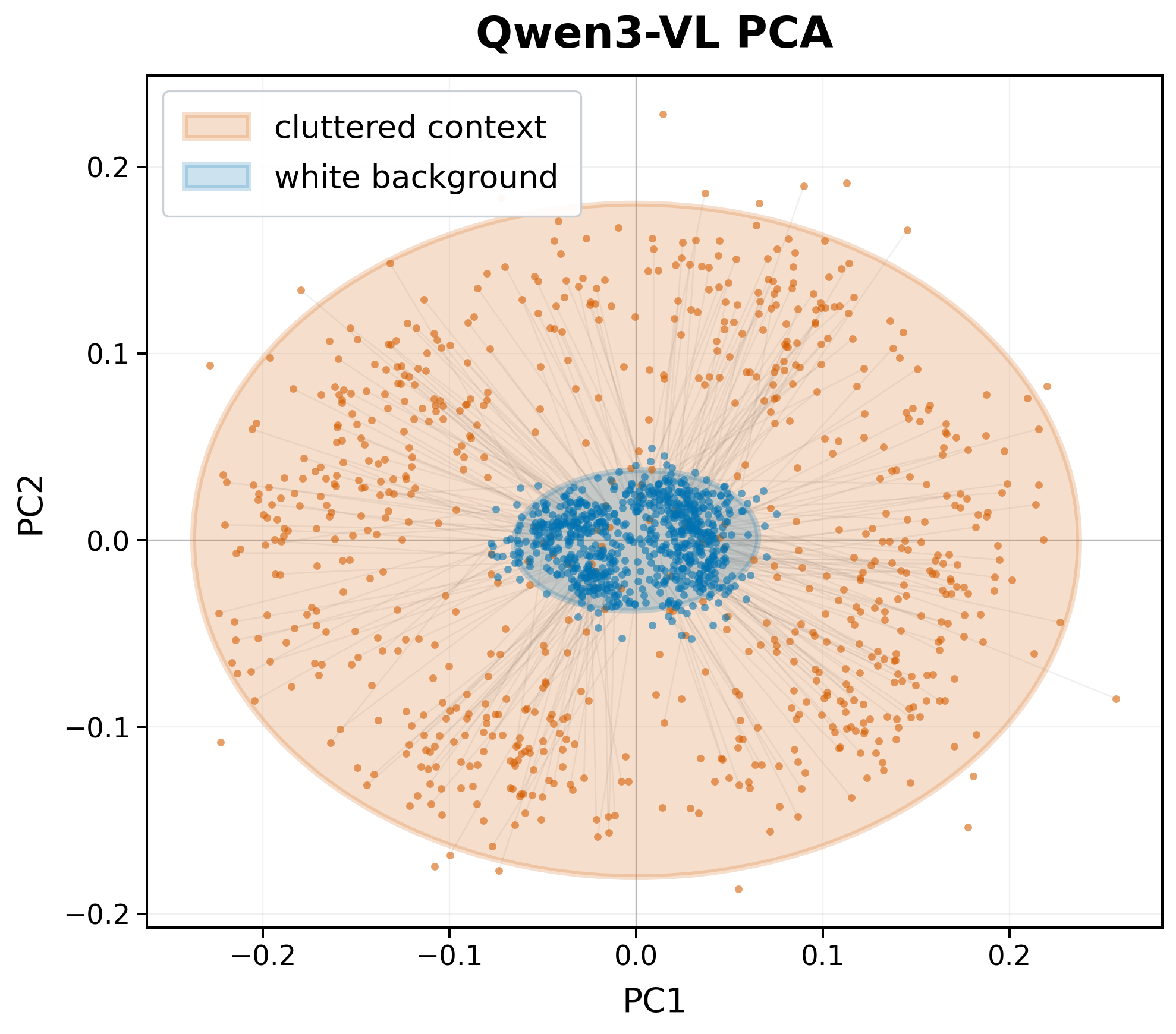}\hfill
\includegraphics[width=0.48\columnwidth]{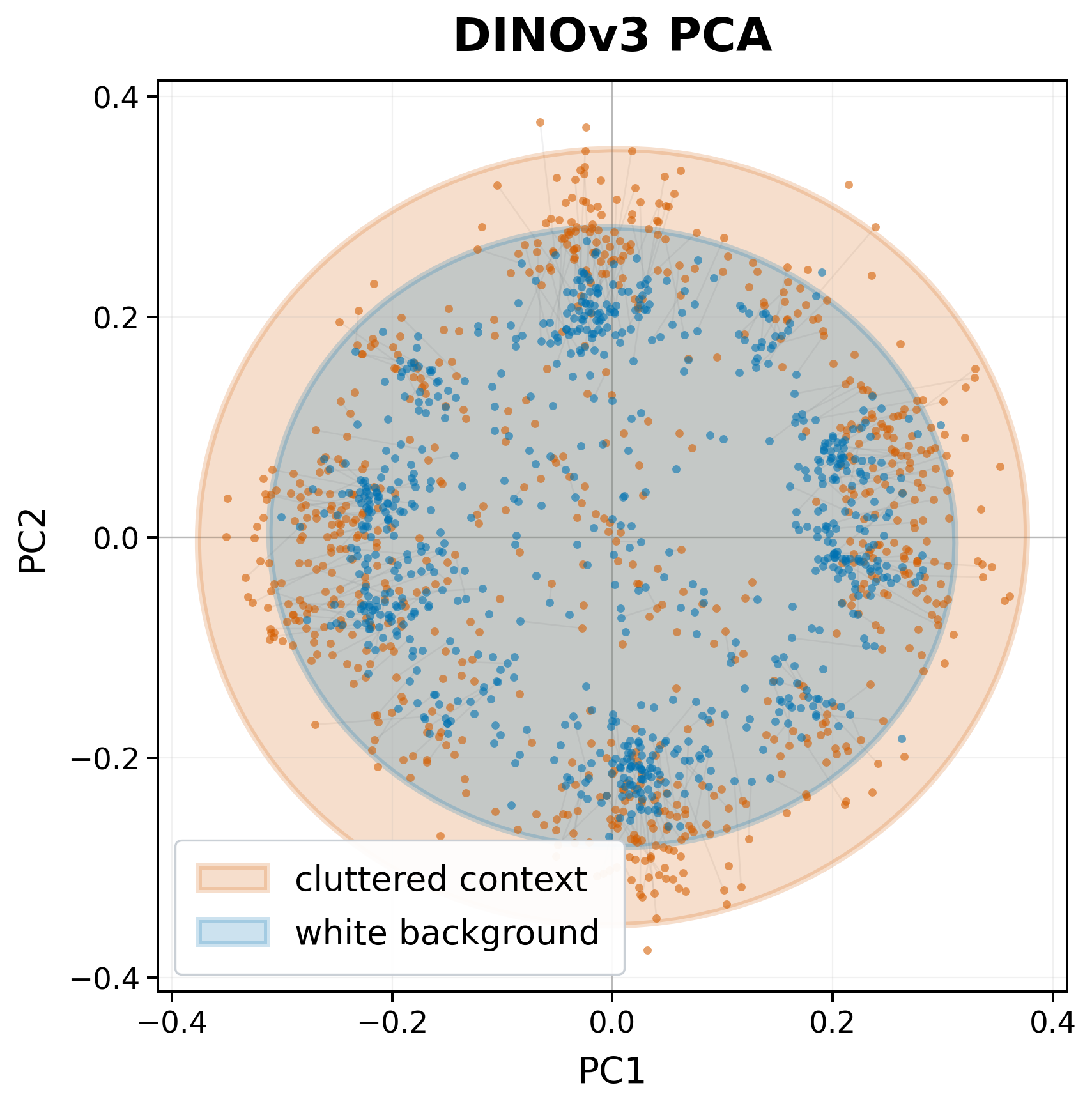}
\caption{\textbf{PCA of crop-to-crop object-feature variation.}
Each point represents one crop's object feature after removing
the mean feature direction for that object under the same
background condition. PCA is fitted jointly across both
conditions, independently for each encoder. Shaded ellipses
show two-standard-deviation covariance ellipses.
Removing clutter substantially reduces feature variation for
Qwen3-VL, but less so for DINOv3.}

    \label{fig:pca_comparison}
\end{figure}

To understand how the vision encoders of the different evaluated VLMs in Table~\ref{tab:real_world_bench_eval} behave in the heavy clutter found in \datasetname{}, we want to see whether the encoders give the same object similar features when the object's surrounding context changes. Ideally, a hammer should still have a similar representation whether it appears near other tools on a table, by itself on the floor, or alone on a white background. However, we hypothesize that the surrounding clutter can significantly change the vision encoder's representation of the object, even when the object itself has not changed.

\begin{figure}[!htb]
    \centering
    \includegraphics[
        width=\columnwidth,
        height=0.48\textheight,
        keepaspectratio
    ]{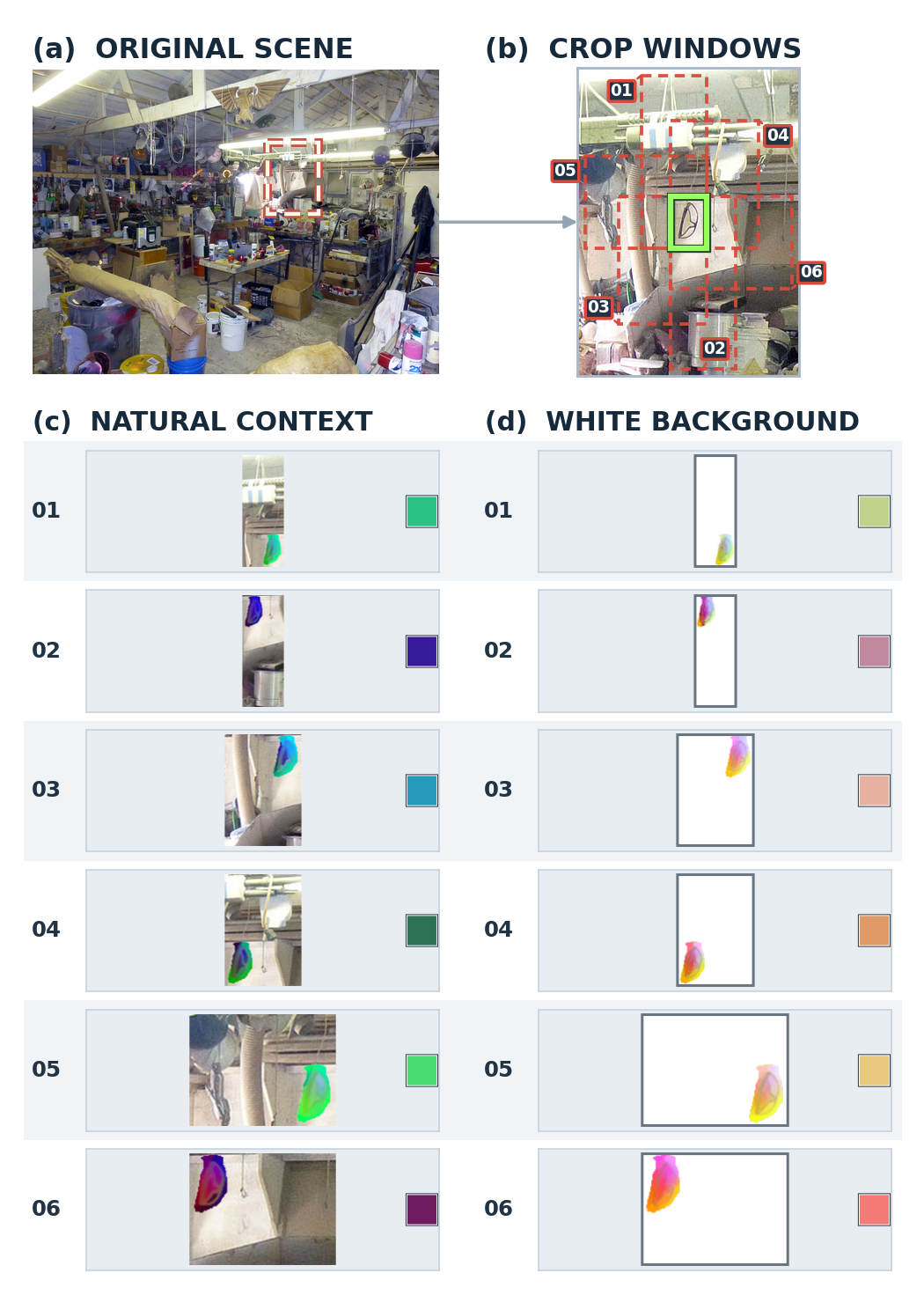}
    \caption{\textbf{Crop selection and M-space visualizations.}
   (a) Original scene; (b) six crop windows containing the target; (c–d) object features under natural and white backgrounds. Colors represent M-space object features projected to RGB via UMAP, using a shared mapping across the 12 crops. Squares show the mean object feature color.}
    \label{fig:mspace}
\end{figure}

To test this, we start with a single ground-truth object and make six different crops of its image (Figure~\ref{fig:mspace}, part b). Every crop contains the same entire object, but each includes a different view of the surrounding clutter. We pass each crop separately through a vision encoder, which produces a spatial map of visual features. Since we care about the features of the \textit{object} rather than the entire crop, we first prompt SAM3 with the ground-truth bounding box to generate an object segmentation mask. For each crop, we resize the corresponding portion of this mask to match the encoder's spatial feature map, allowing us to identify and weight the visual tokens belonging to the object. We then L2-normalize these tokens, compute their mask-weighted mean, and normalize the resulting vector. This gives us six object feature vectors from the image encoder, each extracted from a crop with different surrounding clutter.

The first question is simple: \emph{how much do those six vectors disagree?} We compare every pair of crops using cosine distance, and with six crops, there are 15 distinct pairs, so averaging their 15 distances gives one score for that object. We call this the \textbf{with-clutter variation}. A low score means the encoder represents the object with similar features across crops; a high score means the encoder representation of the object changes substantially across the crops.

But this score alone does not tell us whether the differences come from the clutter: different encoders have different absolute distance scales. We therefore repeat the exact same experiment but now with the clutter removed: using the same object mask and the same six crop windows, we keep only the object pixels and replace everything around them with white. We feed these white-background crops through the same encoder, extract the object's features again, and average the 15 pairwise cosine distances. This second score is the object's \textbf{without-clutter variation}: how much the encoder's representation of the object still changes across crops when the surrounding clutter is removed.

We compute both \textbf{with-clutter variation} and \textbf{without-clutter variation} for 125 objects from \datasetname{} and repeat the procedure across different vision encoders. In Figure~\ref{fig:rawcosine} (left), each circle shows the average \textbf{with-clutter variation} for the 125 objects, and each triangle shows the average \textbf{without-clutter variation}. 

Finally, for each object, we subtract its \textbf{without-clutter variation} from its \textbf{with-clutter variation}, then divide by the with-clutter variation to calculate the percentage reduction. We average these percentages over all 125 objects (Figure~\ref{fig:rawcosine}, right). A large percent reduction means the encoder's segmented object representations become much more consistent without surrounding clutter in the crops, indicating that varying crop views of surrounding clutter causes the encoder's representation of the object to be unstable and not very consistent. A small percent reduction means the encoder's segmented object representations are not changed much by removing surrounding clutter in the crops. Details of segmentation masks, crop selection, feature pooling, and scoring are provided in
\crefrange{sec:supp_object_masks}{sec:supp_raw_cosine_scores}.

Figure~\ref{fig:rawcosine} (right) shows that removing clutter significantly reduces object-feature variation for the vision encoders of several evaluated VLMs and object detectors. Replacing white backgrounds with blurred backgrounds
yields similar trends (\cref{sec:supp_ablations}).
For Qwen3-VL, over three-quarters of the measured crop-to-crop variation disappears when the surrounding clutter is replaced with white. In other words, even though the target object is unchanged, its encoded features depend a lot on which other cluttered scene content is visible. The PCA visualization in Figure~\ref{fig:pca_comparison} reinforces this finding: Qwen3-VL's object features become much more tightly grouped on white backgrounds, especially compared to DINOv3 (see \cref{sec:supp_pca_method} for the PCA procedure and
\cref{sec:supp_visualizations} for more encoder visualizations, showing a similar pattern).

The large average percent reductions in Figure~\ref{fig:rawcosine} (right) reveal a VLM and detector model encoder-side source of instability: even when the target object remains unchanged, its visual representations vary significantly depending on the surrounding clutter. This sensitivity gives a plausible contributing factor to why cluttered scenes can lead to missed objects or hallucinated descriptions in \datasetname{}. The sensitivity may make it harder for downstream multimodal decisions to consistently distinguish the target from nearby distractors, contributing to missed detections and localization failures in heavily cluttered scenes. It may also increase reliance on scene contextual cues when the visual evidence for an object is ambiguous, contributing to hallucinations of expected-but-absent objects. 

LLaVA-OneVision-2 is an exception, showing only a 27.9\% reduction in feature variation. However, its already very low cosine distances (0.035) and poor localization performance (7.95\% F1) suggest that this reflects weak object-discriminative features instead of robustness to clutter.

DINOv3~\cite{dinov3} is a revealing contrast compared to the other encoders, because removing clutter reduces its variation by only 21.9\%, yet it still has substantial inter-crop variation even on white backgrounds in Figure~\ref{fig:pca_comparison}. The representations are therefore not simply invariant to cropping; instead, much of the remaining variation comes from something other than surrounding clutter. To investigate this residual variation, we visualize DINOv3's segmented object-token features using M-space~\cite{mspace} (Figure~\ref{fig:mspace}), a nonlinear dimensionality-reduction method that learns a compact representation while preserving multi-scale spectral structure. For each object, we jointly fit M-space on the object tokens from all 12 crops (six with clutter, six with white backgrounds), reducing them to 30 dimensions before applying UMAP~\cite{umap} to get three-dimensional RGB colors. This shared embedding lets colors to be compared across both conditions for the same object; each colored square is the mean color of its object features. Details of the M-space and UMAP visualization procedure
are provided in \cref{sec:supp_mspace_method}.

DINOv3's remaining feature variation appears to depend on the object's position within the crop, even when surrounding clutter is removed. Figure~\ref{fig:mspace} shows this pattern using the same pair of glasses across six different crops. With the original cluttered backgrounds (Figure~\ref{fig:mspace}c), crops where the glasses appear near the bottom (01, 04, 05) produce mostly green feature colors, while crops where the glasses appear near the top (02, 03, 06) produce more blue and purple colors. Importantly, this positional pattern persists after replacing the backgrounds with white (Figure~\ref{fig:mspace}d) with additional examples shown in \cref{sec:supp_visualizations}. The glasses near the top now appear mostly pink or purple, while those near the bottom appear green, yellow, or orange. Because these differences remain even without surrounding clutter, they suggest that the residual variation in DINOv3's features is related to the object's position within the crop. This interpretation is consistent with INSID3~\cite{cuttano2026insid3}, which independently identified a positional bias in DINOv3 features. Together, these observations help explain why DINOv3 retains substantial variation across crops despite being much less sensitive to surrounding clutter than the evaluated VLM and object-detector encoders.

\section{Conclusion}

We introduce \datasetname{}, a benchmark that exposes a significant gap between human and model performance in detecting and localizing objects in heavily cluttered scenes. Despite advances in vision-language models and object detectors, the strongest models achieve only 50.76\% localization F1, compared to 88.26\% for humans.

To investigate this gap, we examine how vision encoders represent the same object under different surrounding clutter. We find that removing clutter substantially reduces object-feature variation for evaluated encoders, suggesting that their representations depend strongly on surrounding context even when the target object remains unchanged. DINOv3 provides an important contrast: its representations are comparatively insensitive to clutter, with much of the remaining variation appearing related to the object's position within the crop. These results identify clutter-sensitive visual representations as a plausible contributor to missed detections and hallucinations in complex scenes. Our analysis suggests an important direction for future work: developing vision-language models with more clutter-robust object representations. In particular, evaluating VLMs built around DINOv3 could help determine whether its reduced sensitivity to surrounding clutter translates into more reliable object recognition and localization.

\clearpage

{
    \small
    \bibliographystyle{ieeenat_fullname}
    \bibliography{main}
}

\clearpage
\maketitlesupplementary

\section{Image Filtering and Candidate Selection Prompts}
\label{sec:construction_prompts}

We provide the prompts associated with image screening and the
scene-matched candidate selection described in \cref{sec:methods}.

\subsection{Qwen Candidate-Image Filtering Prompt}
\label{sec:supp_image_filtering}

Each candidate image from Flickr was evaluated using Qwen3-VL-8B-Instruct to verify that it was a real-world photograph, matched the requested scene type, and was of sufficient visual quality. Images were additionally required to have a resolution of at least 500 × 500 pixels. For suitable images, the model estimated the number of visible objects. We ranked the images according to their estimated object counts and discarded the bottom half of the resulting distribution. In practice, the excluded images generally contained fewer than 50 objects.

\begin{quote}
\footnotesize
\ttfamily
\raggedright
You are deciding whether this image is suitable for a dataset for
recognition of objects in HEAVILY CLUTTERED scenes.

Output yes only if ALL of the following are satisfied:

- It is a real-world photograph. It is not AI-generated, synthetic, rendered,
anime, an illustration, a video-game image, or otherwise artificial.

- It is clear enough for object recognition. Some blur is acceptable, but
output no if it is excessively blurry, severely low-resolution, or the
objects cannot be recognized reliably.

- The photograph must specifically show a messy or HEAVILY CLUTTERED [SCENE TYPE]. It is not enough for the image to be cluttered in general: the depicted setting must clearly match the requested scene type. This is the most important point. 

If any of these requirements are not satisfied, output "no".

Otherwise, estimate the total number of distinct visible objects in the image. Count individual object instances, including small and partially occluded objects that can be reliably distinguished.
Return only the estimated number of objects as an integer.

\end{quote}

\subsection{Stage 2: Reference-Matched Scene Selection}
\label{sec:supp_scene_selection}

For the semi-automated candidate-selection stage, Codex was
guided by accepted and rejected examples from the existing manually
curated set. The process was carried out \emph{separately for each of
the 14 scene types}. Each run used
scene-specific examples and the corresponding folder of remaining
Qwen-filtered images. The following is the prompt; bracketed image names and folder names are placeholders, not
recovered file paths.

\begin{quote}
\footnotesize
\ttfamily
\raggedright
We are selecting real-world photographs for a benchmark of heavily
cluttered scenes. In this pass, consider only the scene category
[SCENE TYPE].

In our existing, manually curated set, images
[ACCEPTED-01.jpg], [ACCEPTED-02.jpg], [ACCEPTED-03.jpg], [ACCEPTED-04.jpg], and [ACCEPTED-05.jpg]
are sufficiently cluttered and are amazing examples of the desired level
of visual complexity. In contrast, images [REJECTED-01.jpg],
[REJECTED-02.jpg], [REJECTED-03.jpg], [REJECTED-04.jpg], and [REJECTED-05.jpg] are not cluttered enough
for inclusion.

Now inspect the remaining images in [SCENE FOLDER] and divide them into suitable and unsuitable groups based on their similarity to the provided reference examples. Images assigned to the suitable group should closely
match the clutter level of the accepted reference images. Images assigned to the
unsuitable group should resemble the rejected reference images in terms
of their lower clutter levels. 
Additionally, reject any image that does not show the specified
scene type, is too blurry, or is a synthetic/artificial image.

Return a csv file of the filenames of the images and a label of whether or not they are suitable/unsuitable.
\end{quote}

\section{Additional Evaluation Details}
\label{sec:additional_evaluation}

\subsection{VLM \& Visual Agent Inference Settings and Prompts}
\label{sec:supp_inference_settings}

We use model-specific generation settings rather than applying
a uniform decoding configuration across models. All VLMs receive
the same image and object-presence question, together with a
shared instruction requesting visual evidence, individual
bounding boxes for every visible target instance, and an
explicit binary answer. Visual agents additionally receive
their respective tool-use instructions.

\paragraph{Greedy decoding.}
The following models use deterministic generation
(\texttt{do\_sample=False}):

\begin{itemize}
    \item \textbf{Qwen3-VL-8B-Instruct:}
    1024 maximum new tokens.
    \item \textbf{Qwen3-VL-8B-Thinking:}
    1536 maximum new tokens, using the dedicated
    Thinking checkpoint.
    \item \textbf{Qwen3.5-9B:}
    1024 maximum new tokens.
    \item \textbf{Qwen3.8-27B:}
    1024 maximum new tokens.
    \item \textbf{LLaVA-OneVision-2-8B-Instruct:}
    1024 maximum new tokens.
\end{itemize}

For these models, no additional sampling temperature,
top-$p$, or top-$k$ values are specified in the inference
script. Generation uses each model's pretrained
processor and chat template.

\paragraph{Sampling.}
For models using stochastic decoding, we follow
model-specific generation configurations:

\begin{itemize}
    \item \textbf{GLM-4.1V-9B-Thinking:}
    Sampling with temperature $T=0.8$,
    top-$p=0.6$, and top-$k=2$.
    Inference is done with an 8192-token limit.

    \item \textbf{EGM-8B:}
    Sampling with $T=0.6$, top-$p=0.95$,
    and a maximum of 8192 new tokens.
    These settings follow the model's grounding
    inference configuration.

    \item \textbf{InternVL3.5-8B-Thinking:}
    Sampling with $T=0.6$ and a maximum of
    4096 new tokens. Dynamic image preprocessing
    uses at most six $448\times448$ image tiles.
    Thinking mode is activated through an
    additional system instruction requiring
    reasoning inside \verb|<think>| and
    \verb|</think>| tags, followed by a
    standalone final answer.
\end{itemize}

\paragraph{Proprietary models.}
\textbf{GPT-6 Astra} is evaluated through the
Codex CLI using model identifier
\texttt{gpt-6-astra} and
\texttt{model\_reasoning\_effort="high"}.
Each question is submitted independently with
its corresponding image, using an ephemeral
session and read-only sandbox. No explicit
maximum output-token limit or execution timeout
is imposed.

\textbf{Gemini 4 Carbon} is evaluated through
the Google GenAI API using model identifier
\texttt{gemini-4-carbon} and
\texttt{thinking\_level="high"}.
Images are transmitted as image bytes together
with the shared text prompt. No explicit maximum
output-token limit is specified. The API request
timeout is configured as 10,000 seconds.

Both proprietary backends permit up to two
request attempts, with a five-second delay
between unsuccessful attempts.

\paragraph{Evaluation prompts.}
For all VLMs, we use the same object-specific
\texttt{[question]} taken from the benchmark CSV, followed
by an identical instruction requesting descriptions,
bounding boxes, and a binary answer. \texttt{[question]} is typically phrased as ``Is there a [object] visible
in the image or not?'' Wording is adjusted for
grammatical correctness, such as ``Is there a pair
of gloves visible in the image or not?'' or ``Are there utensils visible in the image or not?''

The complete shared user prompt is reproduced
below:

\begin{quote}
\footnotesize
\ttfamily
\raggedright
[question]

\medskip

Describe what you see in the image and the visual
evidence supporting your answer.
If one or more instances of the object are present,
provide a separate bounding box for every visible
instance. Do not combine multiple instances into
one box. Use one line per instance in this format:

\medskip

Bounding box 1: (x\_min, y\_min, x\_max, y\_max)

Bounding box 2: (x\_min, y\_min, x\_max, y\_max)

\medskip

Continue numbering if additional instances are
visible. If exactly one instance is visible,
output only Bounding box 1.
If the object is absent, output Bounding box: None.
End with Final: Yes or Final: No.
\end{quote}

The requested bounding-box coordinates follow
$(x_{\min},y_{\min},x_{\max},y_{\max})$ in the
original image's pixel coordinate system.
Models are asked to output a separate box for
each visible instance rather than a single
box enclosing multiple objects. The visual agents receive
the shared prompt embedded within their
model-specific interaction templates.

\paragraph{Visual agent inference.}
We evaluate Thyme-RL-7B and AdaptVision-7B
using their respective tool-based inference
protocols. Both use greedy decoding with
a maximum of 2048 newly generated tokens per
generation step.

\textbf{Thyme-RL-7B.}
Thyme is evaluated using its official iterative
Python-execution workflow, with at most five
generation/tool iterations per question.
The model receives a system instruction
beginning with:

\begin{quote}
\footnotesize
You are a helpful assistant.

Solve the following problem step by step, and
optionally write Python code for image manipulation
to enhance your reasoning process. The Python code
will be executed by an external sandbox, and the
processed image or result (wrapped in
\verb|<sandbox_output></sandbox_output>|)
can be returned to aid your reasoning and
help you arrive at the final answer.

All Python code snippets must be wrapped in
\verb|<code>| and \verb|</code>|.
At the end of the code, print the path of the
processed image or the result for further
processing in the sandbox.
\end{quote}

The user message includes the original image,
the shared benchmark prompt, the image's file
path and dimensions, and an additional output
format instruction requiring:

\begin{quote}
\footnotesize
\ttfamily
\raggedright
\detokenize{<think>}Your detailed reasoning and
any code go here.\detokenize{</think>}

\detokenize{<answer>}Your final answer, including
bounding-box lines and the terminal Final: Yes/No
line, goes here.\detokenize{</answer>}
\end{quote}

When the model generates a Python code block,
the code is executed using the official Thyme
sandbox. Generated images, execution results,
or errors are returned within
\verb|<sandbox_output>| tags for subsequent
reasoning. Generation terminates when a valid
\verb|<answer>| response is obtained or the
five-iteration limit is reached. Each generation
uses greedy decoding, and stops upon producing
\verb|</code>| or \verb|</answer>|.

\textbf{AdaptVision-7B.}
AdaptVision uses a coarse-to-fine visual
inspection protocol with at most two
generation rounds per question.
Its initial global image is downsampled
by a factor of two before model-specific
resizing. The agent may request an additional
high-resolution image crop through the tool
\texttt{request\_local\_region}.

The tool accepts four integer bounding-box
coordinates, \texttt{bbox\_2d}, corresponding
to $(x_1,y_1,x_2,y_2)$ in the displayed
global image. The system instruction specifies
that requests must use a
\verb|<tool_call>| block containing a JSON
object with the function name and arguments.

The user instruction is:

\begin{quote}
\footnotesize
Answer the question based on the image provided.

You must conduct reasoning within
\verb|<think>| and \verb|</think>|
first in each reasoning step.
You may call ONE function tool per step.
Place the function tool within
\verb|<tool_call>| and
\verb|</tool_call>| at the end of the step.
Once you confirm your final answer,
place it inside \verb|<answer>| and
\verb|</answer>|.

Here is the image and question:

\texttt{[shared benchmark prompt]}
\end{quote}

If a crop is requested, its coordinates are
mapped back to the original image, and the
corresponding region is extracted at higher
resolution and returned to the model.
The returned crop is resized with a maximum
pixel budget of $3840\times3840$.
The agent is instructed to examine the crop
alongside the original image before producing
its final answer.

\subsection{Object Detector Hyperparameter Tuning}
\label{sec:supp_detector_tuning}

We select configurations maximizing
micro-averaged bounding-box localization F1
on the \datasetname{} benchmark.

\paragraph{Confidence-threshold sweep.}
For each detector configuration, we first
collect detections using a low confidence
floor of 0.001 for YOLOE-26x and 0.10 for
SAM3 and Detic. We retain bounding-box
coordinates and confidence scores so that
candidate thresholds can be evaluated without
repeating model inference.

Rather than using a fixed, coarse threshold
grid, we sweep the distinct confidence scores
observed in the predictions. Detections are
processed in descending confidence order, and
localization precision, recall, and F1 are
recomputed at each distinct score threshold.

Near-duplicate boxes are suppressed using
the evaluation protocol's duplicate criterion,
and remaining boxes are matched to ground
truth using the same localization criteria
as the main benchmark evaluation.

The threshold maximizing localization F1 is
selected. Ties are resolved by choosing
higher localization precision and then the
higher confidence threshold.

\paragraph{SAM3.}
SAM3 is queried using the target object name
as its text prompt, without the VLM
natural-language instruction.
Images are resized to $1008\times1008$ pixels
using the official SAM3 processor.
For each image, the model's image
representation is computed once, and text
prompts are reset between object queries.

The tuning procedure sweeps the detection
confidence threshold using all predictions
retained above the 0.10 confidence floor.
Input resolution and NMS are not separately
swept for SAM3.

The selected confidence threshold is
approximately $0.31$.

\paragraph{YOLOE-26x.}
We evaluate the YOLOE-26x segmentation
checkpoint, \texttt{yoloe-26x-seg.pt},
using a fixed vocabulary constructed from
the object labels appearing across both
benchmark subsets.

We sweep image sizes from 640 to 4096 pixels
and permit up to 1,000 detections per image.
The same class vocabulary is used throughout
the hyperparameter sweep. Detections are initially collected with a
confidence floor of 0.001, and the confidence
threshold is optimized for each input resolution
by maximizing localization F1. The selected configuration uses an image size
of 1280 pixels (\texttt{imgsz=1280}) and a
confidence threshold of $0.26$.

\paragraph{Detic resolution and NMS sweep.}
We evaluate two Detic variants with
CenterNet2 proposals and a CLIP-based
open-vocabulary classifier:
ResNet-50 and Swin-B.

Both detectors use the same fixed vocabulary
formed from all queried object labels in
the benchmark. CLIP text embeddings
are computed for this vocabulary and used
to configure the detector's classification
head.

For both variants, we tune three parameters:
input resolution, NMS threshold, and detection
confidence threshold.

For Detic R50, we sweep short-edge resolutions
from 640 to 3840 pixels, and for Detic Swin-B,
from 800 to 2816 pixels, with corresponding
maximum-edge limits. We test NMS thresholds
of 0.5, 0.6, and 0.7. We perform a grid search over input resolution and
non-maximum suppression (NMS) thresholds for both
Detic variants. For each resolution--NMS combination,
we additionally sweep all observed detection confidence
scores and select the threshold maximizing localization
F1. The final configuration is selected by localization
F1, with precision and confidence threshold used as
tie-breakers. During Detic tuning, the following
settings are held fixed:

\begin{itemize}
    \item Minimum retained confidence:
    $0.10$.
    \item Maximum pre-NMS proposals:
    2,000.
    \item Maximum post-NMS proposals:
    1,000.
    \item Maximum final detections per image:
    1,000.
    \item One class assigned per proposal.
\end{itemize}

The final selected Detic configurations are:

\begin{itemize}
    \item \textbf{Detic R50:}
    Input short edge 1536 pixels,
    maximum edge 2458 pixels,
    NMS threshold $0.5$, and
    confidence threshold $0.38$.

    \item \textbf{Detic Swin-B:}
    Input short edge 2816 pixels,
    maximum edge 4506 pixels,
    NMS threshold $0.5$, and
    confidence threshold $0.515$.
\end{itemize}

The reported confidence thresholds are rounded;
the tuning procedure operates on the actual
detector confidence scores.

\subsection{Evaluation Metrics and Output Handling}
\label{sec:evaluation_protocol}

\paragraph{Ground-truth bounding boxes.}
Each distinct visible instance of the queried object
has its own ground-truth bounding box. When multiple
valid annotations referred to the same physical
instance, we retained the largest valid bounding box
for that instance. Bounding boxes corresponding to
different physical instances were preserved.

We evaluate object-presence predictions using
positive and negative accuracy, and localization
using micro-averaged bounding-box precision,
recall, and F1. Predicted boxes are matched
one-to-one with ground-truth annotations.
A match is accepted if the intersection-over-union
(IoU) is at least $0.4$, or if at least $70\%$
of the predicted box lies within a ground-truth
box and its area is at least $10\%$ of the
ground-truth box area. This accommodates
imprecise bounding-box boundaries and
predictions that identify only part of an object,
rather than penalizing models that successfully
locate the target but fail to delineate its
exact extent. Near-duplicate predictions
with IoU $\geq 0.9$ are suppressed before scoring to avoid
penalizing models for predicting essentially
the same object multiple times with slightly
different bounding boxes.

To avoid penalizing models for minor formatting
inconsistencies, our evaluator uses several
fallback mechanisms. Binary decisions and
bounding boxes are parsed independently,
allowing valid predictions to be recovered
from partially malformed responses. We also
account for model-specific coordinate conventions,
rescale predictions to the original image
dimensions, and extract final answers separately
from reasoning traces. Questions where the model gives malformed bounding-box entries are rerun if there are no other valid bounding-box predictions in the answer. For models that occasionally
generate excessively long bounding-box lists,
we retain the first prediction as a fallback.

Responses that are truncated or lack a valid
final Yes/No decision are rerun when detected
by the inference pipeline, with unsuccessful
requests left pending for subsequent runs.
This reduces the likelihood that generation
or formatting failures are mistaken for
incorrect visual predictions.

\subsection{Human Evaluation Prompts and Instructions \& Annotation Interface}
\label{sec:human_evaluation_instructions}

\paragraph{Diagnostic study instructions.}
Before participating in the main annotation task,
crowdworkers completed a diagnostic study.
The following instructions were provided:

\begin{quote}
\small
In this study, you will examine photographs
of cluttered indoor environments.

For each question, you will be asked whether
or not an object is visible.

\begin{itemize}
    \item If the object is present, draw a
    \textbf{\textit{TIGHT}} bounding box around it.
    Loose bounding boxes will likely be marked
    as incorrect.
    \item If the object is absent, select the
    option indicating it's not visible.
\end{itemize}

Some objects may be small or partially hidden.
Please inspect each image
\textbf{\textit{VERY CAREFULLY}}
and provide your best judgment.

\textbf{Opportunity for Future Paid Annotation Work:
}
This study also serves as a qualification task for future paid ground-truth annotation work.

Participants who score 80\% or higher (at least 16 out of 20 correct) on this diagnostic will be eligible to be invited to future paid annotation.

All participants will be compensated for completing this study, regardless of whether they meet the 80\% qualification threshold.
\end{quote}

\paragraph{Annotator instructions.}
Participants recruited for the main annotation task
were first asked to review their graded responses
from the diagnostic test. The annotation tasks on Prolific had the following instructions:

\begin{quote}
\small
The new annotation question setup is very similar
to the diagnostic study. For each image, you will
be asked whether or not objects are visible.

\begin{itemize}
    \item If an object is present, draw a
    \textbf{\textit{TIGHT}} bounding box around it.
    Loose bounding boxes will likely be marked
    as incorrect.
    \item If an object is absent, select the
    ``Absent'' option.
\end{itemize}

Some objects may be small or partially hidden.
Please inspect each image \textbf{\textit{VERY
CAREFULLY}} and provide your best judgment.
\end{quote}

\begin{figure}[t]
    \centering
    \includegraphics[width=\columnwidth]{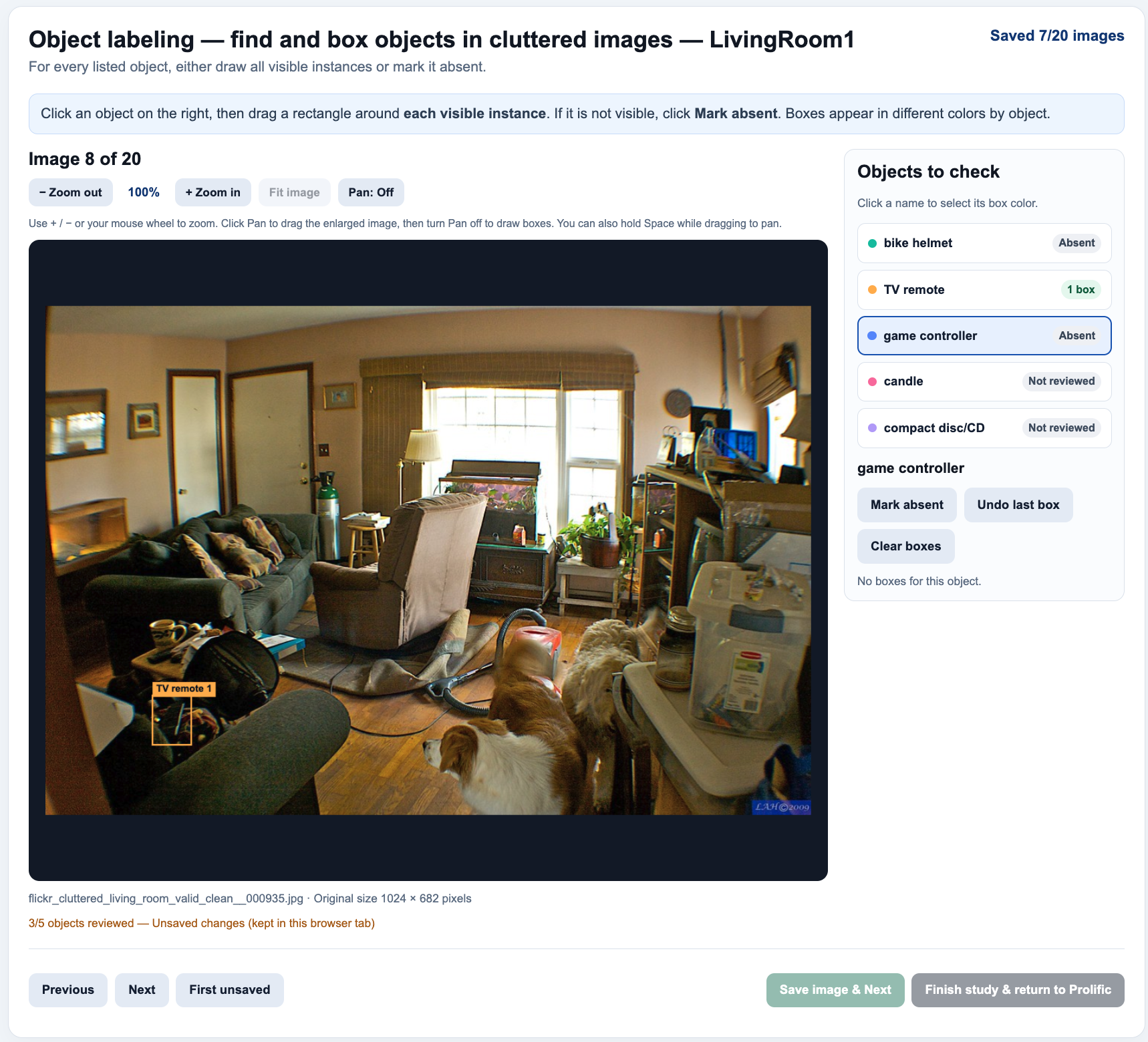}
    \caption{Screenshot of the web-based interface used for
human annotation of cluttered scenes.
Participants inspected each image and marked
target objects as present or absent, drawing
bounding boxes around visible instances.
The interface supported image zooming and panning,
multiple object categories per image,
bounding-box undo and clearing, and navigation
between questions to review or revise annotations.}
    \label{fig:interface}
\end{figure}

\paragraph{Annotation interface.}

Both the diagnostic and human evaluation tasks used
a custom web-based annotation interface implemented
using Google Apps Script (see See Figure~\ref{fig:interface} for example scene for annotation). Each image was display along with object-presence questions,
with options to zoom in/zoom out of the image, and to indicate whether the target was present or absent. For positive responses,
participants drew bounding boxes directly on
the image by clicking and dragging, with support
for annotating multiple instances. The interface
allowed participants to undo individual boxes,
clear all boxes, navigate between questions using
Previous/Next controls, skip questions temporarily,
and revisit earlier responses to make corrections.
A progress indicator tracked submitted answers,
and participants could return to unanswered
questions. Positive responses required at least
one bounding box, and the task could only be
completed once all questions had been submitted.
Bounding-box coordinates were recorded relative
to the original image dimensions, regardless
of the displayed image size.

\paragraph{Human evaluation}
The human evaluation interface used the same instructions as in \textbf{Diagnostic study instructions}. 
Human responses were evaluated using exactly the
same object-presence and localization metrics
as the models, described in
\cref{sec:evaluation_protocol}.

\section{Experiment Details}

\subsection{Object Instances and Frozen Segmentation Masks}
\label{sec:supp_object_masks}
The analysis in \cref{fig:rawcosine} operates on ground-truth (GT) object
instances; the reported
aggregate contains 125 object instances consisting of 76 unique images across 7 scene types (workshop, office, kitchen, garage, living room, desk, bedroom), with 12 object names (hammer/mallet, saw, scissors, glasses/goggles, tape roll, sponge, TV remote, computer mouse, bike helmet, stapler, wrench, tape dispenser). To make clear, an image or object-presence question with multiple annotated objects can contribute
more than one instance.

For each instance, SAM3 is prompted \emph{once} with its GT bounding box on
the original, uncropped image.  The resulting segmentation mask is cached and
kept fixed across all crops, background conditions, and encoder evaluations.
It is not re-predicted for individual crops.  The original object pixels
inside this mask are also used to construct the white-background control.
This avoids differences in the segmentation procedure between the cluttered
and white conditions.  The experiment saves mask-quality diagnostics, and
invalid or empty masks are not silently replaced with GT rectangles.

\subsection{Geometry-Only Selection of Context Crops}
\label{sec:supp_context_crops}
For each GT instance, we optimize the placement of six
rectangular crop windows to maximize their coverage
of distinct image regions. Every
window contains the complete GT box and 
occupies between three and six times the GT-box \emph{area}.  Candidate windows vary in aspect ratio and in
where the target lies within the crop. We use a geometry-only greedy maximum-coverage
procedure, followed by local single-crop swaps,
to optimize the six crop windows while satisfying
these constraints. Neither model
features nor detection outcomes influence this selection. The same six windows are used
for every encoder and for both background (cluttered vs white) conditions. There are $\binom{6}{2}=15$
unique crop pairs per instance and background condition. The \emph{cluttered} window crops use the original image.  To create the
\emph{white} background crops, we retain original RGB values only at pixels inside
the frozen SAM3 mask and replace every other pixel in the full-resolution
image with white.

\subsection{Raw Encoder Features and Object-Only Pooling}
\label{sec:supp_raw_cosine_method}

We pass each crop through the pretrained vision encoder without
text generation or fine-tuning. We extract only the features corresponding to the target object using its frozen SAM3 mask. We resize the mask to match the encoder's spatial feature grid.
Each feature corresponds to an image patch. We keep patches
that are at least 50\% covered by the object. If fewer than
two patches meet this threshold, we instead use all patches
that overlap the object. We normalize the selected patch features and compute their
weighted average, giving greater weight to patches containing
more of the object. The resulting vector is normalized again:

\begin{equation}
\mathbf{z}_i = \operatorname{norm}\left(
\sum_p w_p\,\operatorname{norm}(\mathbf{f}_p)
\right),
\end{equation}

where $\mathbf{z}_i$ is the final object feature for crop $i$,
$\mathbf{f}_p$ is a patch feature, and $w_p$ is the fraction
of that patch covered by the object. Here,
$\operatorname{norm}$ means dividing a vector by its length.
This produces one object feature vector for each crop.

\paragraph{Encoder feature sources.}
We extract features directly from the pretrained vision
backbones: final patch tokens for DINOv3, pre-merger tokens
for Qwen3-VL and Qwen3.5, projected spatial tokens for
InternVL3.5, post-merger tokens for LLaVA-OneVision-2 and
GLM-4.1V, final normalized patch tokens for SigLIP2,
backbone features for SAM3, and multi-scale P3/P4/P5
features for YOLOE-26X.

Each encoder uses its native image preprocessing. DINOv3
preserves aspect ratio with a longest edge of 2048 pixels,
Qwen uses dynamic aspect-preserving resizing, SAM3 uses
a fixed-square resize, and YOLOE-26X uses aspect-preserving
letterboxing. Because the encoders use different feature spaces, we focus on comparing cluttered and white-background variation within each model instead of comparing raw cosine-distance values across models.

\subsection{Cosine-Distance Scores and Aggregation}
\label{sec:supp_raw_cosine_scores}

For each object, we obtain six feature vectors from the
cluttered crops and six from the corresponding white-background
crops. We measure how much the object's representation changes
across crops using cosine distance.

For each background condition, we calculate the cosine distance
between all 15 pairs of crops and take their average:

\begin{equation}
D = \frac{1}{15}\sum_{i<j}
\left(1-\cos(\mathbf{z}_i,\mathbf{z}_j)\right).
\end{equation}

Here, $D$ is the average variation between crops, and
$\mathbf{z}_i$ and $\mathbf{z}_j$ are the object features
from two different crops. Lower values indicate that
the object's representation stays more consistent
across crops.

We calculate this separately for cluttered and white
backgrounds, giving two scores per object:
$D_{\mathrm{clutter}}$ and $D_{\mathrm{white}}$.

To measure how much variation is removed by replacing
the background with white, we calculate:

\begin{equation}
\text{Reduction (\%)} =
100 \times
\frac{D_{\mathrm{clutter}}-D_{\mathrm{white}}}
{D_{\mathrm{clutter}}}.
\end{equation}

We calculate this percentage separately for every object
with a nonzero cluttered score, then average the percentages
across objects. We also separately average the cluttered
and white variation scores across objects. These three
values are reported in \cref{fig:rawcosine}.

Importantly, all cosine distances are calculated directly
from the original encoder features. PCA, M-space, and UMAP
are used only for visualization and do not affect these scores.

\subsection{PCA Analysis of Crop-to-Crop Variation}
\label{sec:supp_pca_method}

We use PCA to visualize how much an object's feature
representation varies across crops under different background
conditions. For each object and background condition, we
first L2-normalize its six crop feature vectors and compute
their normalized mean feature direction. We then remove
the component of each crop feature along this mean
direction and center the resulting vectors. This allows
us to focus on variation across crops rather than
differences between object identities.

For each encoder, we combine the resulting vectors from
all objects and both background conditions and project
them into two dimensions using a single PCA. Each point
corresponds to one crop, with different colors indicating
the background conditions. The ellipses are covariance
ellipses extending two standard deviations along their
principal axes, while thin lines connect a subset of
matched crops across conditions.

A tighter distribution indicates less crop-to-crop
feature variation along the displayed principal components.
PCA is fitted independently for each encoder, so the
principal axes are not directly comparable across models. We follow the same procedure for the blurred-background
experiment, jointly fitting PCA to the natural and
blurred-background conditions.

\subsection{Paired M-space and UMAP Object Visualizations}
\label{sec:supp_mspace_method}

The colored visualizations in \cref{fig:mspace} show how the same object's spatial features change across cluttered and white-background crops. For each object and encoder, we extract spatial vision tokens from all six cluttered crops and their six matched white-background crops. A SAM3 mask, obtained once from the original image using the ground-truth bounding box, identifies which tokens belong to the object. Only these object tokens are used for visualization, although their features are computed by the encoder from the complete crops, including surrounding context.

To visualize these high-dimensional features, we use M-space from \texttt{ncut\_pytorch}~\cite{mspace}, which is based on \emph{Normalized Cut (NCut)} spectral clustering. NCut represents feature vectors as nodes in a similarity graph, where strongly connected nodes have similar representations. The implementation constructs a Gaussian affinity matrix $W_{ij}=\exp(-\|\mathbf{x}_i-\mathbf{x}_j\|^2/2\sigma^2)$ and normalizes it as $A=D^{-1/2}WD^{-1/2}$, where $D_{ii}=\sum_j W_{ij}$. The leading eigenvectors of $A$ capture the graph's grouping structure. Instead of assigning tokens to discrete clusters, M-space trains a neural mapping that preserves this spectral structure in a lower-dimensional representation. Specifically, it computes spectral projectors $P_k=U_kU_k^\top$ from the leading $k\in\{4,16,64\}$ eigenvectors and trains a mapping $g_\theta$ whose 30-dimensional outputs $Z=g_\theta(X)$ satisfy $ZZ^\top\approx\frac{1}{3}\sum_k P_k$. Therefore, NCut gives the multi-scale similarity structure, while M-space learns a compact representation that approximately preserves it.

We fit one M-space mapping jointly to the SAM3-selected object tokens from all 12 crops, using at most 256 tokens per training batch, 1,500 encoder-training steps, and random seed 0. The pretrained vision encoders remain frozen. The resulting 30-dimensional token embeddings are then projected to three dimensions using a single UMAP~\cite{umap} fit (15 neighbors, minimum distance 0.1, Euclidean metric, seed 0). Each UMAP dimension is independently scaled using its 5th and 95th percentiles and clipped to $[0,1]$ to obtain RGB values.

These colors are mapped back to their corresponding spatial token locations and displayed only inside the resized SAM3 object mask; background pixels are rendered neutrally. Each accompanying colored square shows the mask-occupancy-weighted mean RGB value of that crop's object tokens. Because both background conditions share the same M-space and UMAP mappings, their colors can be compared within an example. Separate mappings are fitted for each object and encoder, so colors are not comparable across unrelated examples or models.

\subsection{Ablations}
\label{sec:supp_ablations}
\begin{figure}[!htb]
    \centering
    \includegraphics[
        width=\columnwidth,
        height=0.42\textheight,
        keepaspectratio
    ]{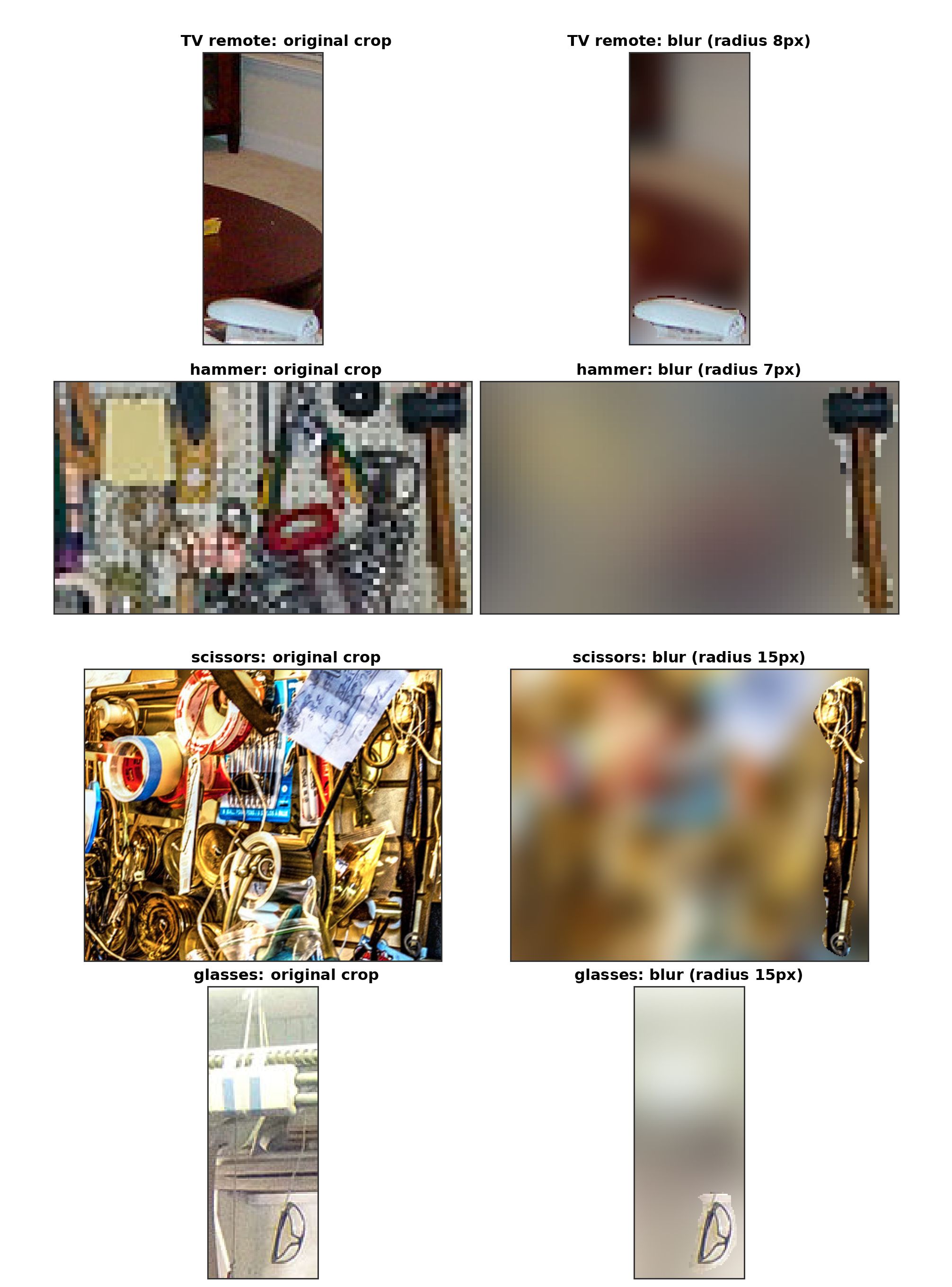}
    \caption{\textbf{Blurred-background control.}
    The original target pixels are preserved inside the frozen SAM3 mask, while the surrounding image is heavily Gaussian-blurred. Unlike white-background replacement, this retains coarse scene structure and color.}
    \label{fig:blur_examples}
\end{figure}

\paragraph{Blurred-background control.}
We test whether the feature-stability results in \cref{fig:rawcosine} still hold under a less drastic intervention of white backgrounds: heavily blurring the surrounding scene while preserving the target object as shown in \cref{fig:blur_examples}. We use the same six crop windows and object segmentation masks as in the white-background experiment. We first Gaussian-blur the full
source image using radius
$r=\max\{3,\,0.01\min(W,H)\}$ pixels, where $W$ and $H$
are the source-image dimensions, then restore the original RGB pixels
inside the frozen mask. Therefore, the target object remains sharp, while fine
details of nearby clutter are suppressed, mimicking the background to be uncluttered. We extract mask-weighted object features and compute cosine distances as in
\cref{sec:supp_raw_cosine_method,sec:supp_raw_cosine_scores}.

\begin{figure*}[!t]
    \centering
    \includegraphics[width=0.85\textwidth]{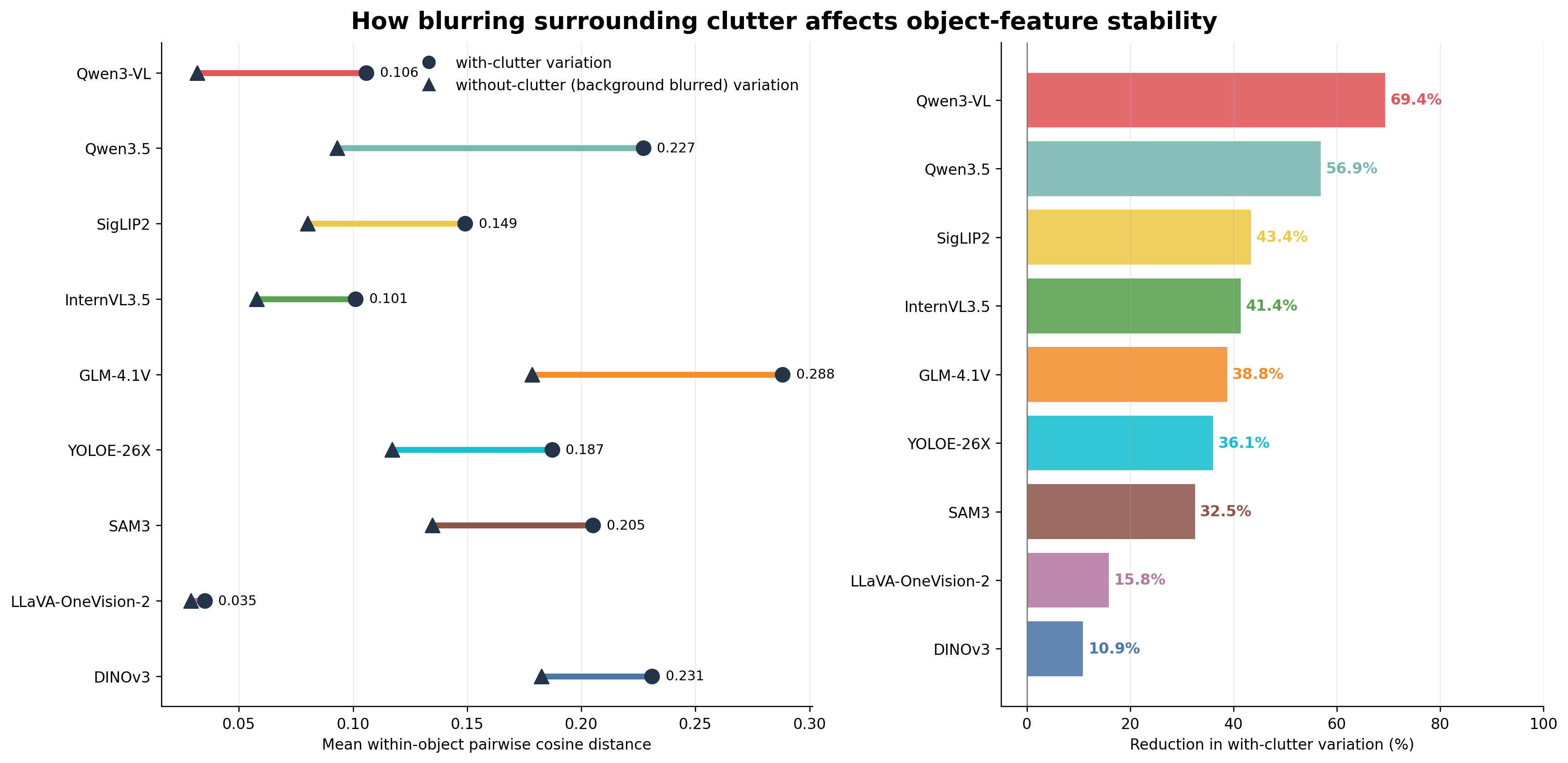}
    \caption{\textbf{Effect of background blurring on object-feature stability.}
    Left: mean within-object pairwise cosine distance across six crops, averaged over objects for cluttered and blurred backgrounds (lower indicates greater consistency).
    Right: average percentage reduction in crop-to-crop feature variation after blurring, computed separately for each object before averaging across objects, following the same procedure as \cref{fig:rawcosine}.}
    \label{fig:blur_ablation_results}
\end{figure*}

\cref{fig:blur_ablation_results} shows the results across all nine
encoders. Cosine distances and percentage reductions are computed
exactly the same as in \cref{fig:rawcosine}, but with blurred backgrounds
instead of white backgrounds. Blurring reduces crop-to-crop feature variation for all nine encoders, reproducing the direction of the main white-background experiment.
The largest reductions are for Qwen3-VL (69.4\%) and Qwen3.5
(56.9\%), followed by SigLIP2 (43.4\%), InternVL3.5 (41.4\%),
GLM-4.1V (38.8\%), YOLOE-26X (36.1\%), and SAM3 (32.5\%).
These reductions show that the main effect is not merely an artifact
of replacing clutter with a uniform white canvas: suppressing fine
background details is already enough to make these encoders'
representations of the unchanged object significantly more
consistent across crops.

An interesting observation is that SigLIP2, from which Qwen3-VL's
vision encoder is initialized, exhibits considerably lower sensitivity
to surrounding clutter than either Qwen encoder. Removing clutter
reduces SigLIP2's feature variation by 51.7\%, compared to 78.5\%
for Qwen3-VL and 65.8\% for Qwen3.5. The same pattern holds when
the surrounding clutter is blurred (43.4\%, 69.4\%, and 56.9\%,
respectively). This suggests that the sensitivity of object
representations to surrounding clutter may not only be inherited
from the pretrained vision encoder, but may also be amplified during
its adaptation for VLMs. 

\subsection{Additional Encoder Visualizations}
\label{sec:supp_visualizations}

\begin{figure*}[p]
    \centering

    \includegraphics[width=0.305\textwidth]{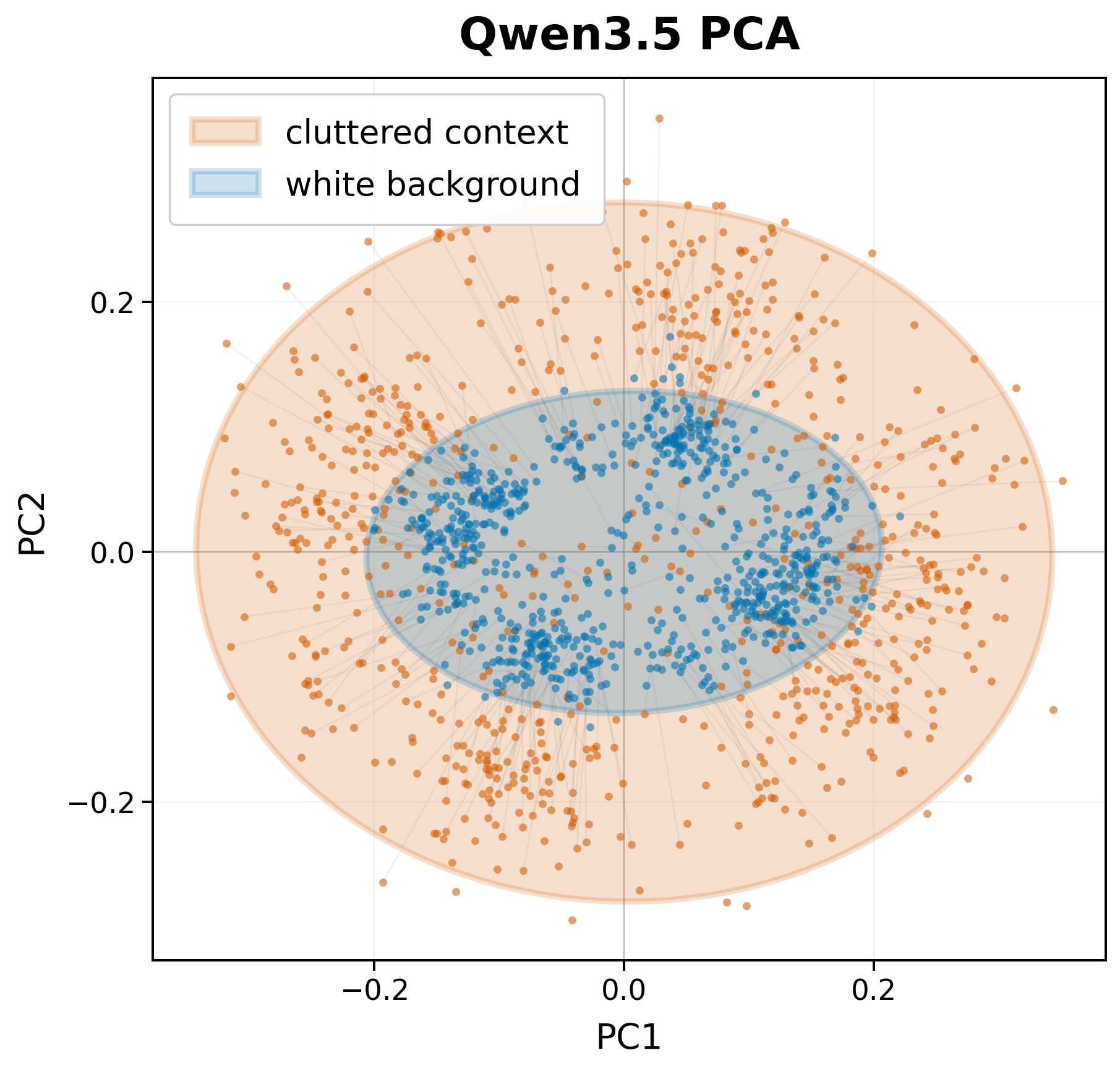}
    \hfill
    \includegraphics[width=0.305\textwidth]{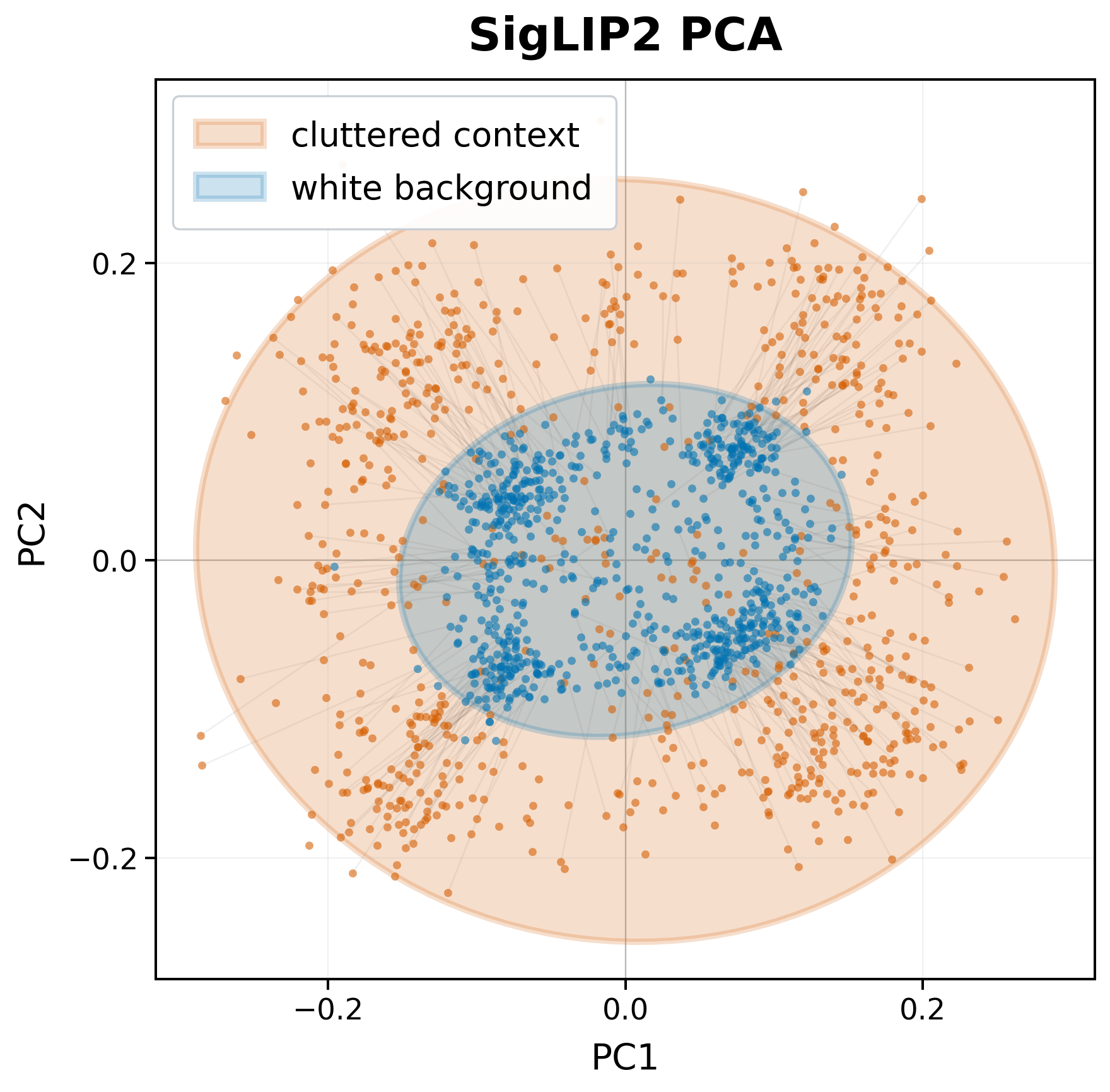}
    \hfill
    \includegraphics[width=0.305\textwidth]{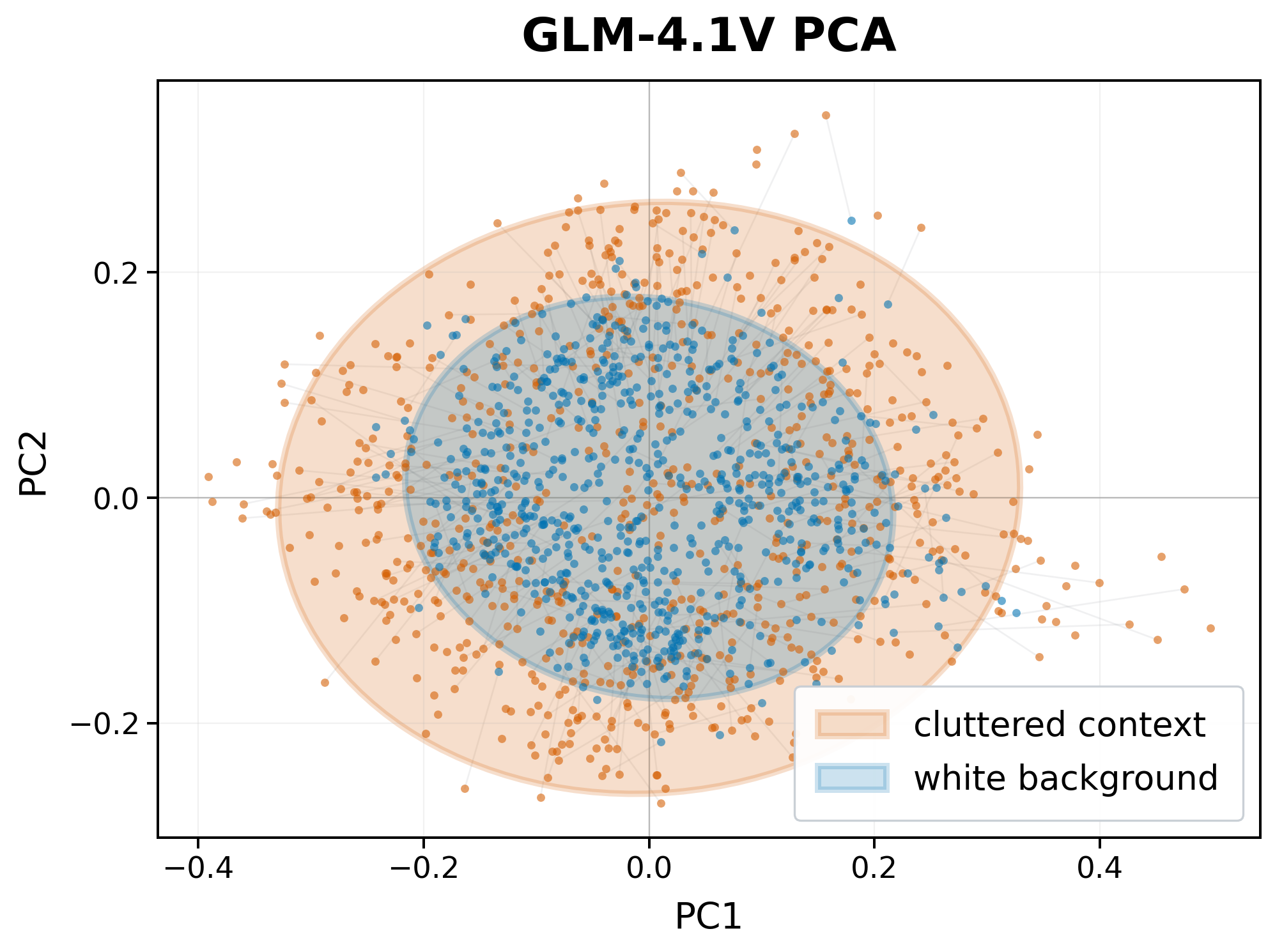}

    \par\vspace{1mm}

    \includegraphics[width=0.305\textwidth]{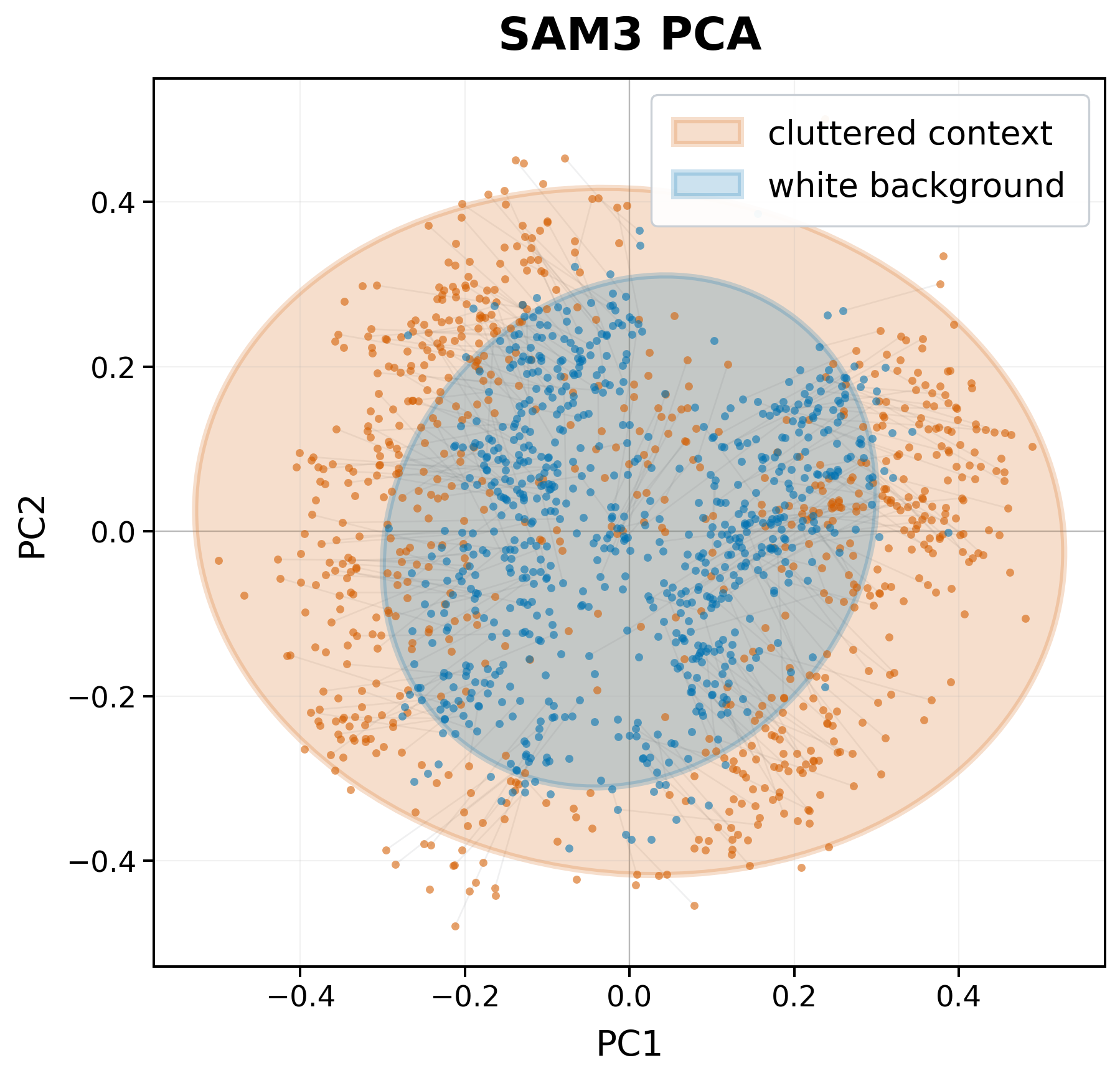}
    \hfill
    \includegraphics[width=0.305\textwidth]{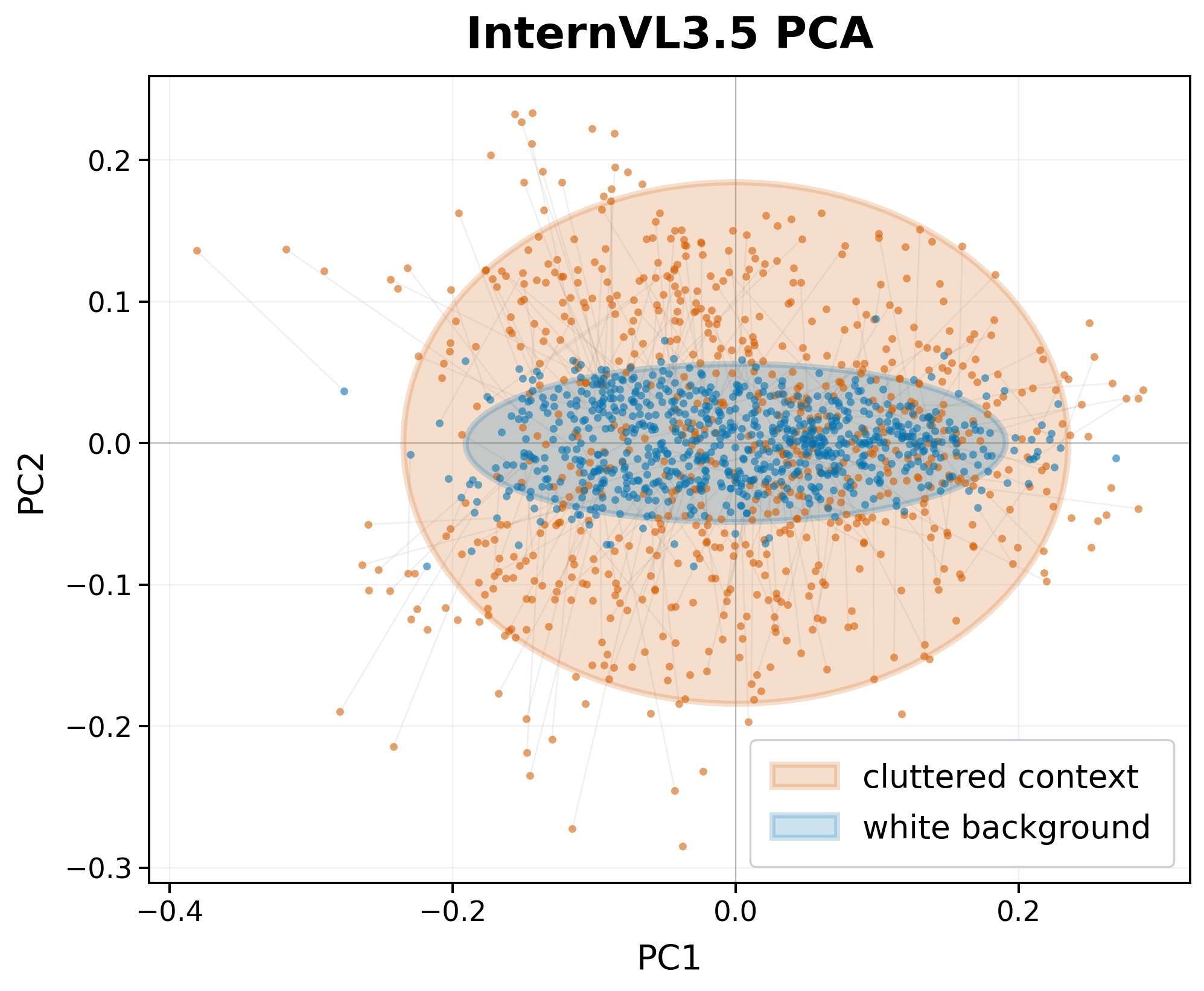}
    \hfill
    \includegraphics[width=0.305\textwidth]{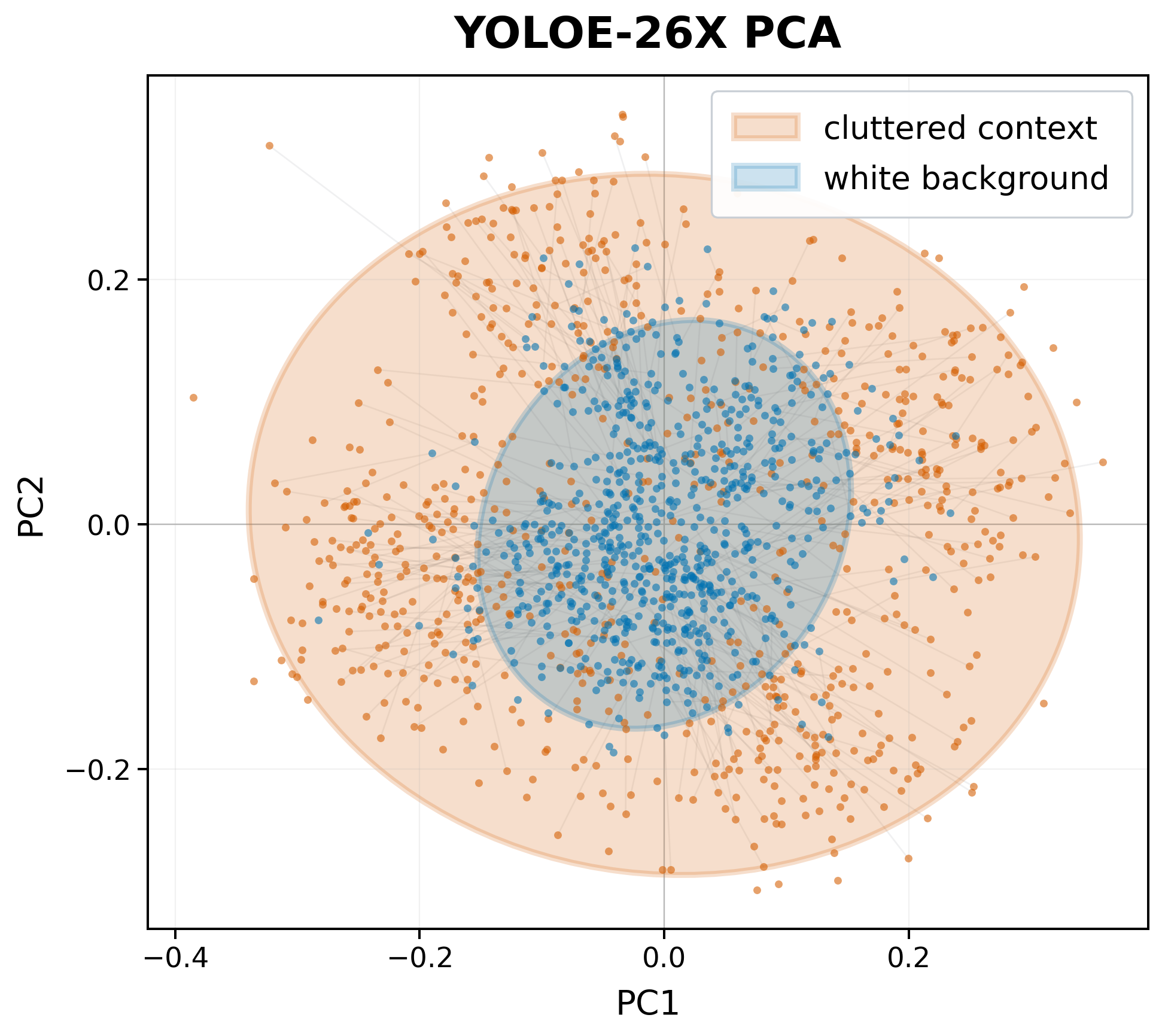}

    \par\vspace{1mm}

    \includegraphics[width=0.305\textwidth]{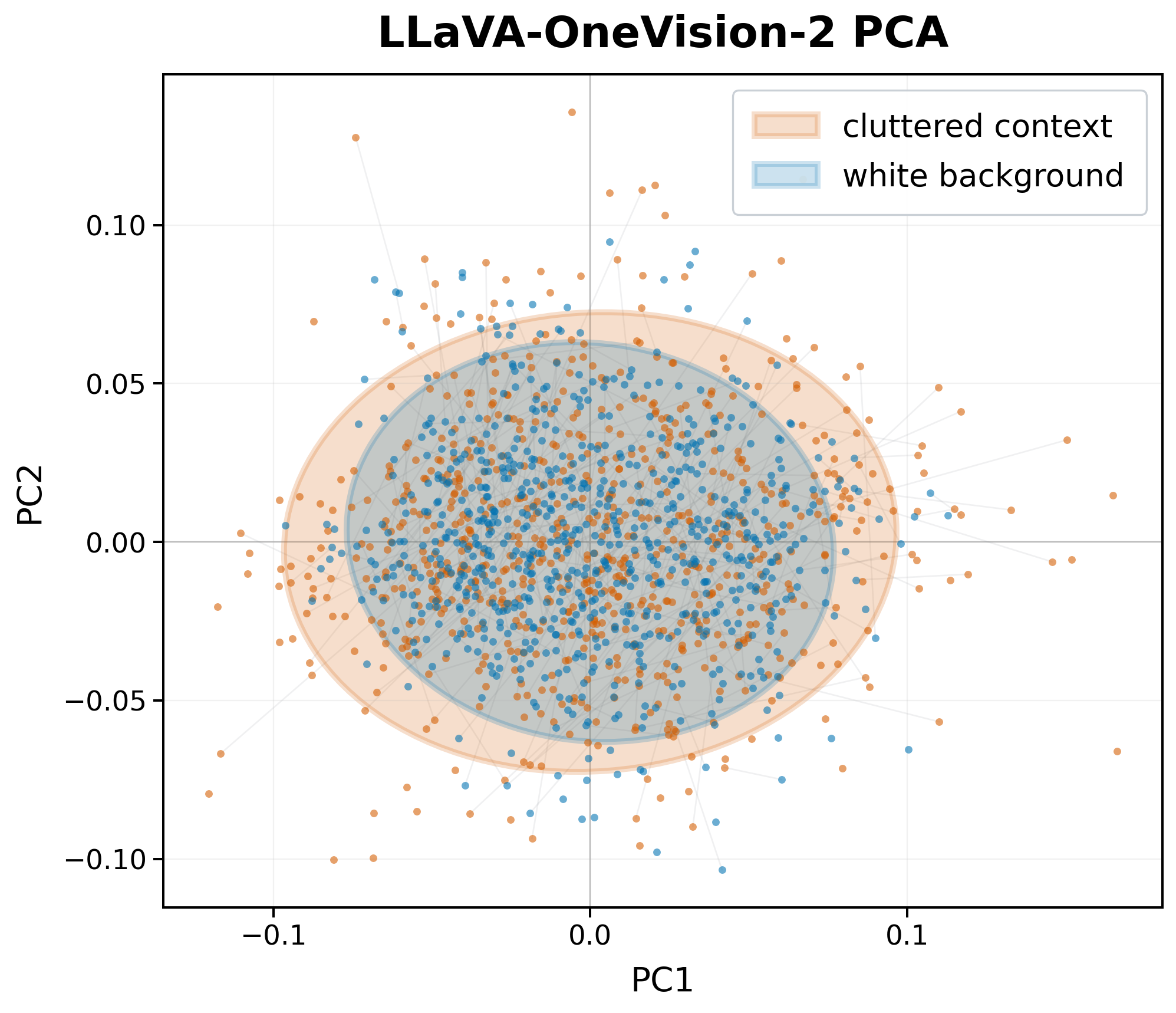}

    \caption{
    \textbf{Additional PCA visualizations across seven encoders.}
    Orange points represent cluttered crops, while blue
    points represent white-background crops.
    \textbf{The key observation is that the blue distributions
    are generally much smaller than the orange distributions.}
    This shows greater feature consistency without clutter.
    LLaVA-OneVision-2 shows a weaker difference.
    }

    \label{fig:supp_pca_gallery}
\end{figure*}

\paragraph{White-background PCA visualizations.} We provide PCA plots for the seven remaining encoders in \cref{fig:supp_pca_gallery}, complementing
\cref{fig:rawcosine} by visualizing their improved feature consistency
when surrounding clutter is removed.

\begin{figure*}[p]
    \centering
    \includegraphics[width=0.285\textwidth]{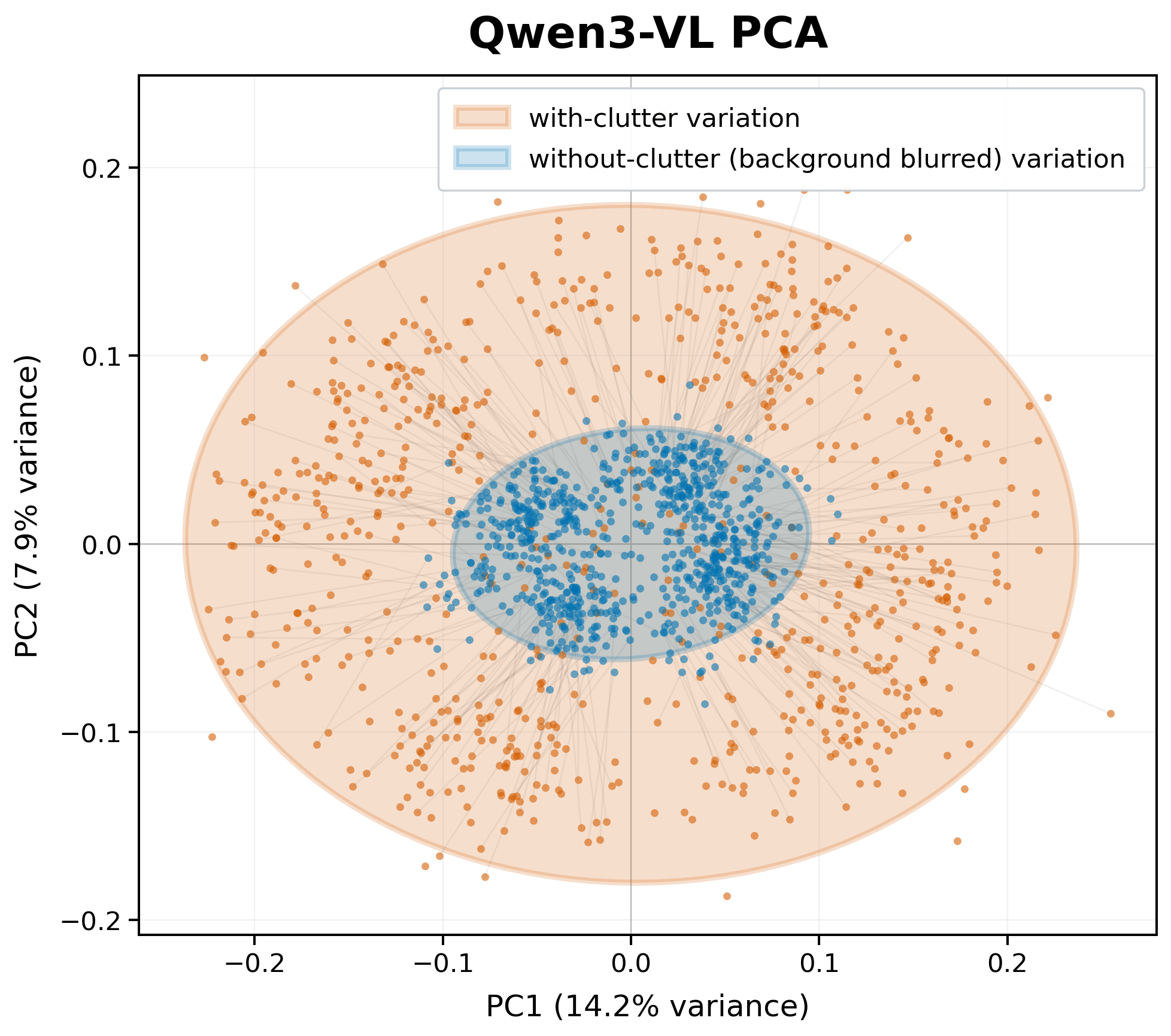}\hfill
    \includegraphics[width=0.285\textwidth]{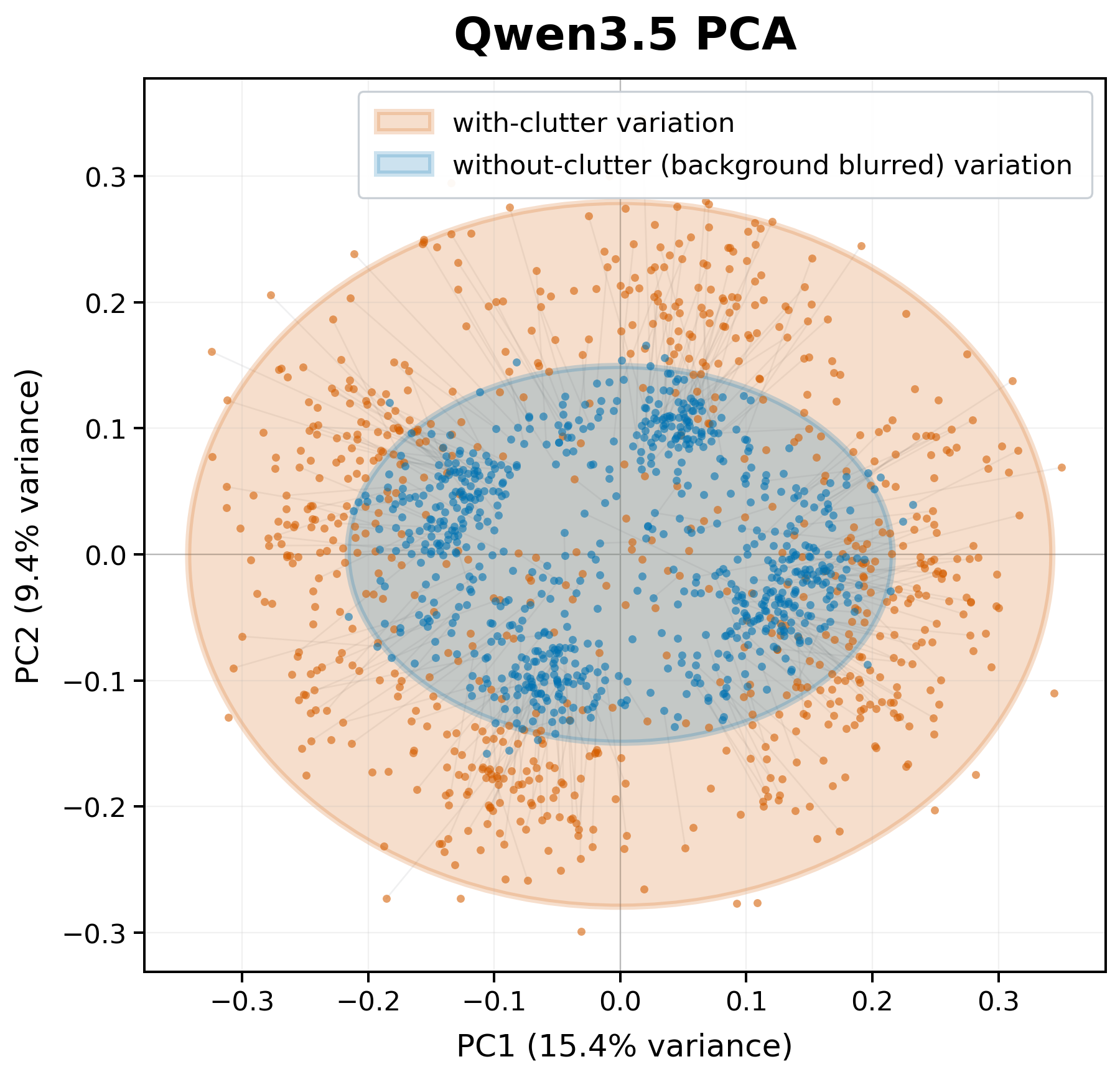}\hfill
    \includegraphics[width=0.285\textwidth]{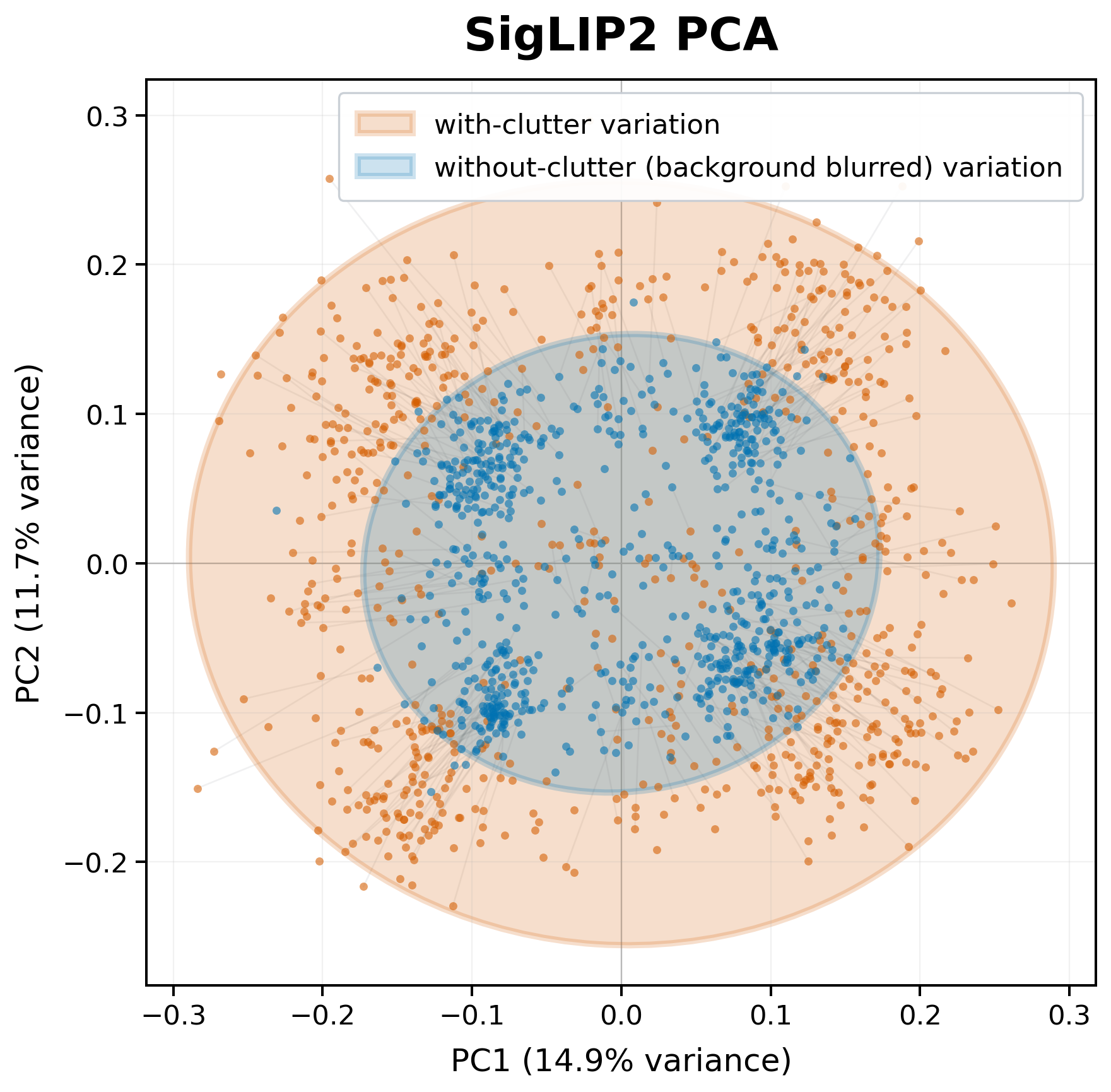}
    \par\vspace{1mm}
    \includegraphics[width=0.285\textwidth]{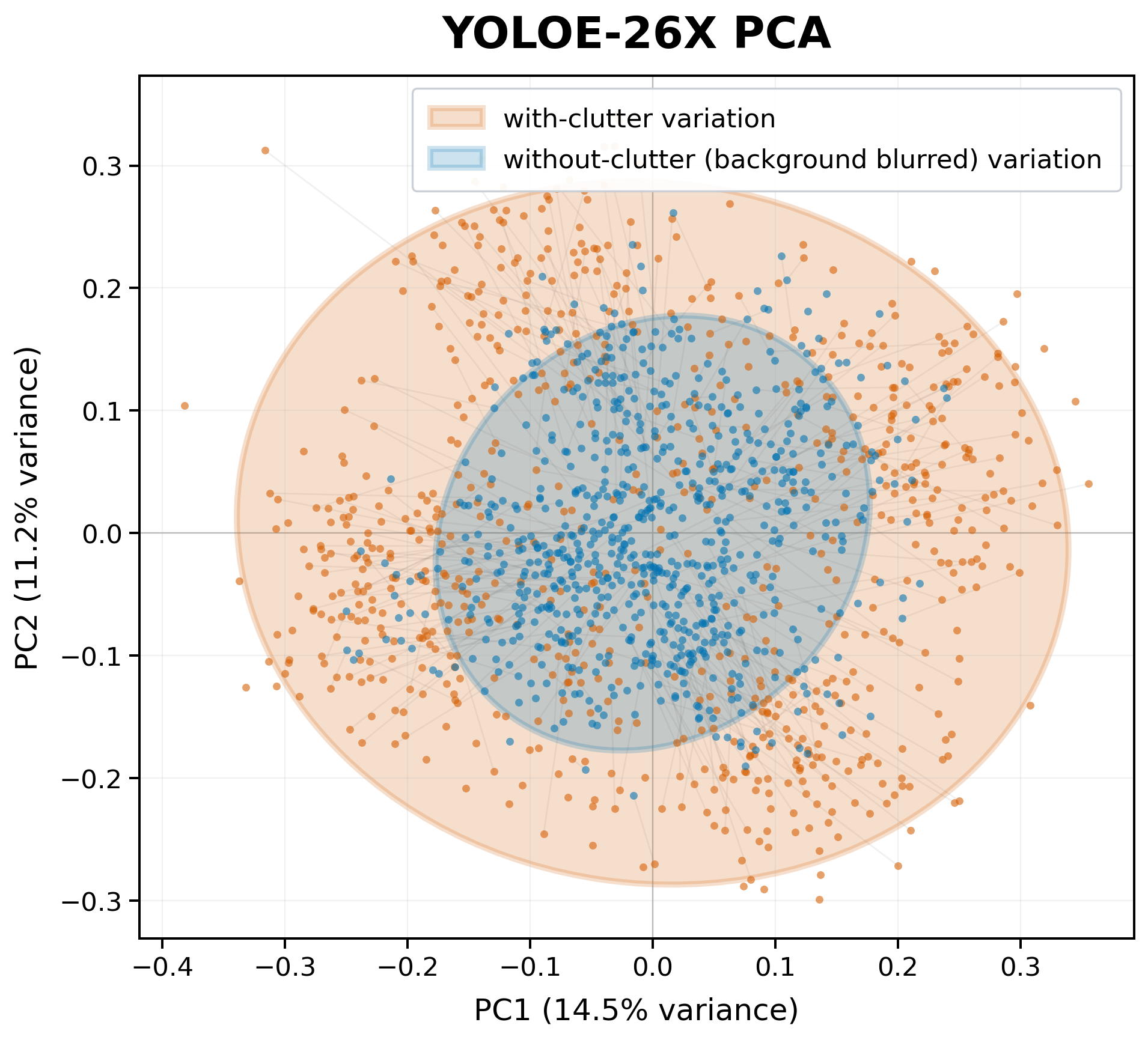}\hfill
    \includegraphics[width=0.285\textwidth]{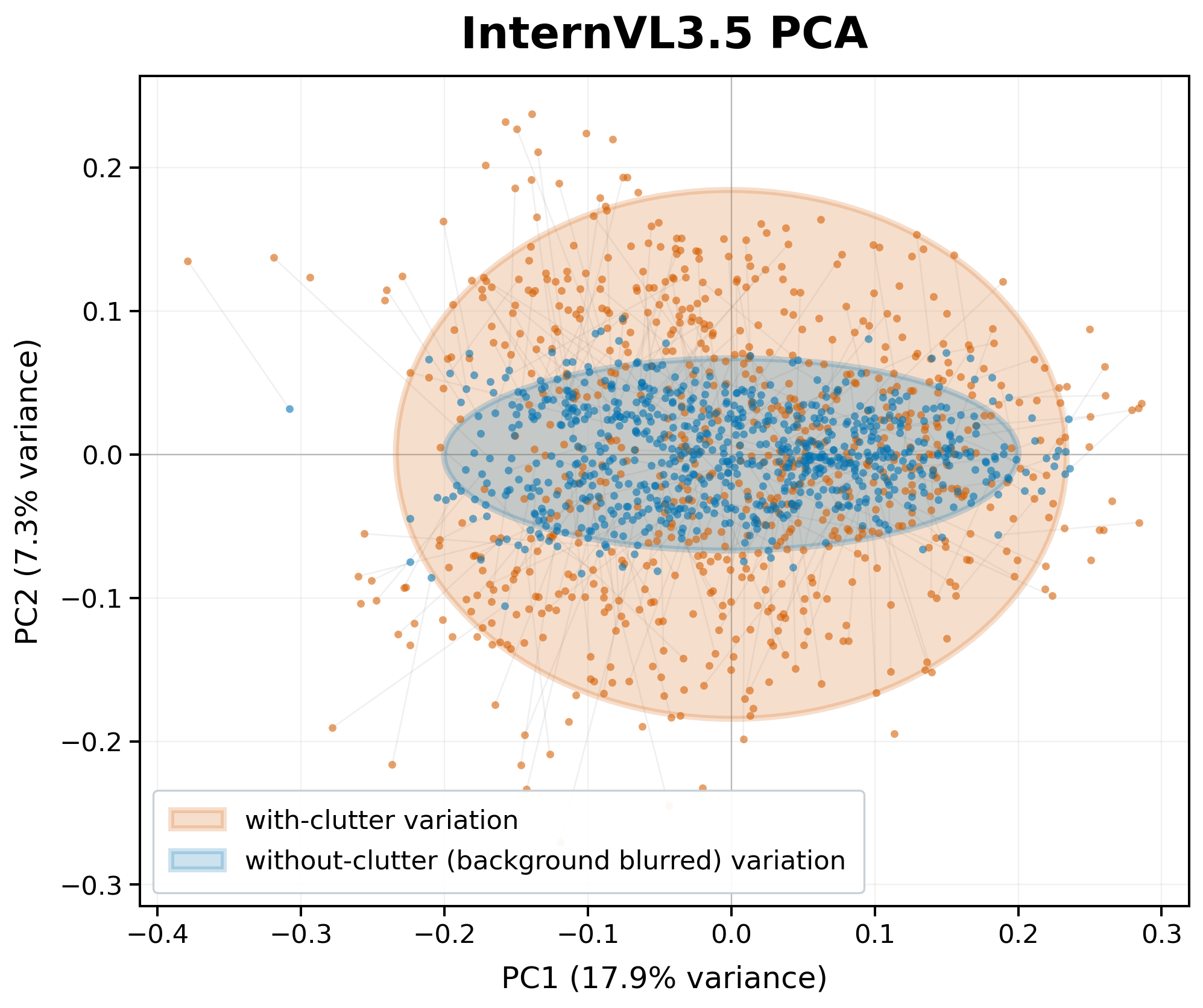}\hfill
    \includegraphics[width=0.285\textwidth]{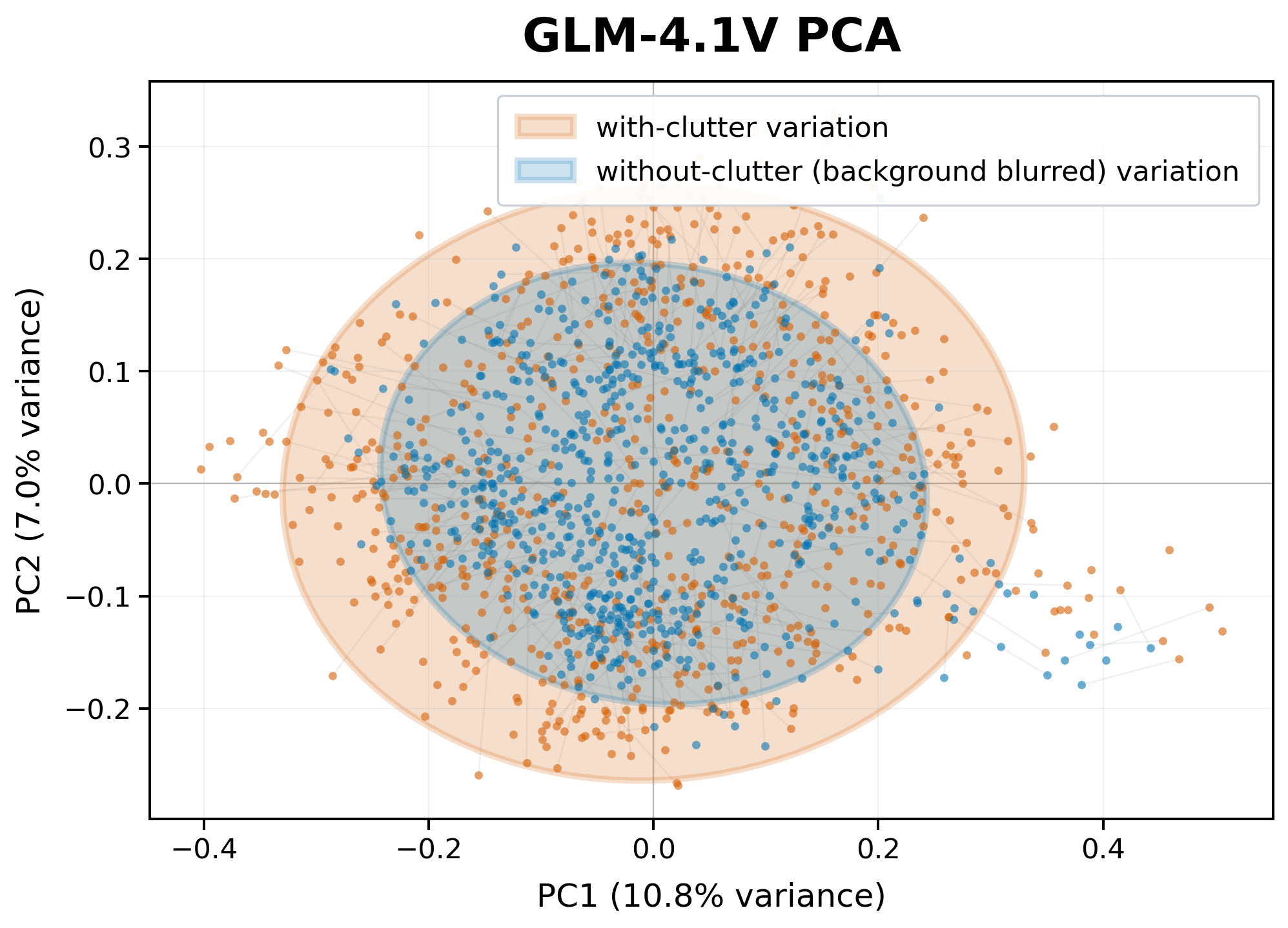}
    \par\vspace{1mm}
    \includegraphics[width=0.285\textwidth]{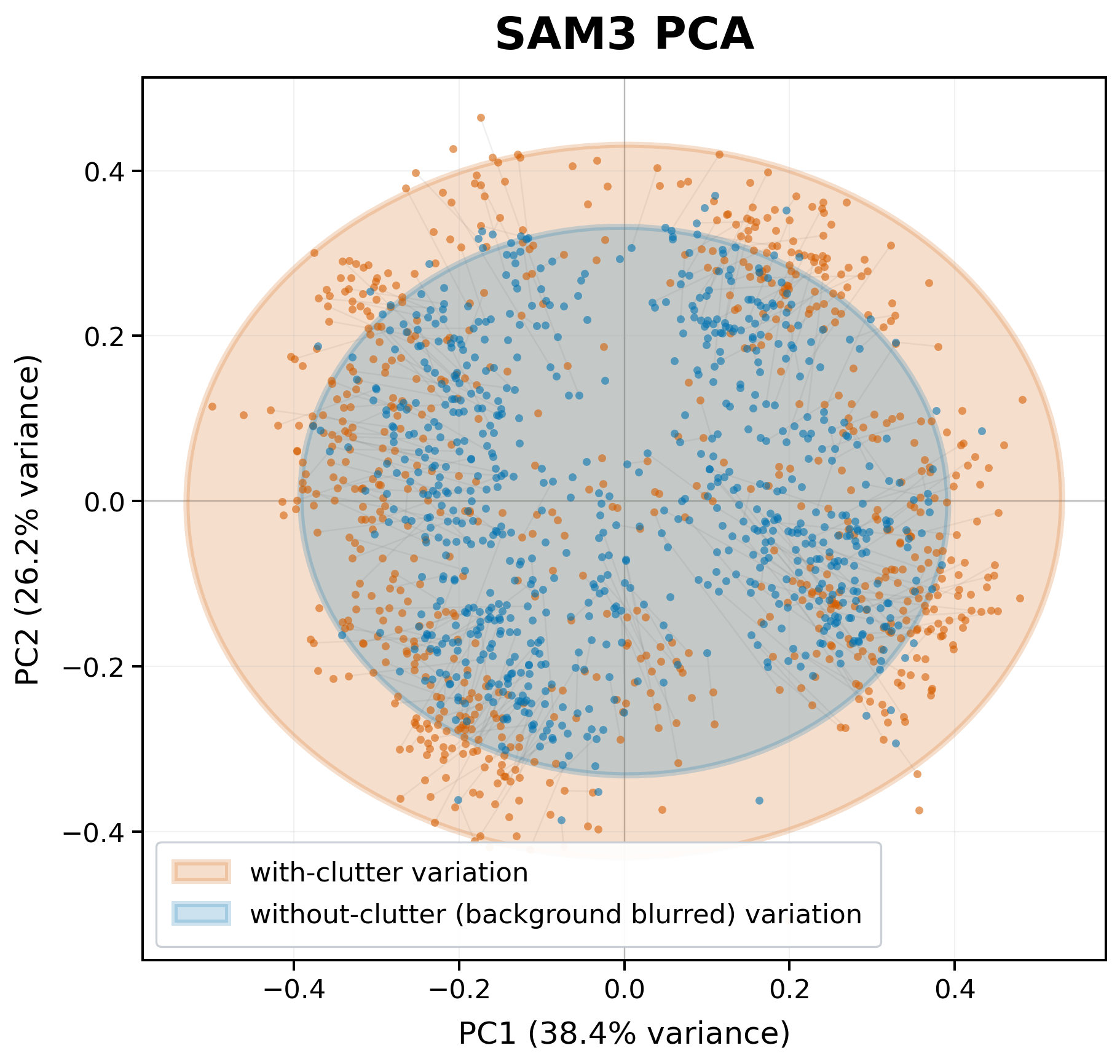}\hfill
    \includegraphics[width=0.285\textwidth]{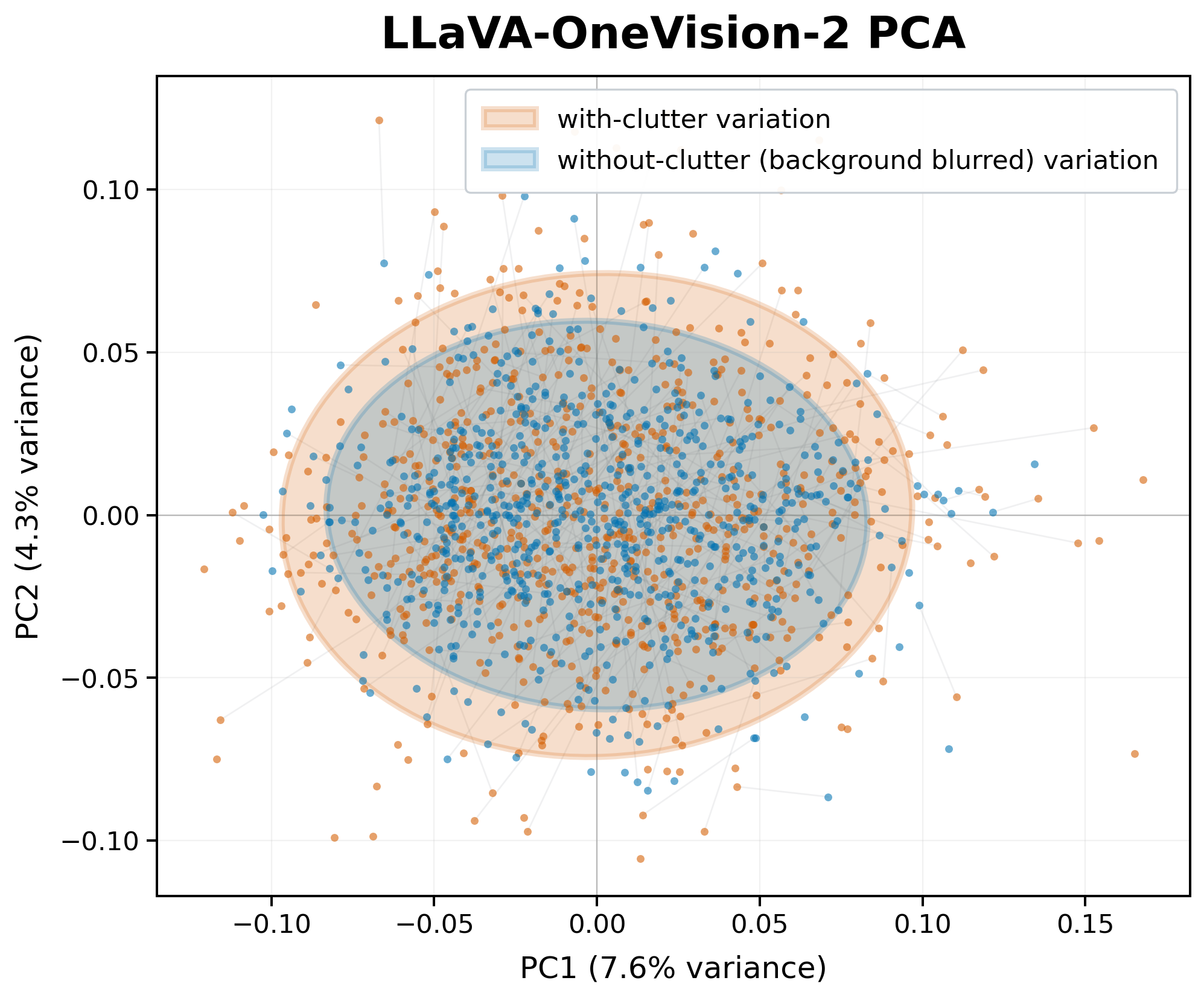}\hfill
    \includegraphics[width=0.285\textwidth]{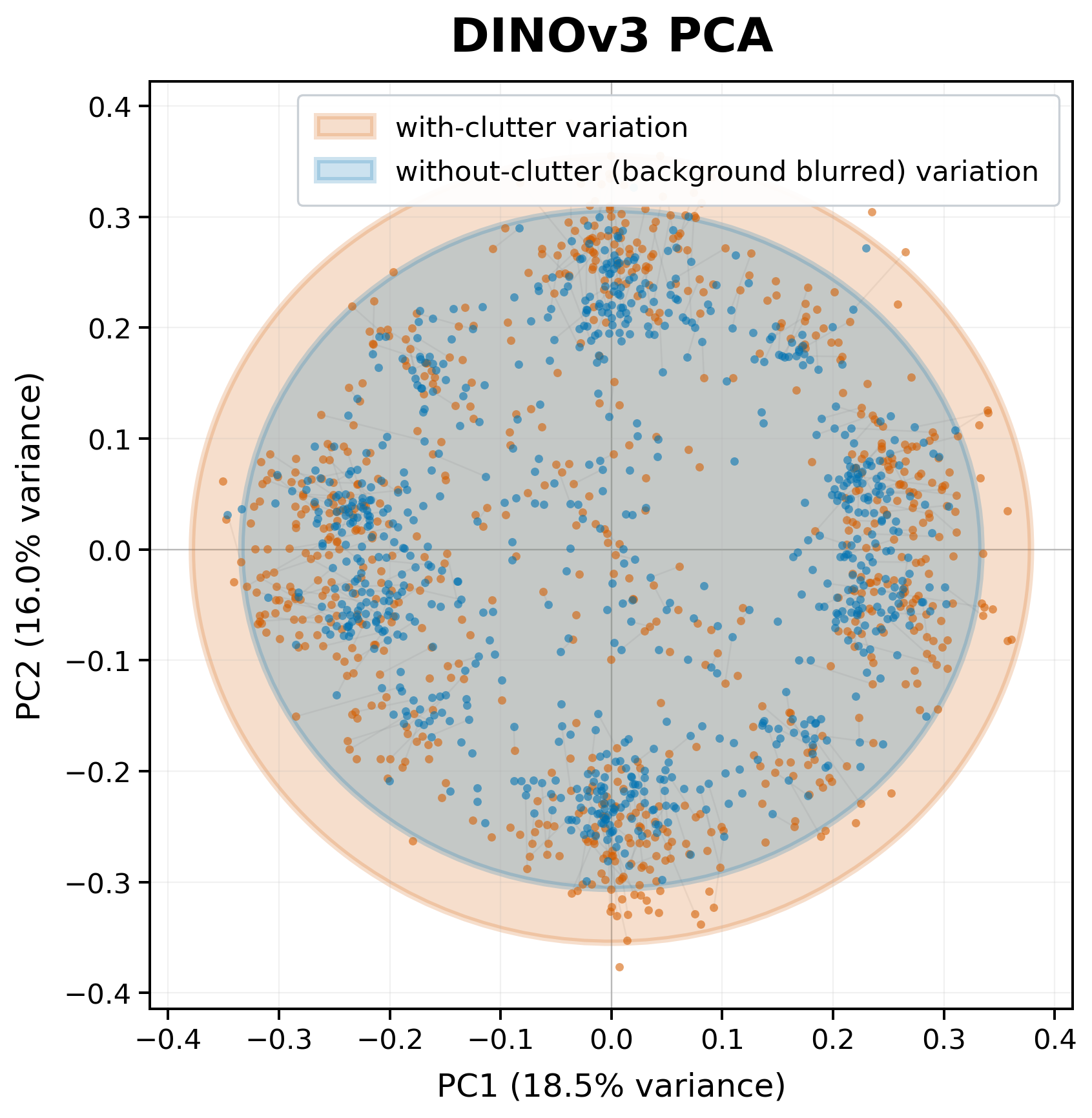}

\caption{\textbf{PCA of natural versus blurred-background object features.}
Orange and blue show crop-to-crop feature variation with and without
surrounding clutter, respectively. Each object's mean feature direction
is removed separately for each condition before PCA. PCA is fitted
independently for each encoder. Percentages on the PC1/PC2 axes indicate
the variance explained by each component, not the reduction from blurring.
Ellipses indicate two standard deviations.}

    \label{fig:supp_blur_pca}
\end{figure*}

\paragraph{Blurred-background PCA visualizations.}
\cref{fig:supp_blur_pca} shows the corresponding PCA
visualizations for natural and blurred-background crops
across all nine encoders. The centered PCA projections in \cref{fig:supp_blur_pca} reinforce
the distinction between DINOv3 and the other VLM/detector encoders.
For most encoders, especially Qwen3-VL, Qwen3.5, YOLOE-26X, and
InternVL3.5, the blurred-background crop features form a substantially
tighter distribution than their cluttered-context counterparts.
In contrast, DINOv3's distributions remain broadly dispersed
and largely overlap. This is consistent with the cosine-distance
results: much of DINOv3's crop-to-crop feature variation persists
after fine-grained clutter is suppressed, whereas clutter accounts
for a considerably larger share of the variation in most other
encoders.

\begin{figure*}[p]
    \centering
    \captionsetup[subfigure]{font=footnotesize,skip=2pt}

    \begin{subfigure}[t]{0.47\textwidth}
        \centering
        \includegraphics[width=\linewidth,height=0.39\textheight,keepaspectratio]{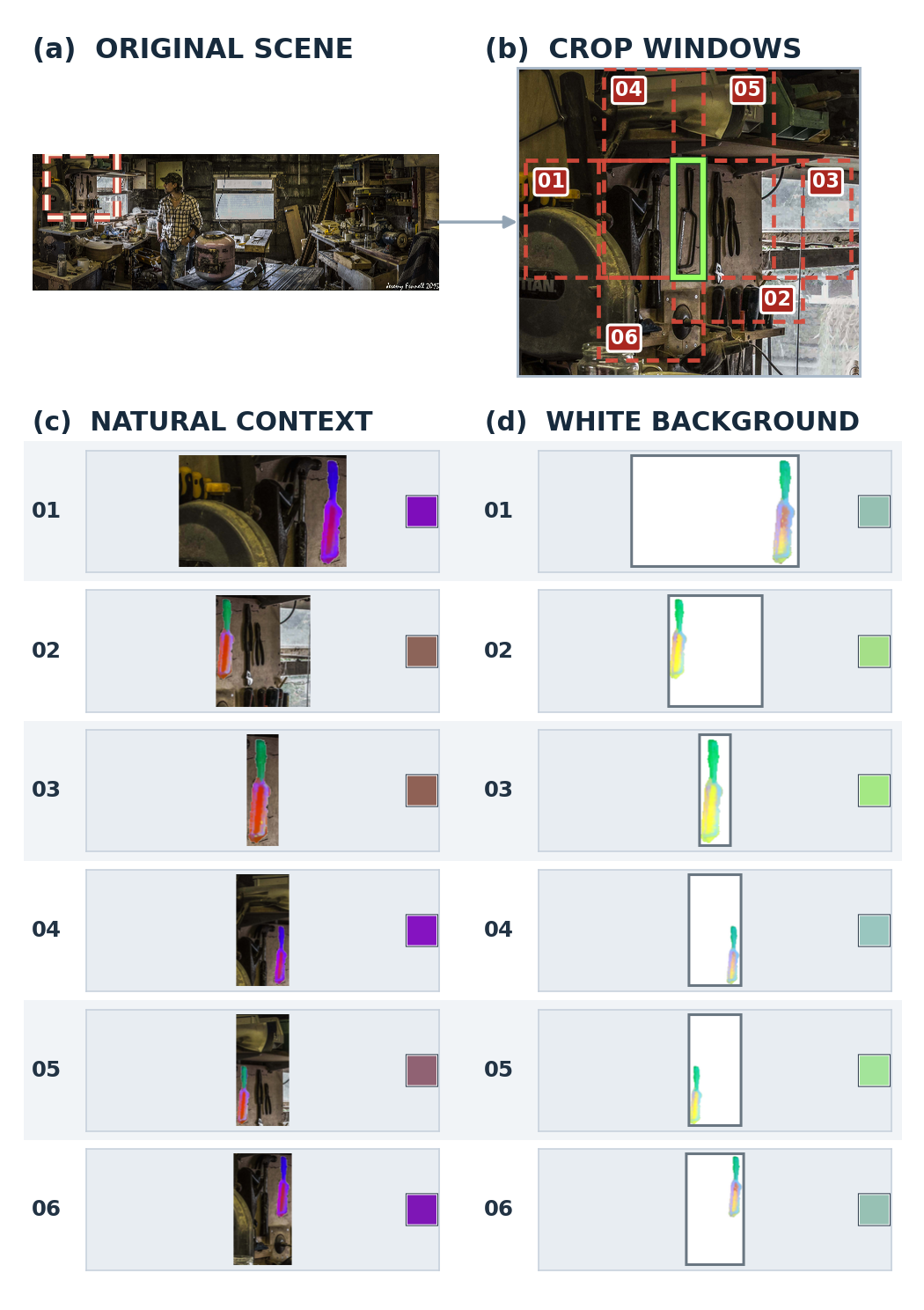}
        \caption{\textbf{Saw.} In natural context (c), crops 01, 04, and 06 have the saw on the right and appear purple; crops 02, 03, and 05 have it on the left and appear brown. With white backgrounds (d), the saws in the left-position crops are green and in the right-position crops are light blue.}
        \label{fig:mspace_saw}
    \end{subfigure}\hfill
    \begin{subfigure}[t]{0.47\textwidth}
        \centering
        \includegraphics[width=\linewidth,height=0.39\textheight,keepaspectratio]{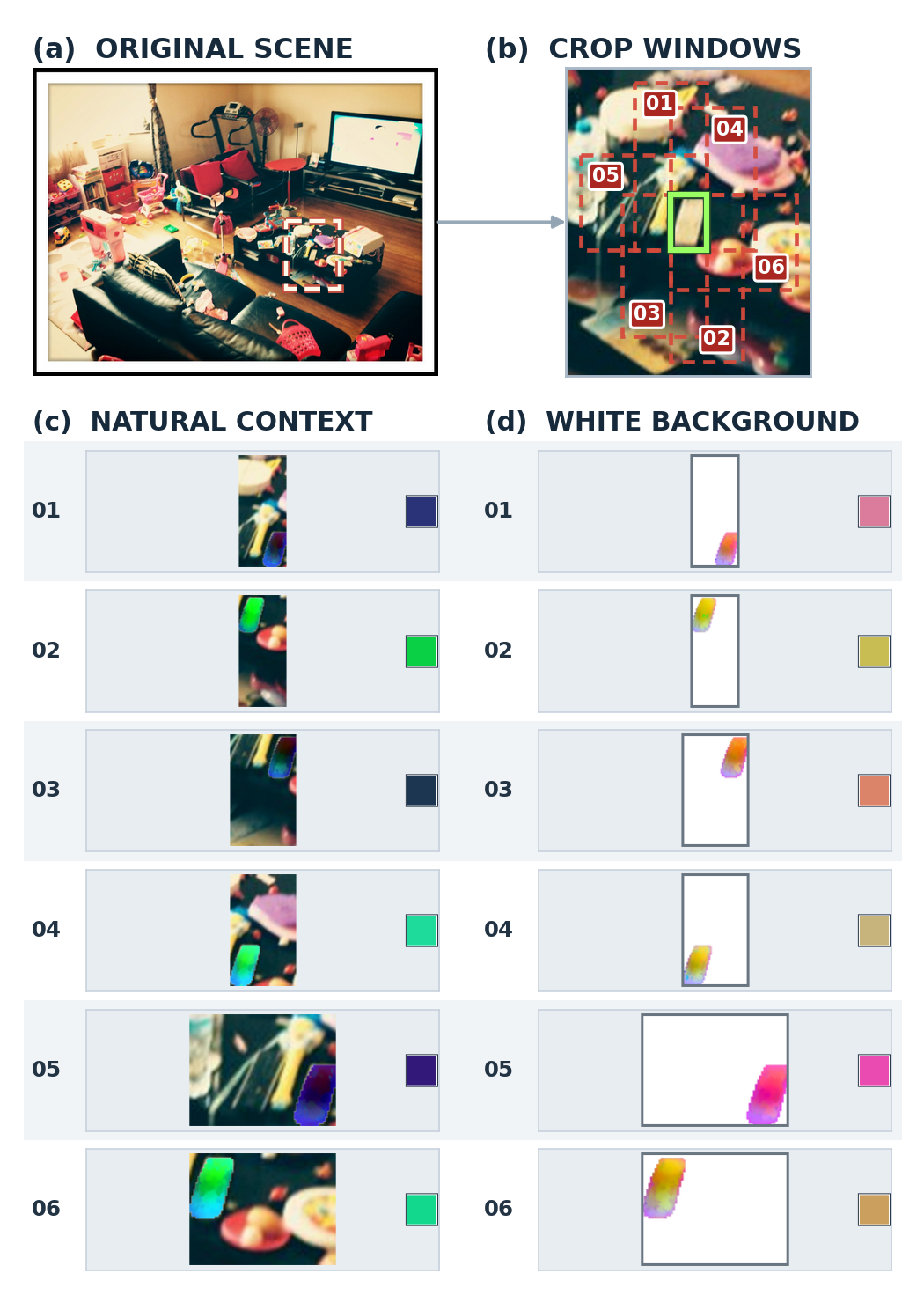}
        \caption{\textbf{TV remote.} In natural context (c), crops 01, 03, and 05 have the remote on the right and appear dark blue; crops 02, 04, and 06 have it on the left and appear bright green. With white backgrounds (d), the corresponding colors are pink and yellow/brown, respectively.}
        \label{fig:mspace_remote}
    \end{subfigure}

    \par\vspace{0.35em}

    \begin{subfigure}[t]{0.47\textwidth}
        \centering
        \includegraphics[width=\linewidth,height=0.39\textheight,keepaspectratio]{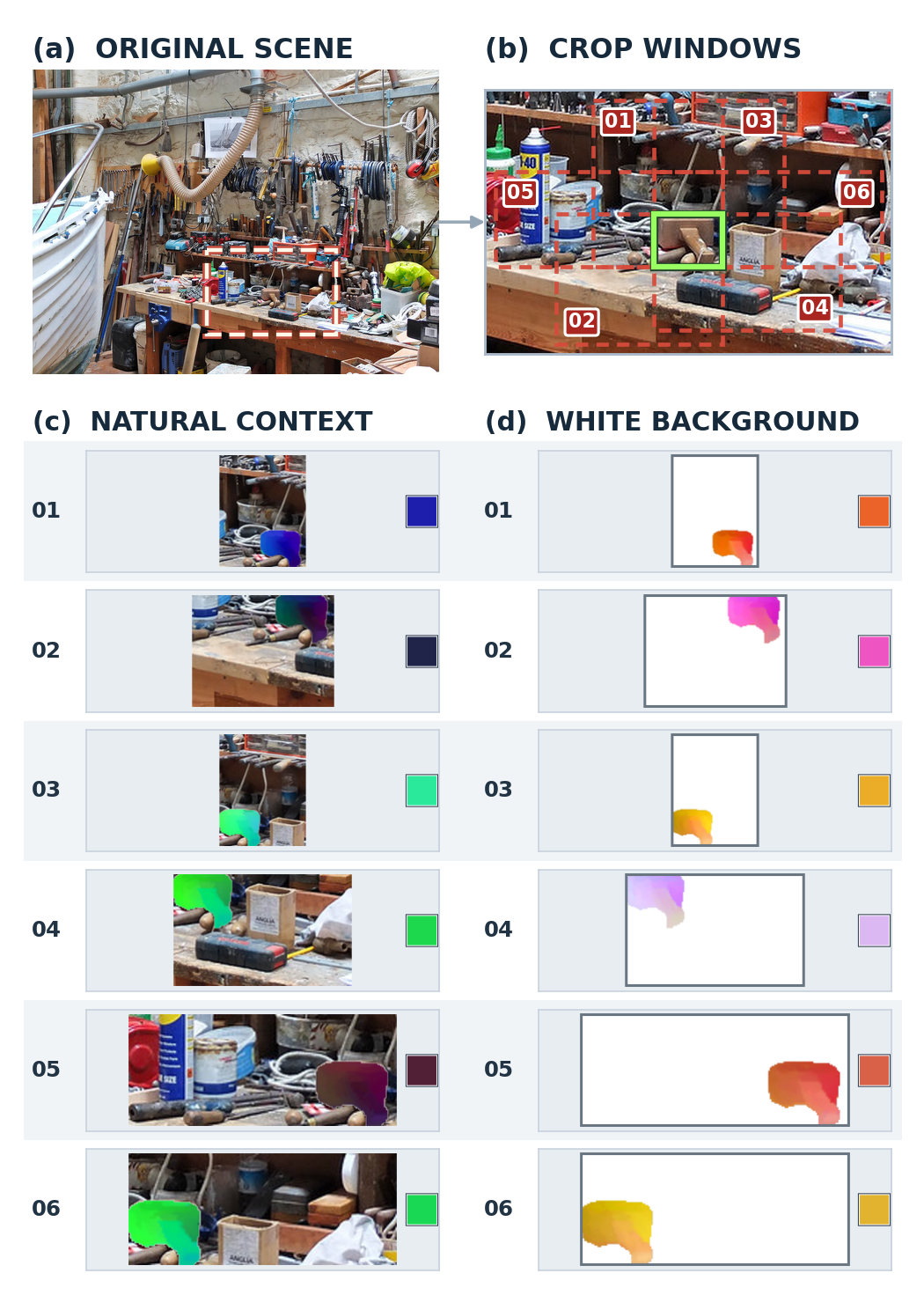}
        \caption{\textbf{Hammer/mallet.} In natural context (c), hammers in the right of crops 01, 02, and 05 have darker blue/red hues, while hammers in the left of crops 03, 04, and 06 are green. With white backgrounds (d), lower-left crops 03 and 06 have yellow hammers, upper crops 02 and 04 have light pink/purple hammers, and lower-right crops 01 and 05 have reddish-orange hammers.}
        \label{fig:mspace_hammer1}
    \end{subfigure}\hfill
    \begin{subfigure}[t]{0.47\textwidth}
        \centering
        \includegraphics[width=\linewidth,height=0.39\textheight,keepaspectratio]{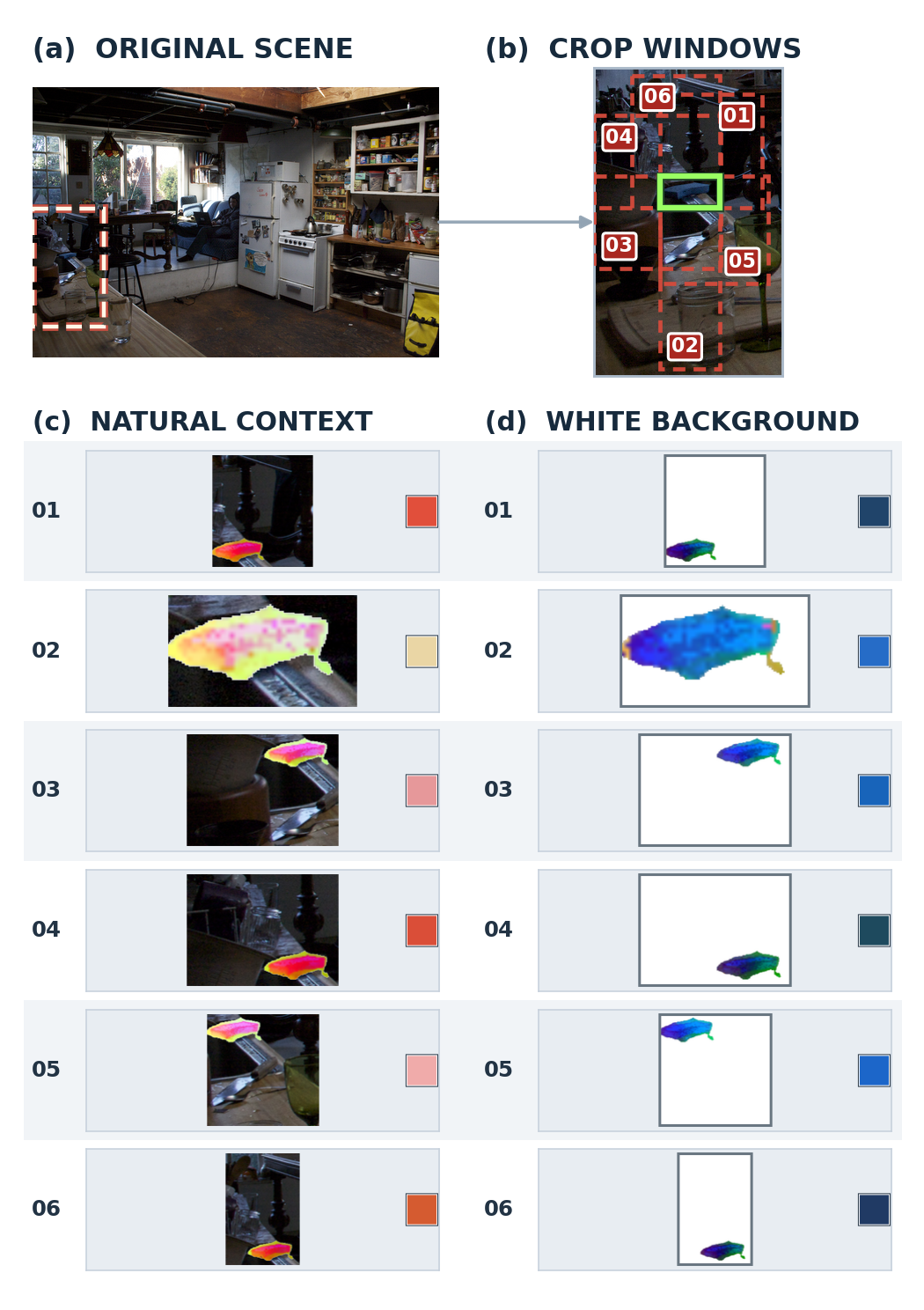}
        \caption{\textbf{Sponge.} In natural context (c), crops 01, 04, and 06 have the sponge near the bottom of the crop that appear dark red; crops 02, 03, and 05 have it near the top that appear pink/yellow. With white backgrounds (d), the lower-position crops 01, 04, 06 have dark blue sponges, whereas the upper-position crops 02, 03, 05 have much lighter blue sponges.}
        \label{fig:mspace_sponge}
    \end{subfigure}

\caption{\textbf{M-space visualizations (Part 1).}
Four object examples showing that DINOv3's crop-to-crop
feature variation is strongly associated with object position,
even after surrounding clutter is removed. Similar colors
correspond to similar feature representations, revealing
position-dependent groupings across crops on both cluttered
and white backgrounds. Colors are comparable across crops
and conditions within each subfigure, but not across
subfigures. Some views in (c) and (d) are zoomed in or
cropped for clarity; the complete crop-window geometry
is shown in (b).}

    \label{fig:mspace_page1}
\end{figure*}

\begin{figure*}[p]
    \centering
    \captionsetup[subfigure]{font=footnotesize,skip=2pt}

    \begin{subfigure}[t]{0.47\textwidth}
        \centering
        \includegraphics[width=\linewidth,height=0.39\textheight,keepaspectratio]{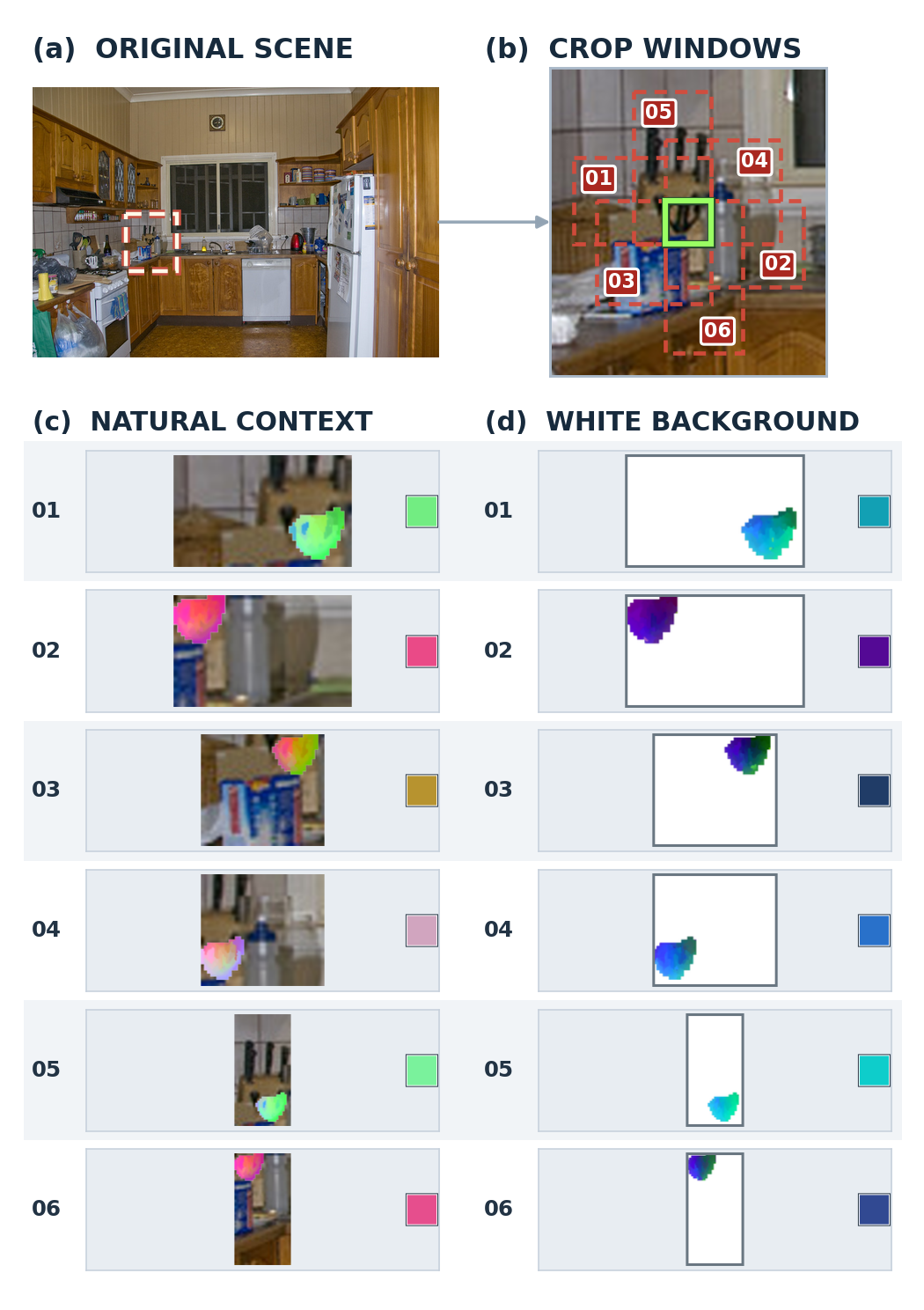}
        \caption{\textbf{Scissors.} In natural context (c), scissors in lower-right crops 01 and 05 appear bright green, whereas in upper-left crops 02 and 06 they appear pink. With white backgrounds (d), crops 01, 04, and 05, with the scissors lower in the crop, are light blue; upper-position crops 02, 03, and 06 are darker blue/purple.}
        \label{fig:mspace_scissors}
    \end{subfigure}\hfill
    \begin{subfigure}[t]{0.47\textwidth}
        \centering
        \includegraphics[width=\linewidth,height=0.39\textheight,keepaspectratio]{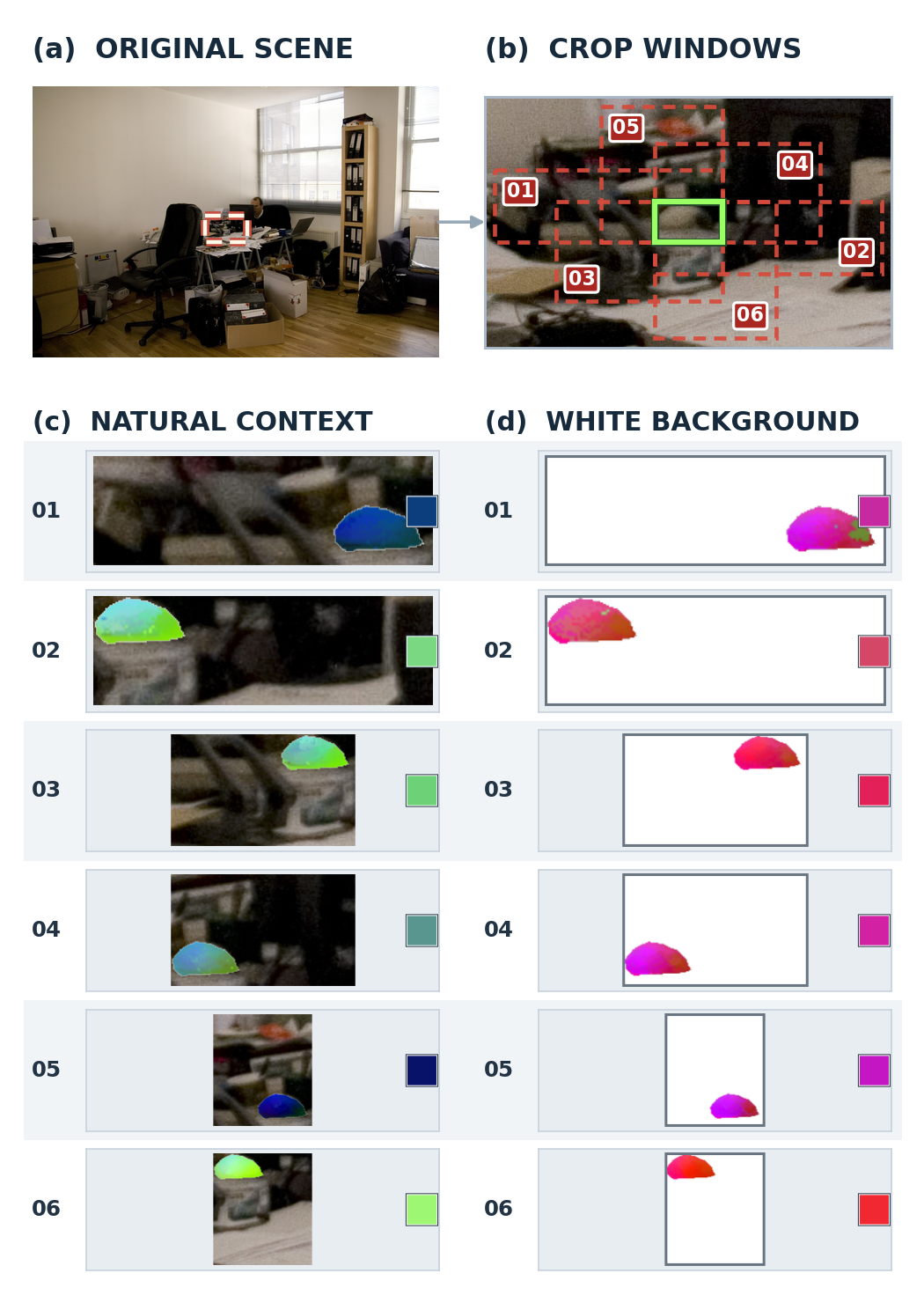}
        \caption{\textbf{Computer mouse.} In natural context (c), crops 01, 04, and 05 place the mouse near the bottom and appear blue; crops 02, 03, and 06 place it near the top and appear green. With white backgrounds (d), the corresponding colors are magenta and red, respectively.}
        \label{fig:mspace_computer_mouse}
    \end{subfigure}

    \par\vspace{0.35em}

    \begin{subfigure}[t]{0.47\textwidth}
        \centering
        \includegraphics[width=\linewidth,height=0.39\textheight,keepaspectratio]{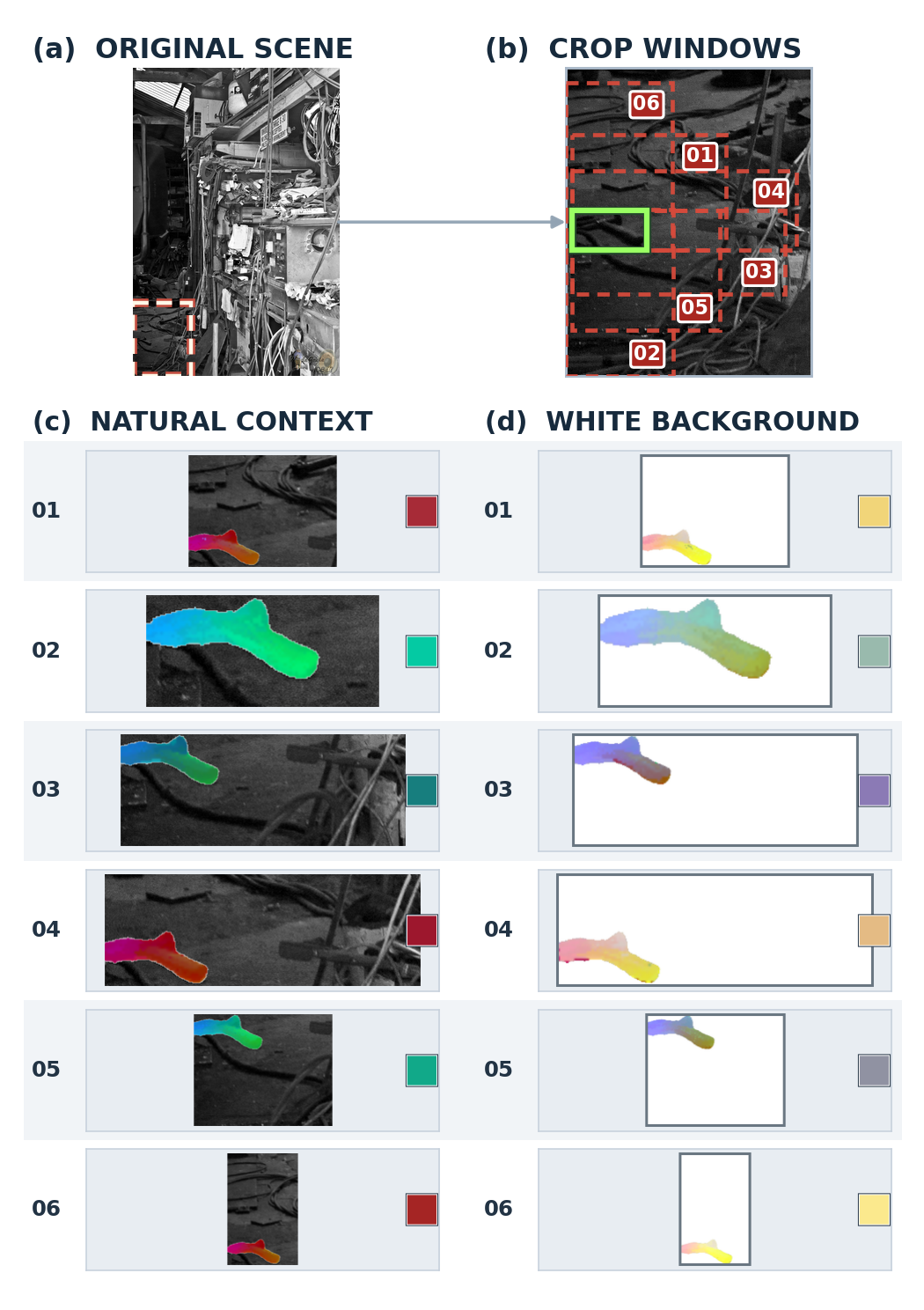}
        \caption{\textbf{Hammer/mallet.} In natural context (c), hammers in upper-left crops 02, 03, and 05 appear turquoise, while in lower-left crops 01, 04, and 06 they appear red. With white backgrounds (d), the hammers in upper-left crops 02, 03, 05 are light purple/green and the ones in lower-left crops 01, 04, 06 are yellow.}
        \label{fig:mspace_hammer2}
    \end{subfigure}\hfill
    \begin{subfigure}[t]{0.47\textwidth}
        \centering
        \includegraphics[width=\linewidth,height=0.39\textheight,keepaspectratio]{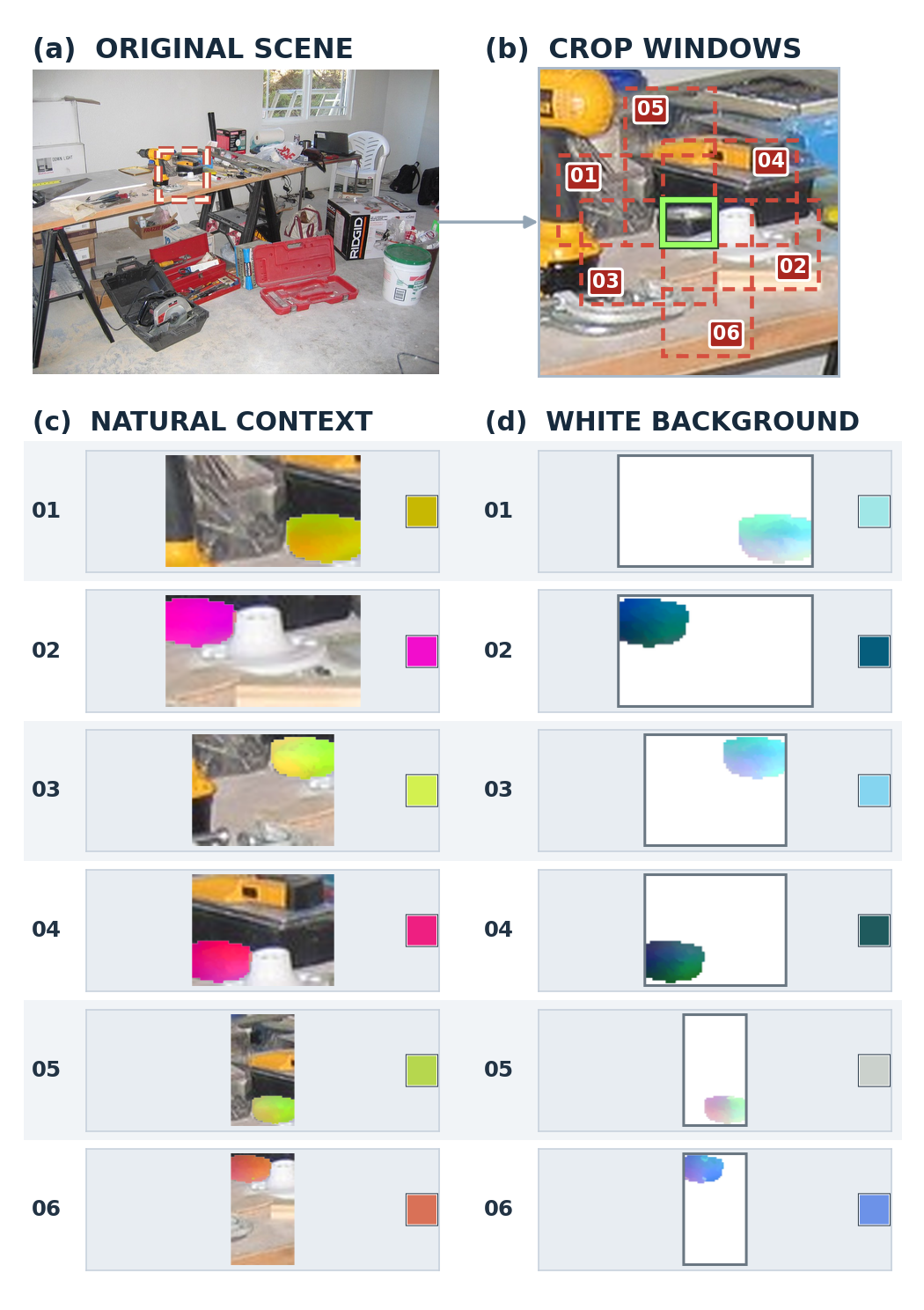}
        \caption{\textbf{Tape roll.} In natural context (c), tape rolls in right-position crops 01, 03, and 05 appear yellow/green, while ones in left-position crops 02, 04, and 06 appear pink. With white backgrounds (d), the tape rolls in left-position crops are dark blue/green and the ones in right-position crops are light blue/gray.}
        \label{fig:mspace_tape}
    \end{subfigure}

\caption{\textbf{M-space visualizations (Part 2).}
Four additional objects showing that DINOv3's feature
representations remain sensitive to object position
within the crop, even without surrounding clutter.
Crops with similar object positions have similar
colors, supporting position-dependent variation rather
than variation driven solely by clutter. Colors are
comparable across crops and conditions within each
subfigure, but not across subfigures. Some views in
(c) and (d) are zoomed in or cropped for clarity;
the full crop-window geometry is shown in (b).}

    \label{fig:mspace_page2}
\end{figure*}

\paragraph{Additional M-space examples.}
Figures~\ref{fig:mspace_page1} and~\ref{fig:mspace_page2} extend the
glasses example in \cref{fig:mspace} to eight different objects.
Feature colors vary with object position even on white backgrounds,
suggesting that DINOv3's remaining crop-to-crop feature variation
is influenced much more by object position instead of surrounding clutter alone.
Colors are comparable only within each object subplot.

\clearpage

\FloatBarrier

\clearpage

\clearpage
\clearpage

\clearpage

\twocolumn[{%
\section{\datasetname{} Examples}
\label{sec:dataset_examples}
\vspace{0.4em}
\begin{minipage}{\textwidth}
\centering
\includegraphics[width=\textwidth,height=0.8\textheight,keepaspectratio]{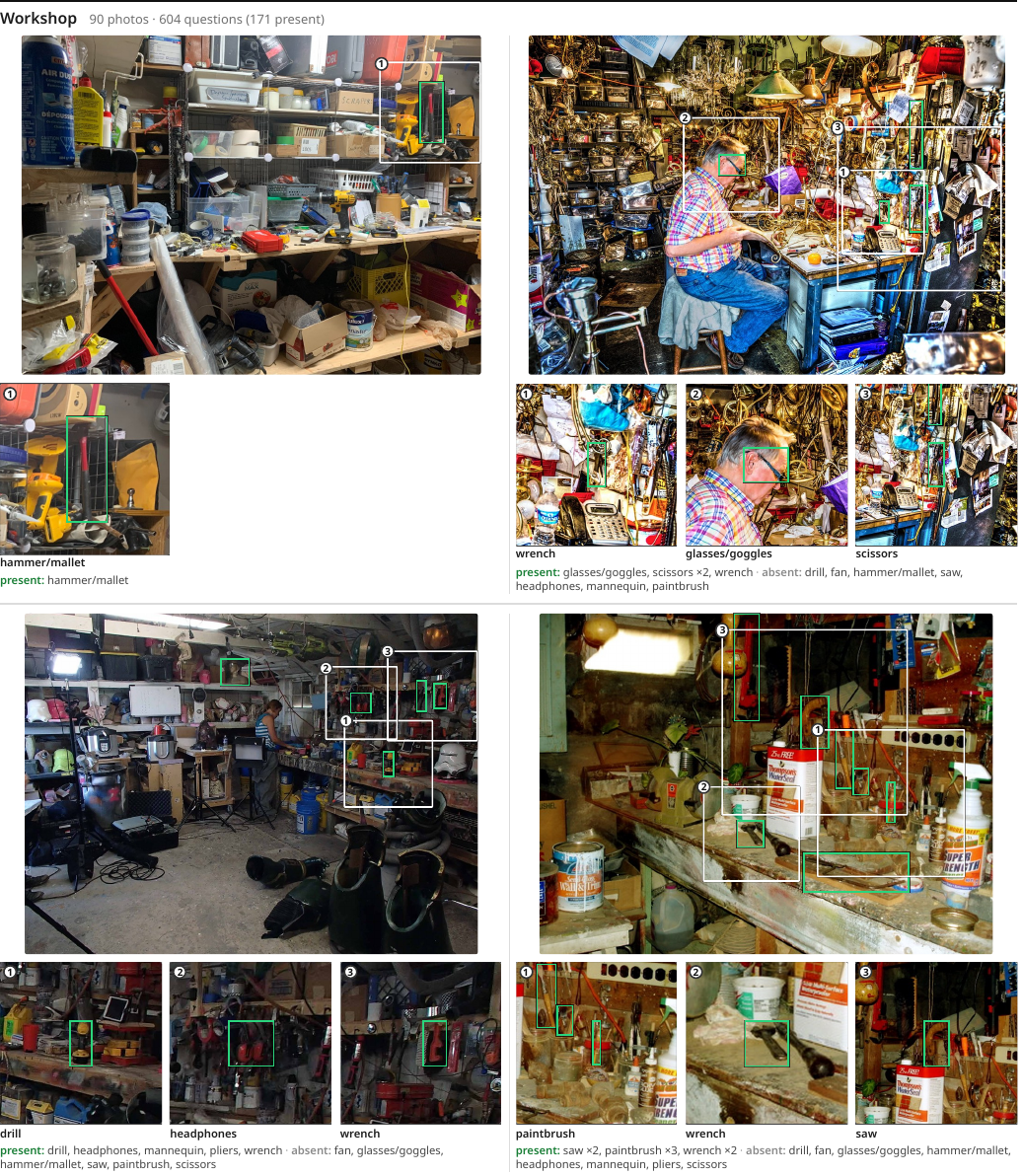}
\captionof{figure}{\textbf{Example photos: workshops.}
    Green boxes are ground truth. Numbered outlines mark present objects smaller than 1.5\% of the image (up to three per
    photo), enlarged below the photo. Under each image are all the questions asked about the photo, split into present
    and absent objects ($\times N$: number of instances).}
\label{fig:supp_gallery_1}
\end{minipage}
}]

\begin{figure*}[p]
    \centering
    \includegraphics[width=\textwidth,height=0.9\textheight,keepaspectratio]{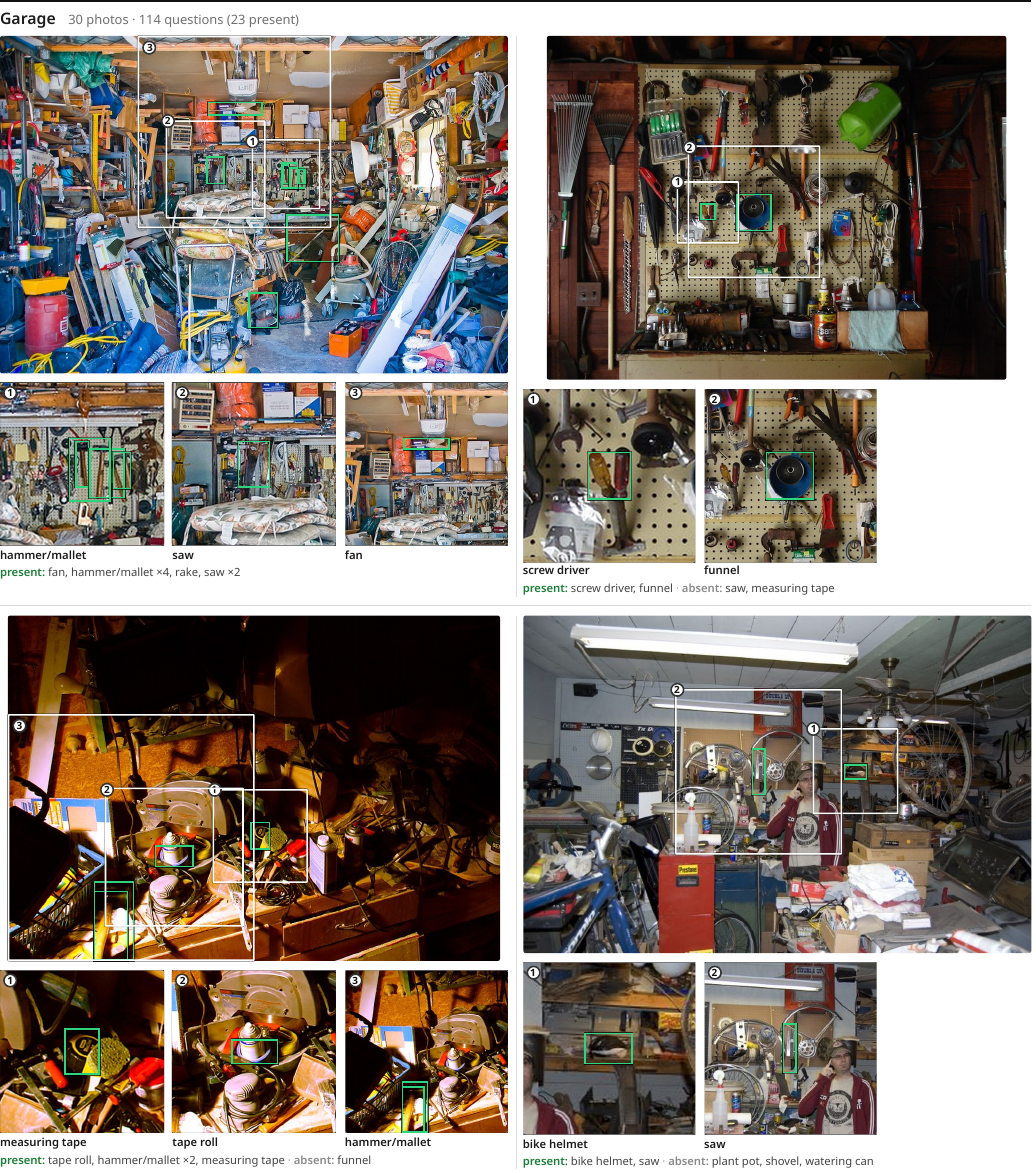}
    \caption{\textbf{Example photos: garages.} As in \cref{fig:supp_gallery_1}.}
    \label{fig:supp_gallery_2}
\end{figure*}

\begin{figure*}[p]
    \centering
    \includegraphics[width=\textwidth,height=0.9\textheight,keepaspectratio]{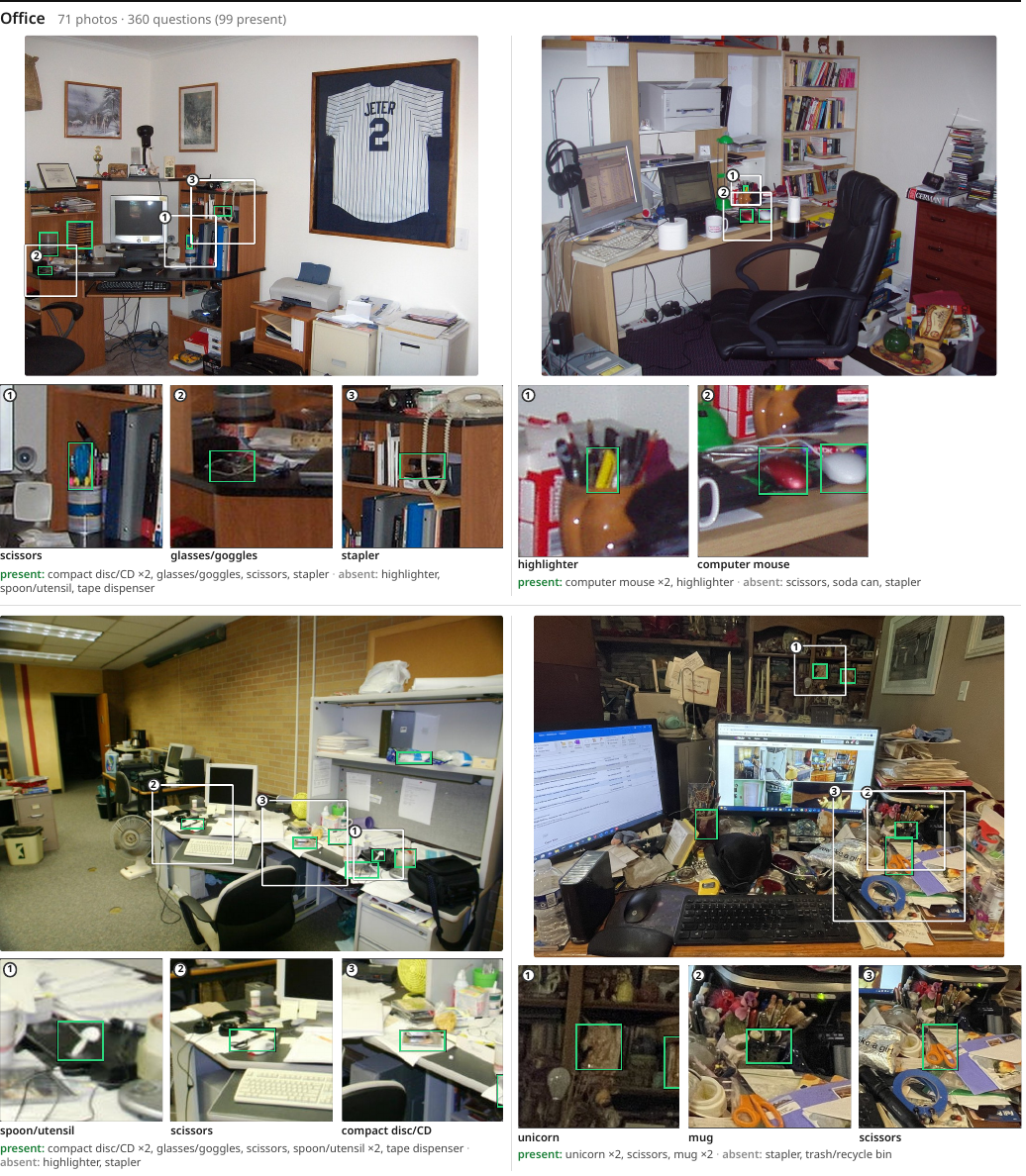}
    \caption{\textbf{Example photos: offices.} As in \cref{fig:supp_gallery_1}.}
    \label{fig:supp_gallery_3}
\end{figure*}

\begin{figure*}[p]
    \centering
    \includegraphics[width=\textwidth,height=0.9\textheight,keepaspectratio]{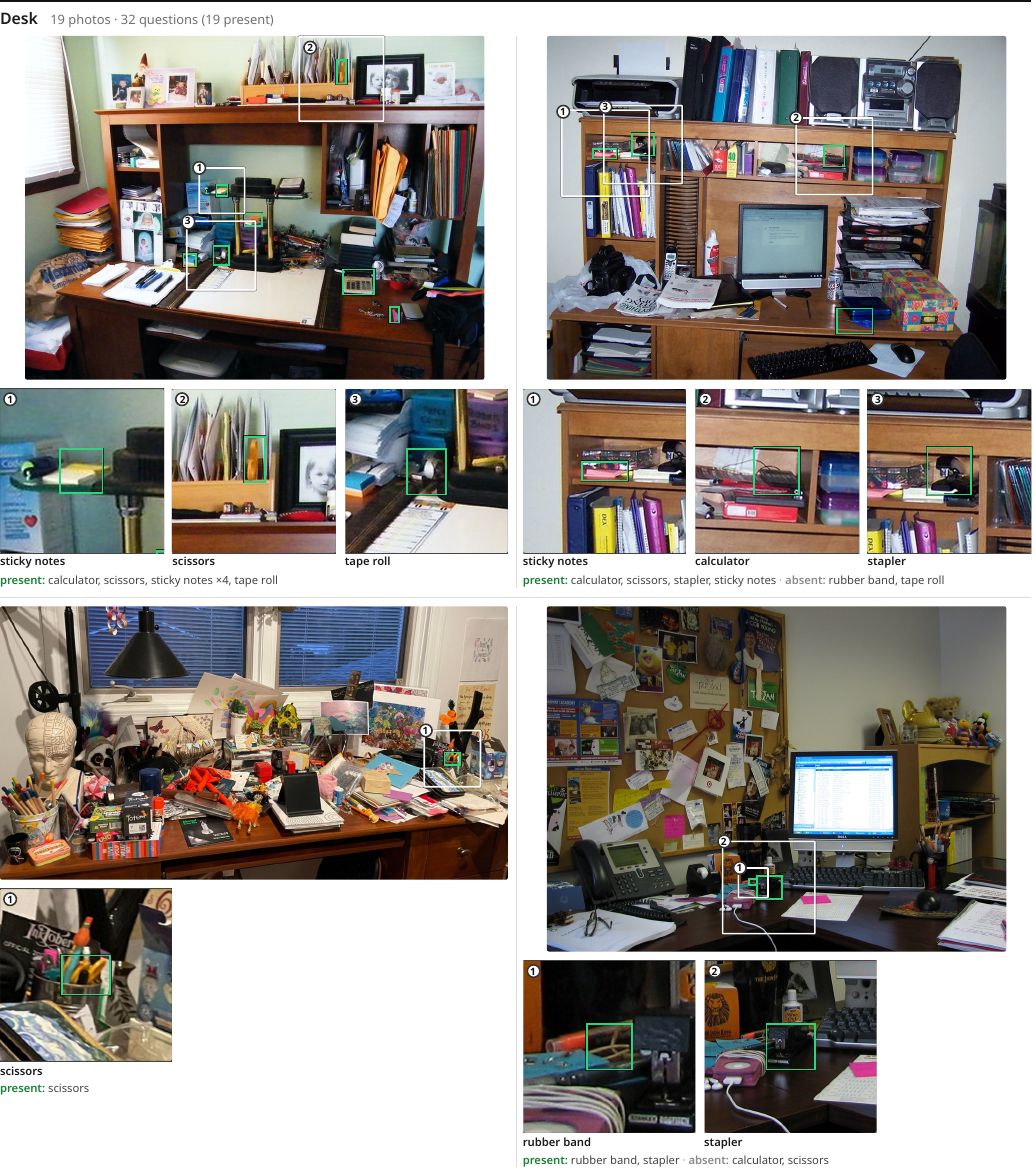}
    \caption{\textbf{Example photos: desks.} As in \cref{fig:supp_gallery_1}.}
    \label{fig:supp_gallery_4}
\end{figure*}

\begin{figure*}[p]
    \centering
    \includegraphics[width=\textwidth,height=0.9\textheight,keepaspectratio]{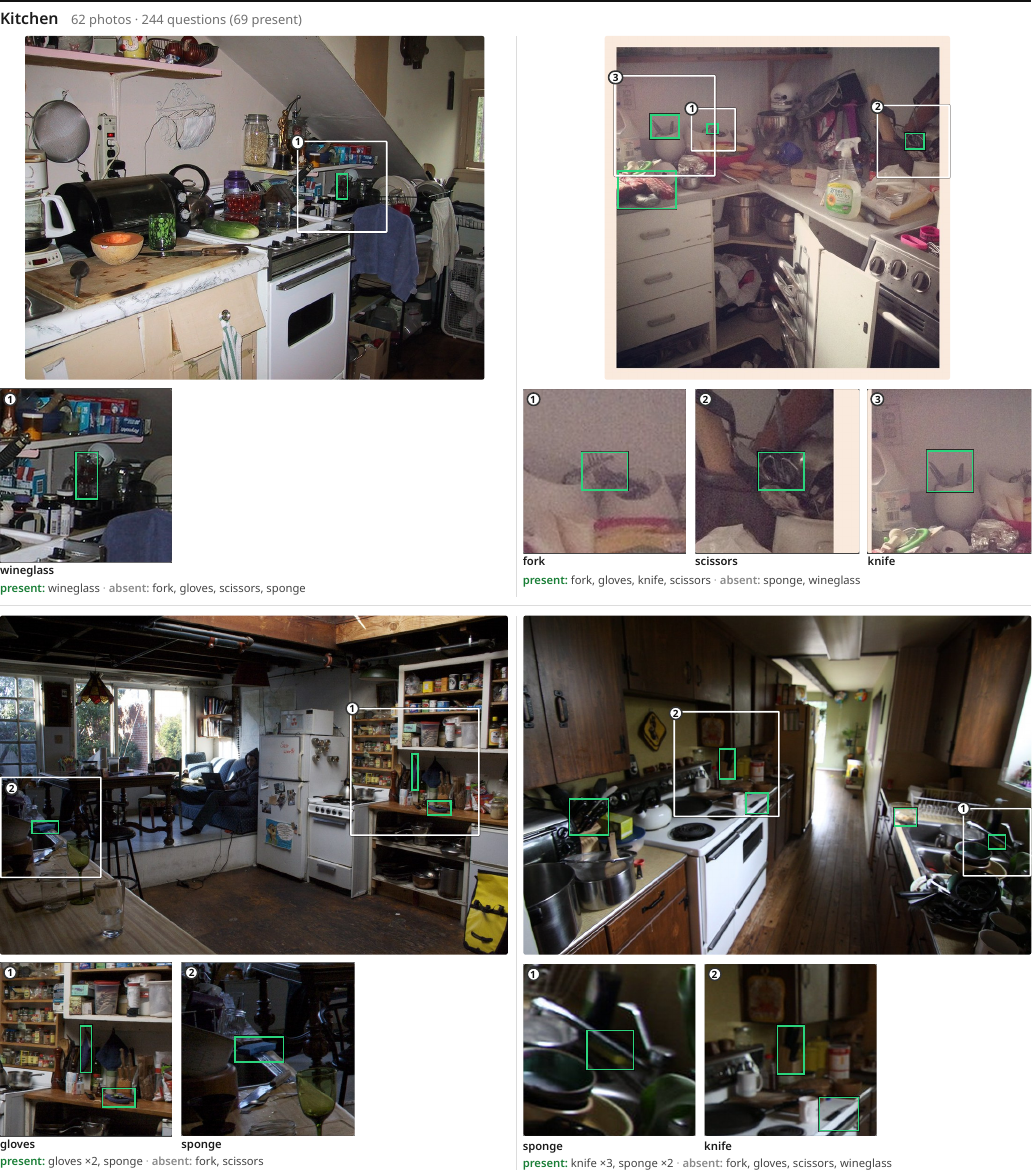}
    \caption{\textbf{Example photos: kitchens.} As in \cref{fig:supp_gallery_1}.}
    \label{fig:supp_gallery_5}
\end{figure*}

\begin{figure*}[p]
    \centering
    \includegraphics[width=\textwidth,height=0.9\textheight,keepaspectratio]{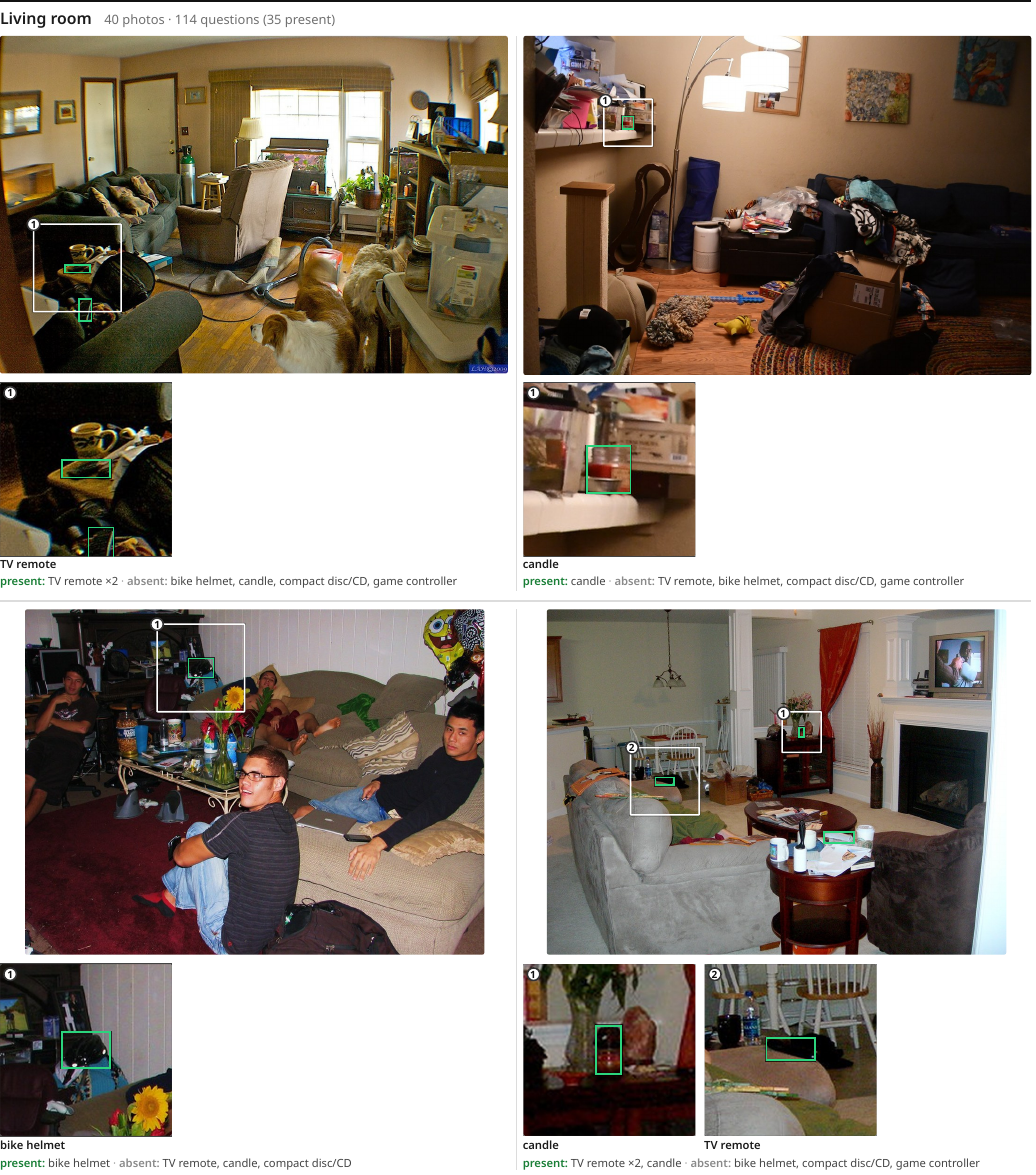}
    \caption{\textbf{Example photos: living rooms.} As in \cref{fig:supp_gallery_1}.}
    \label{fig:supp_gallery_6}
\end{figure*}

\begin{figure*}[p]
    \centering
    \includegraphics[width=\textwidth,height=0.9\textheight,keepaspectratio]{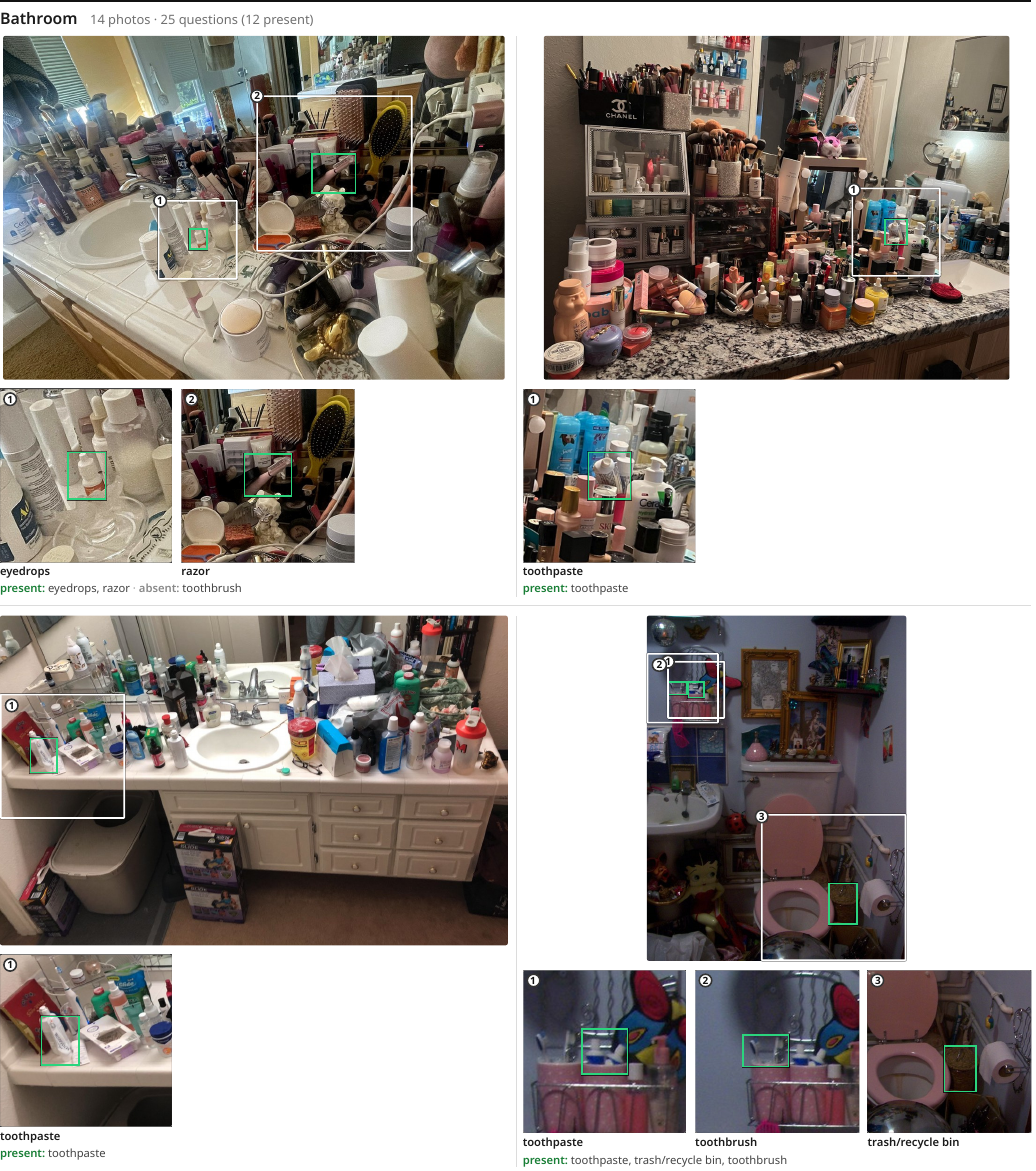}
    \caption{\textbf{Example photos: bathrooms.} As in \cref{fig:supp_gallery_1}.}
    \label{fig:supp_gallery_7}
\end{figure*}

\begin{figure*}[p]
    \centering
    \includegraphics[width=\textwidth,height=0.9\textheight,keepaspectratio]{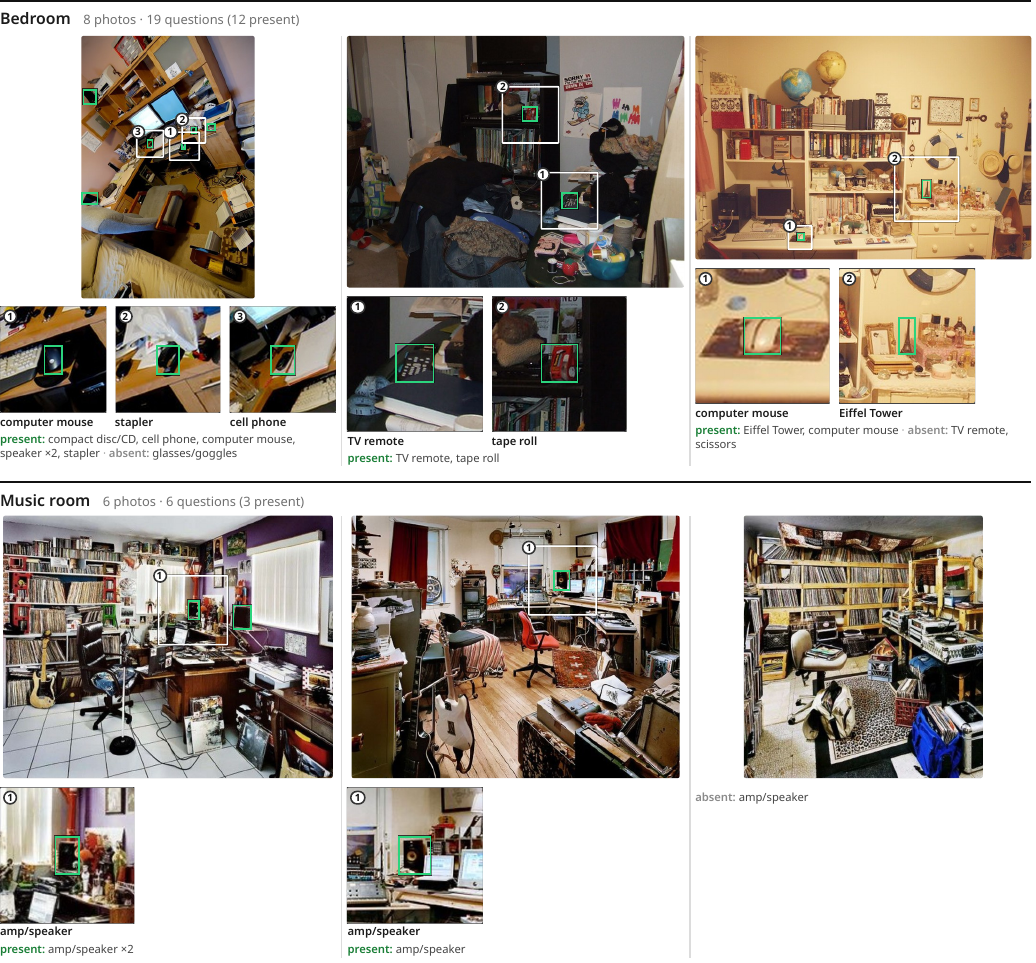}
    \caption{\textbf{Example photos: bedrooms and music rooms.} As in \cref{fig:supp_gallery_1}.}
    \label{fig:supp_gallery_8}
\end{figure*}

\begin{figure*}[p]
    \centering
    \includegraphics[width=\textwidth,height=0.9\textheight,keepaspectratio]{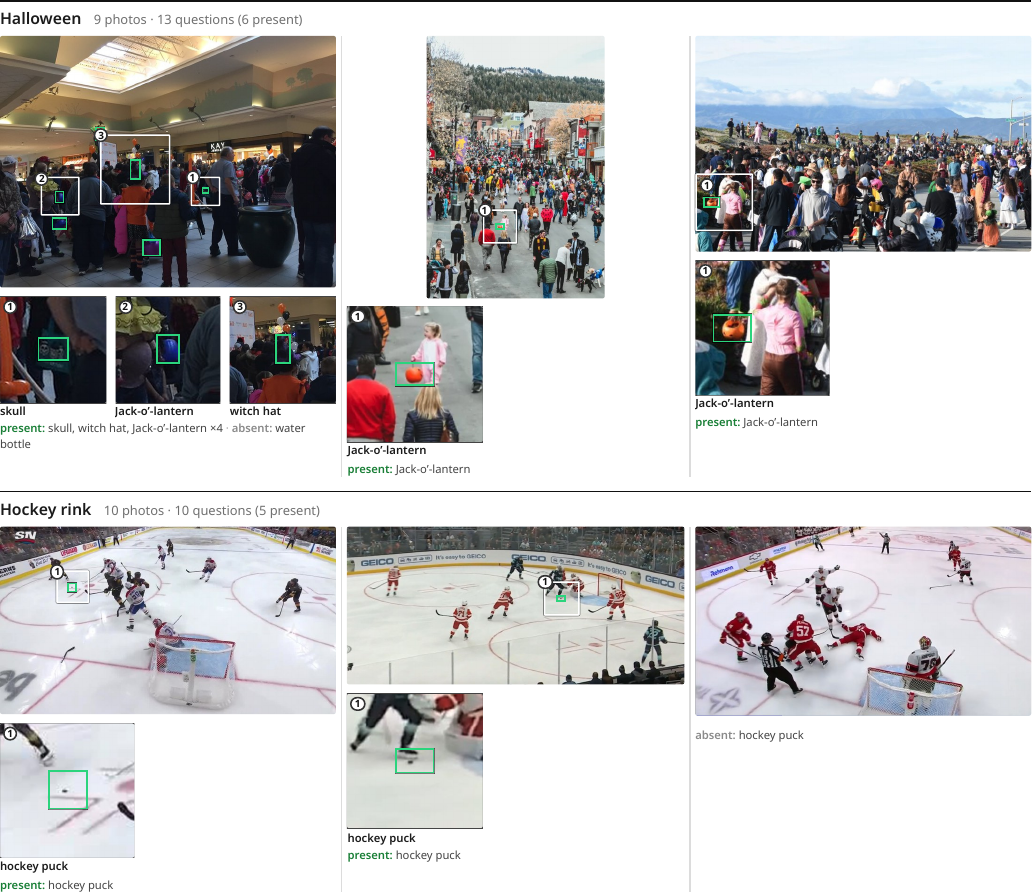}
    \caption{\textbf{Example photos: Halloween and ice hockey rinks.} As in
    \cref{fig:supp_gallery_1}. The hockey puck's box in the first rink photo covers 0.14\% of the image.}
    \label{fig:supp_gallery_9}
\end{figure*}

\begin{figure*}[p]
    \centering
    \includegraphics[width=\textwidth,height=0.9\textheight,keepaspectratio]{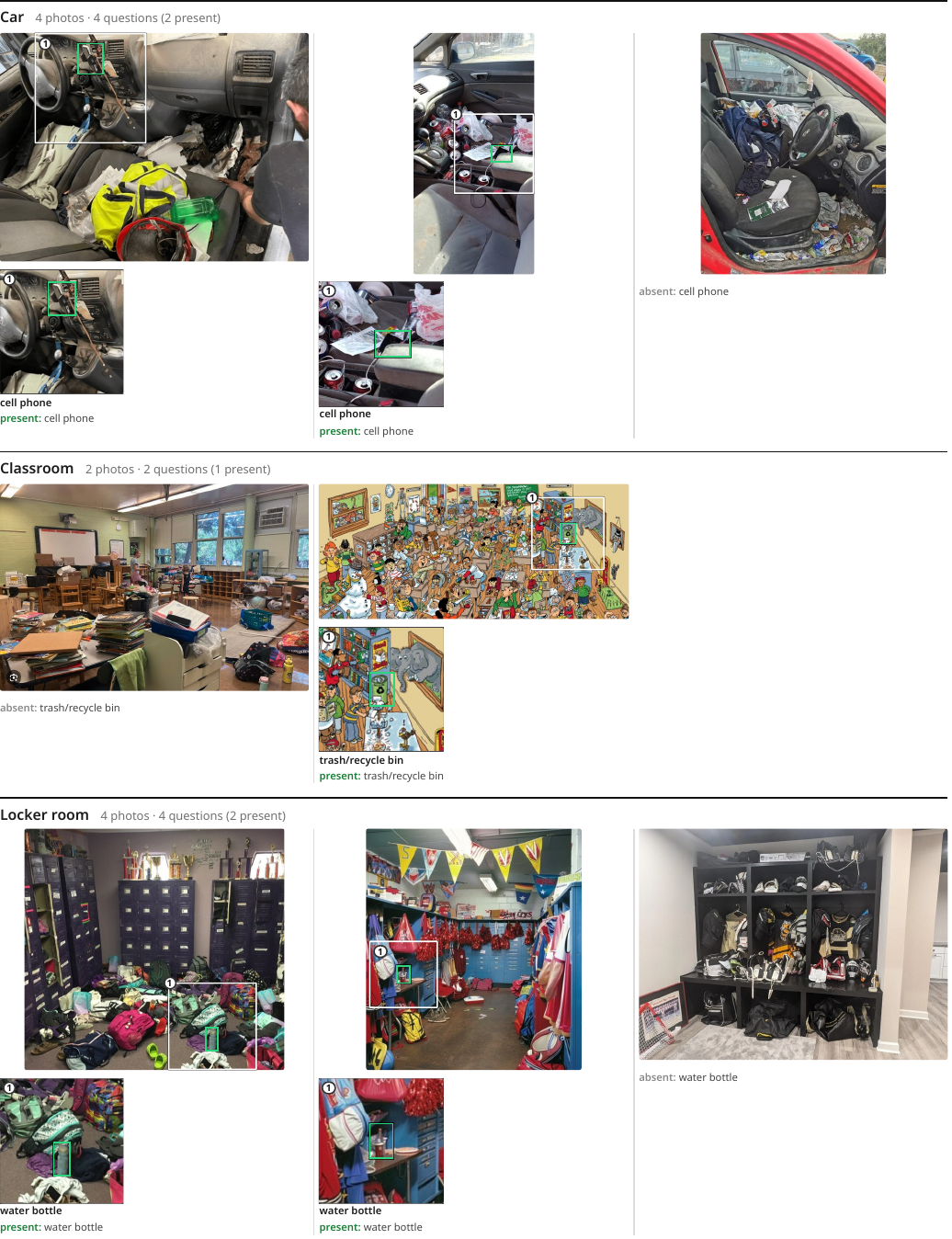}
    \caption{\textbf{Example photos: car interiors, classrooms, and locker rooms.} As in \cref{fig:supp_gallery_1}.}
    \label{fig:supp_gallery_10}
\end{figure*}

\begin{figure*}[p]
    \centering
    \includegraphics[width=\textwidth,height=0.86\textheight,keepaspectratio]{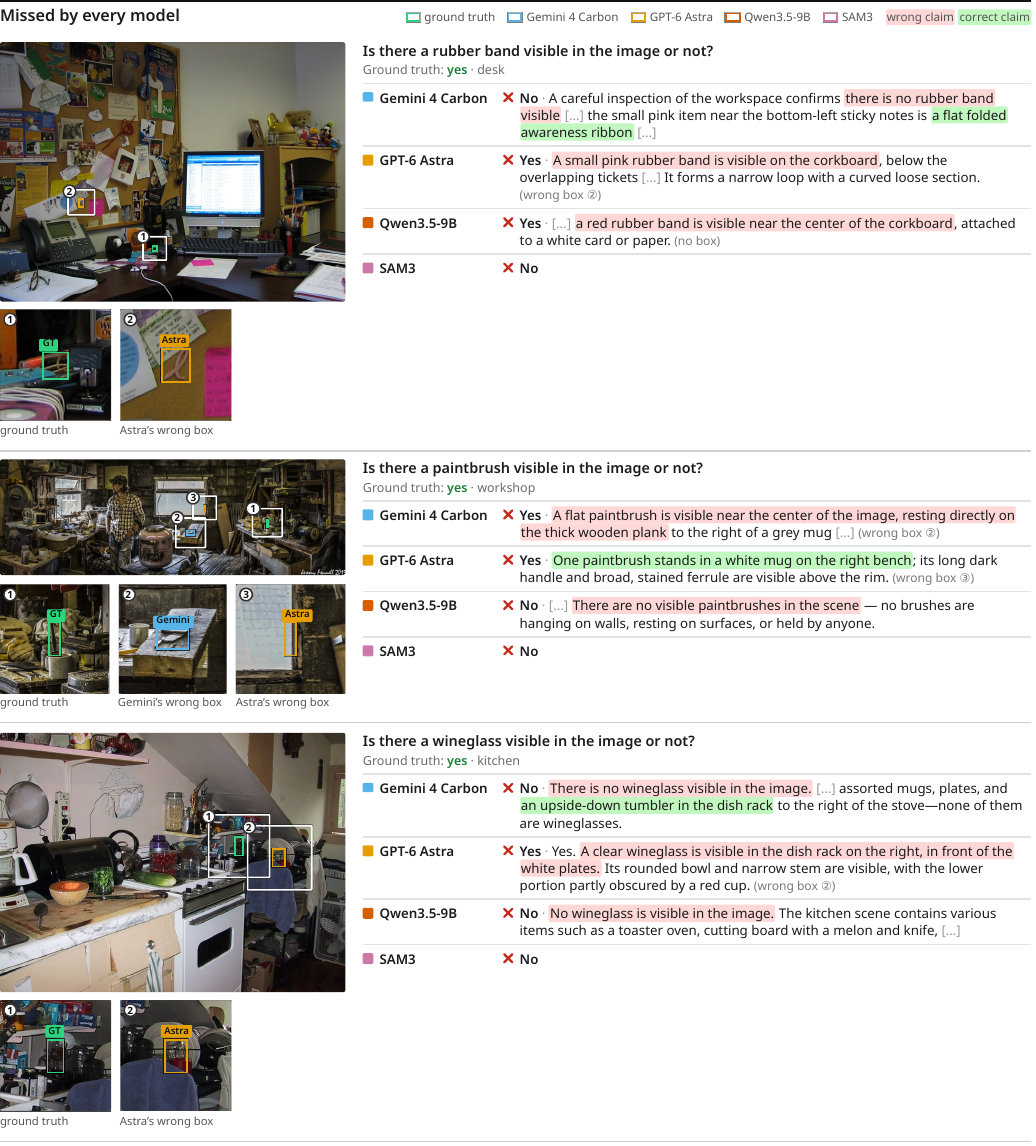}
    \caption{\textbf{Missed by every model.} Each row is one question: the photo with
    every box, numbered close-ups, and each model's answer. Quotes are abridged ([\ldots]); wrong claims are
    highlighted in pink and correct claims in green. A \emph{correct box} matches a ground-truth box under
    the bounding-box evaluation criterion described in Section~\ref{sec:evaluation_protocol}; a \emph{wrong box} matches none.
    SAM3 outputs only boxes; it counts as answering Yes when it outputs one, and its
    box scores are in parentheses. \checkmark{} marks a correct box for a present object, or a No for an absent one.
    Object names are those of \cref{tab:object_distribution}, also where the question used other wording
    (\eg, ``hand saw'' is shown as ``saw'').}
    \label{fig:supp_examples_missed}
\end{figure*}

\begin{figure*}[p]
    \centering
    \includegraphics[width=\textwidth,height=0.88\textheight,keepaspectratio]{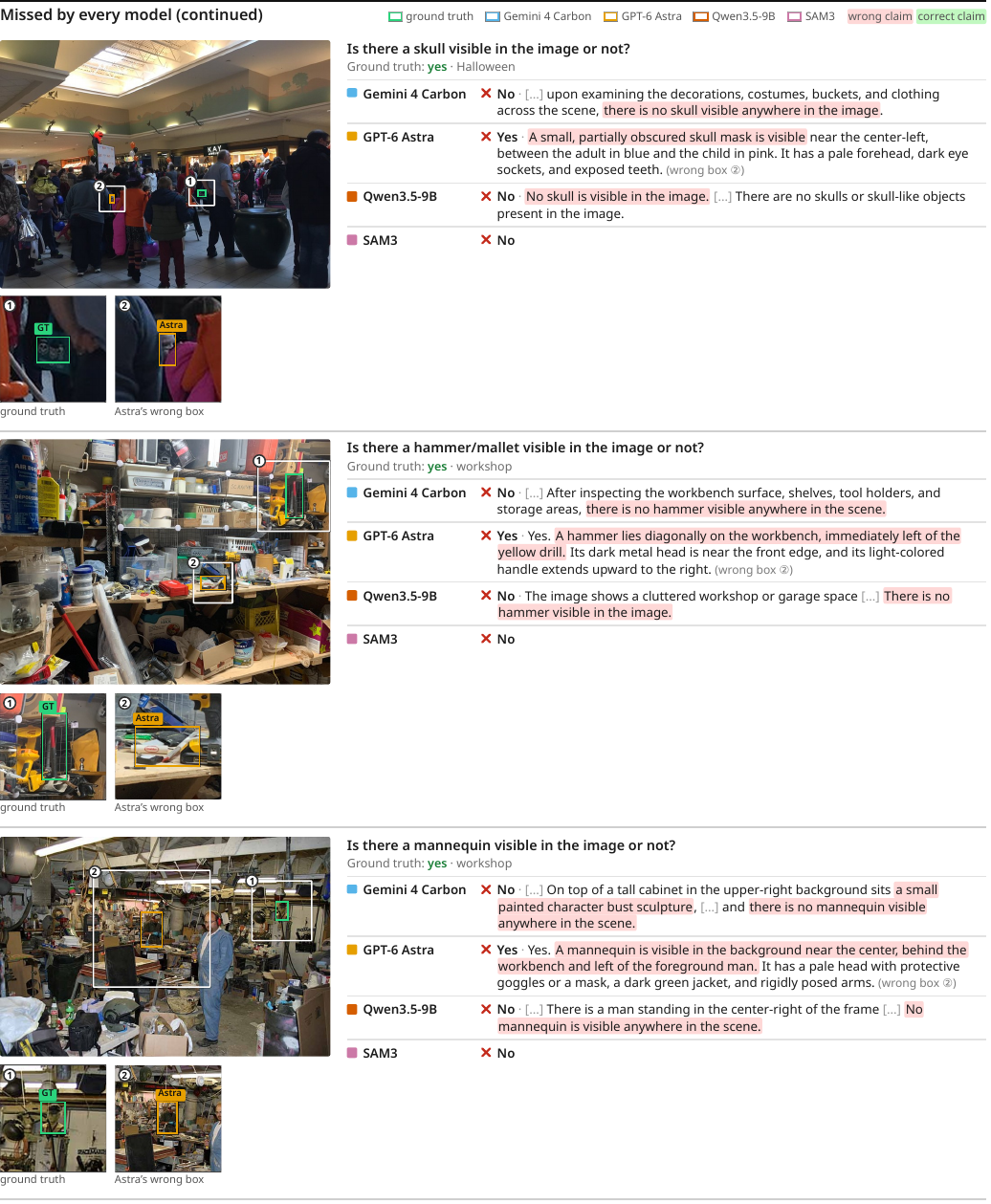}
    \caption{\textbf{Missed by every model} (continued from \cref{fig:supp_examples_missed}).}
    \label{fig:supp_examples_missed2}
\end{figure*}

\begin{figure*}[p]
    \centering
    \includegraphics[width=\textwidth,height=0.88\textheight,keepaspectratio]{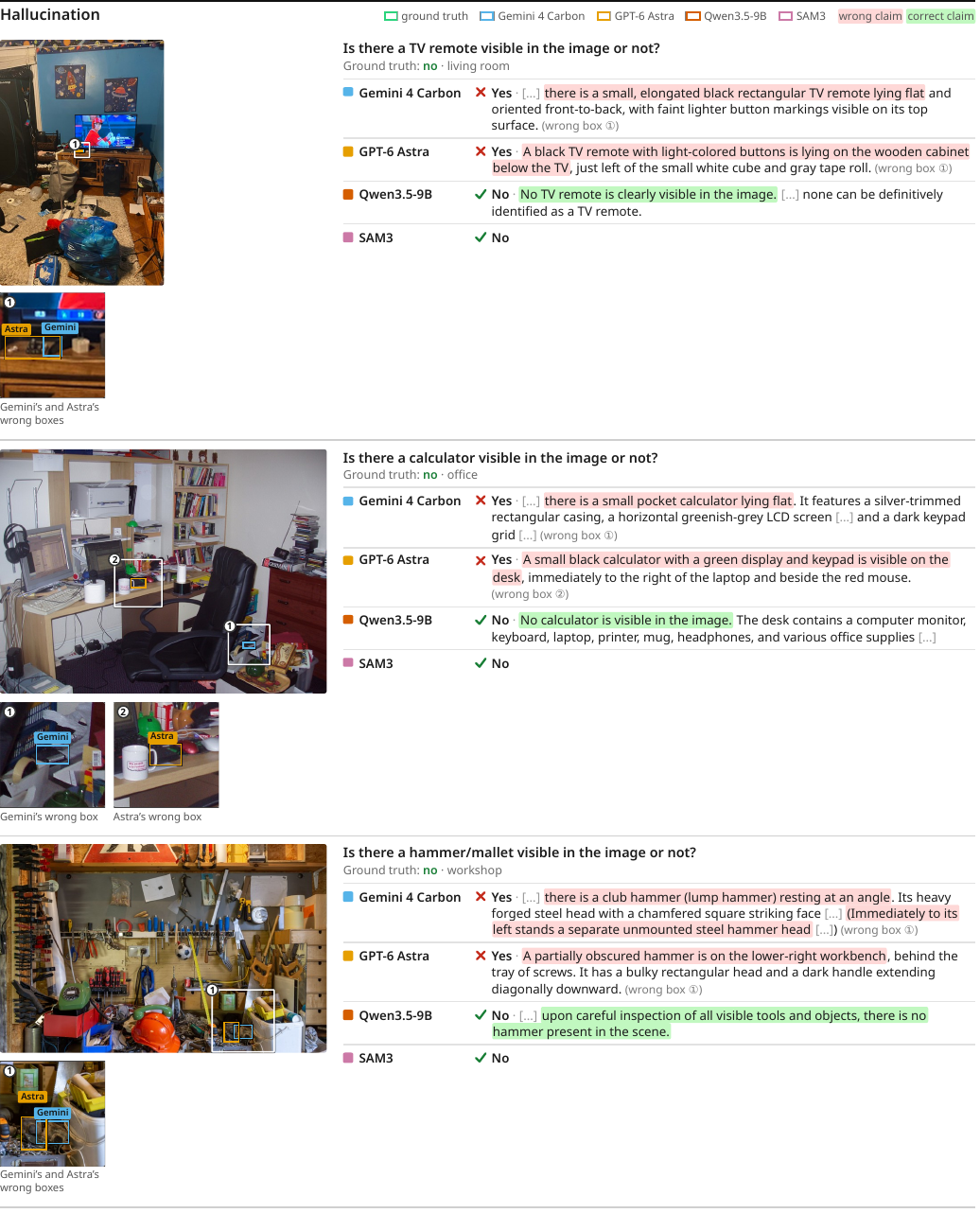}
    \caption{\textbf{Hallucination.} The object is absent, but Gemini 4 Carbon and
    GPT-6 Astra describe it and box something else. Format as in \cref{fig:supp_examples_missed}.}
    \label{fig:supp_examples_halluc1}
\end{figure*}

\begin{figure*}[p]
    \centering
    \includegraphics[width=\textwidth,height=0.88\textheight,keepaspectratio]{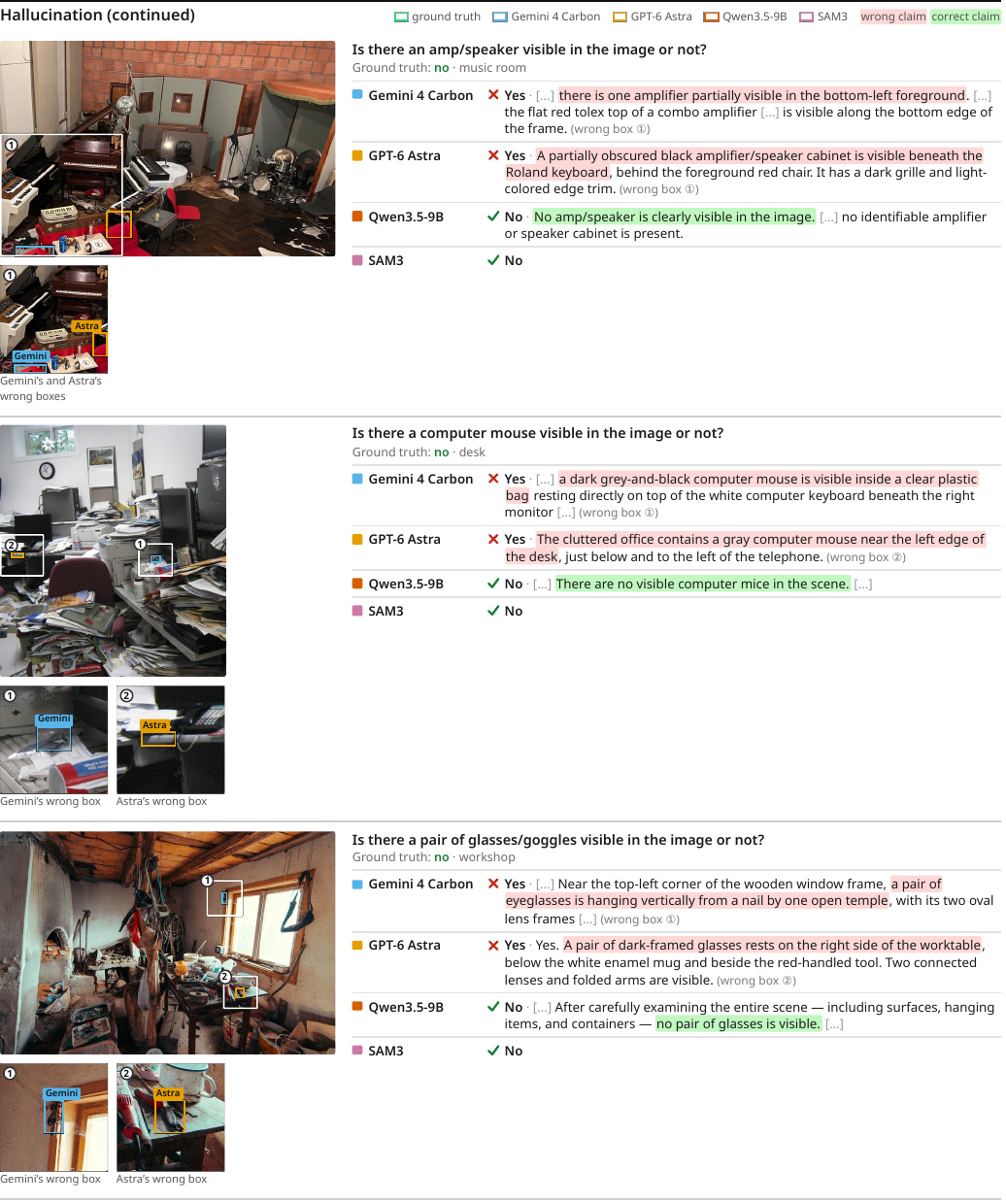}
    \caption{\textbf{Hallucination} (continued from \cref{fig:supp_examples_halluc1}).}
    \label{fig:supp_examples_halluc2}
\end{figure*}

\begin{figure*}[p]
    \centering
    \includegraphics[width=\textwidth,height=0.86\textheight,keepaspectratio]{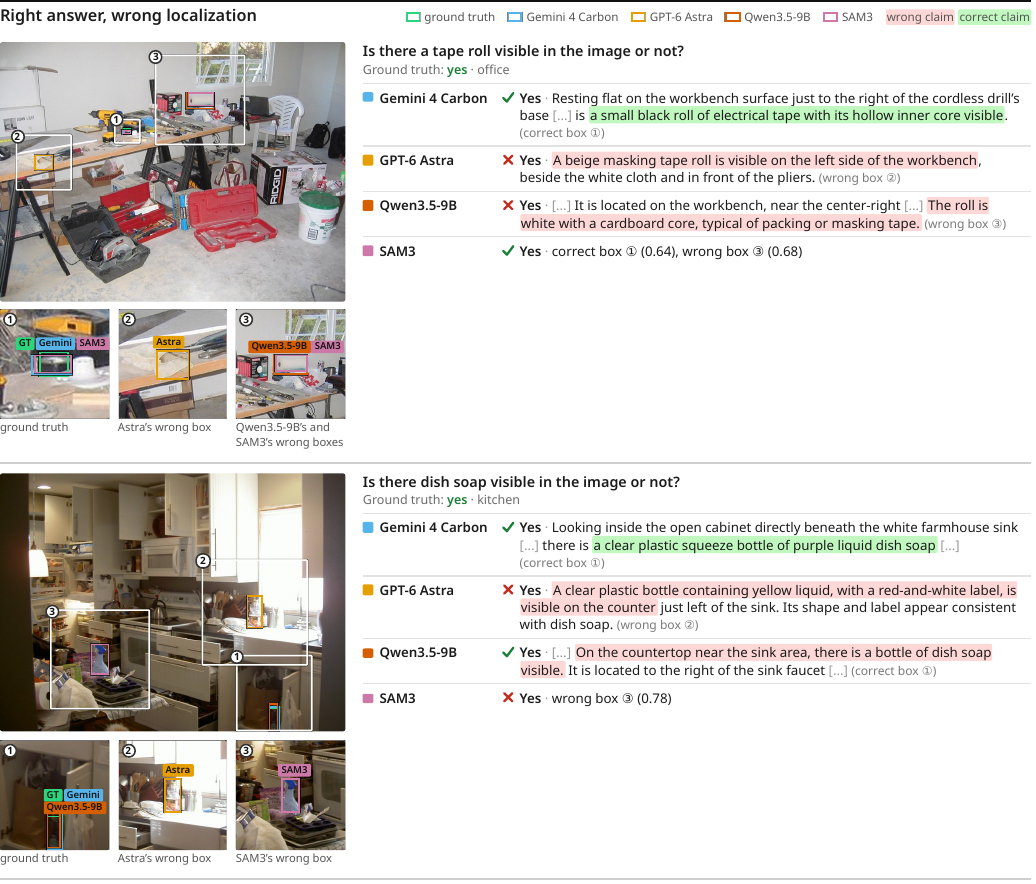}
    \caption{\textbf{Right answer, wrong localization.} One or more models answer Yes
    but box another object, often a look-alike. Format as in \cref{fig:supp_examples_missed}.}
    \label{fig:supp_examples_wrongbox}
\end{figure*}

\begin{figure*}[p]
    \centering
    \includegraphics[width=\textwidth,height=0.88\textheight,keepaspectratio]{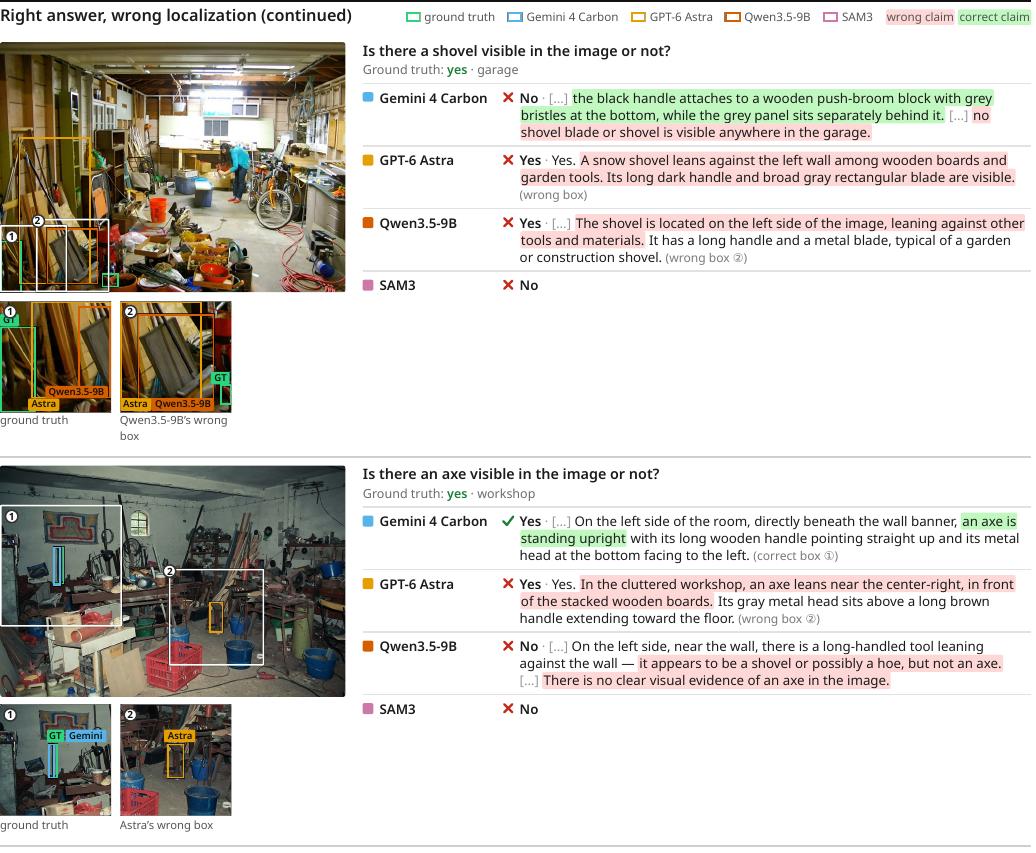}
    \caption{\textbf{Right answer, wrong localization} (continued from \cref{fig:supp_examples_wrongbox}).}
    \label{fig:supp_examples_wrongbox2}
\end{figure*}

\begin{figure*}[p]
    \centering
    \includegraphics[width=\textwidth,height=0.88\textheight,keepaspectratio]{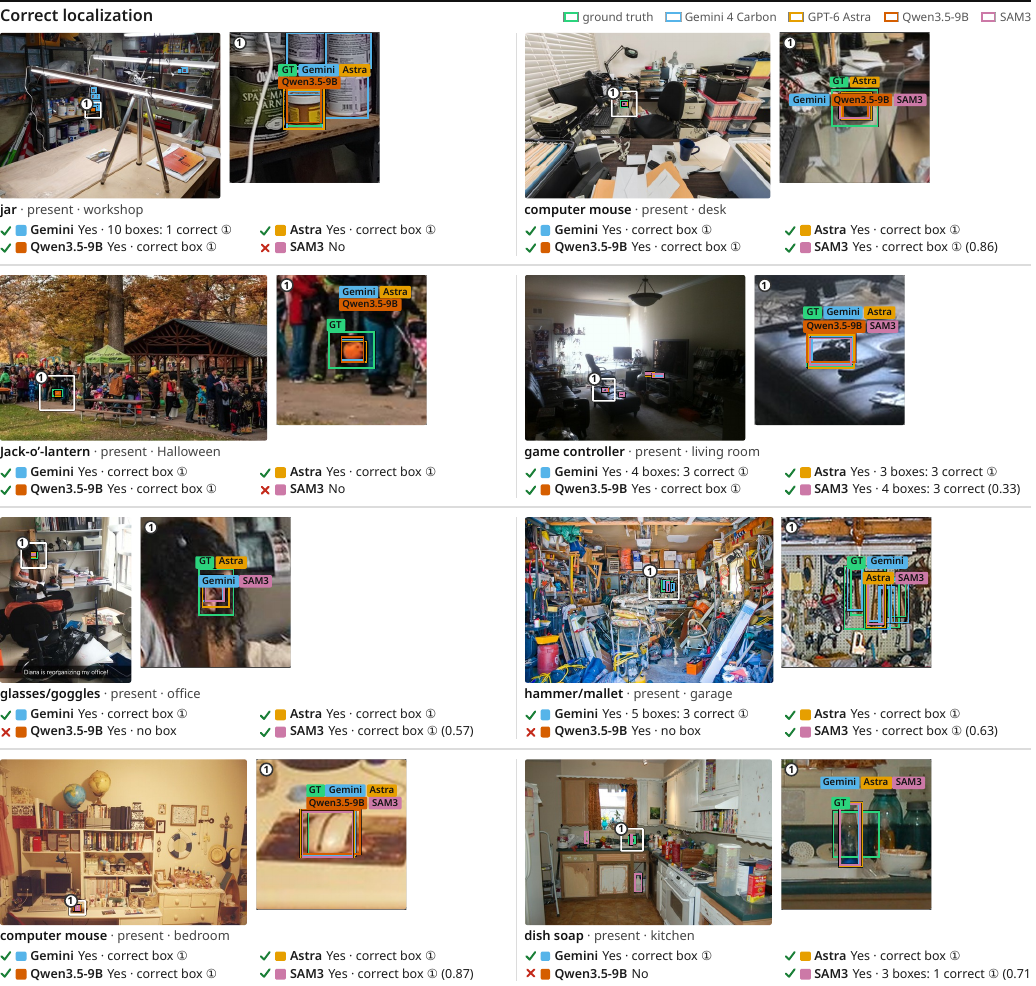}
    \caption{\textbf{Correct localization.} The smallest objects that at least three of
    the four models localize. Each section shows the photo, a close-up of the object (\textcircled{\scriptsize 1}), and one
    line per model in the format of \cref{fig:supp_examples_missed}; other numbers mark the boxes of models that miss.}
    \label{fig:supp_examples_success}
\end{figure*}

\begin{figure*}[p]
    \centering
    \includegraphics[width=\textwidth,height=0.88\textheight,keepaspectratio]{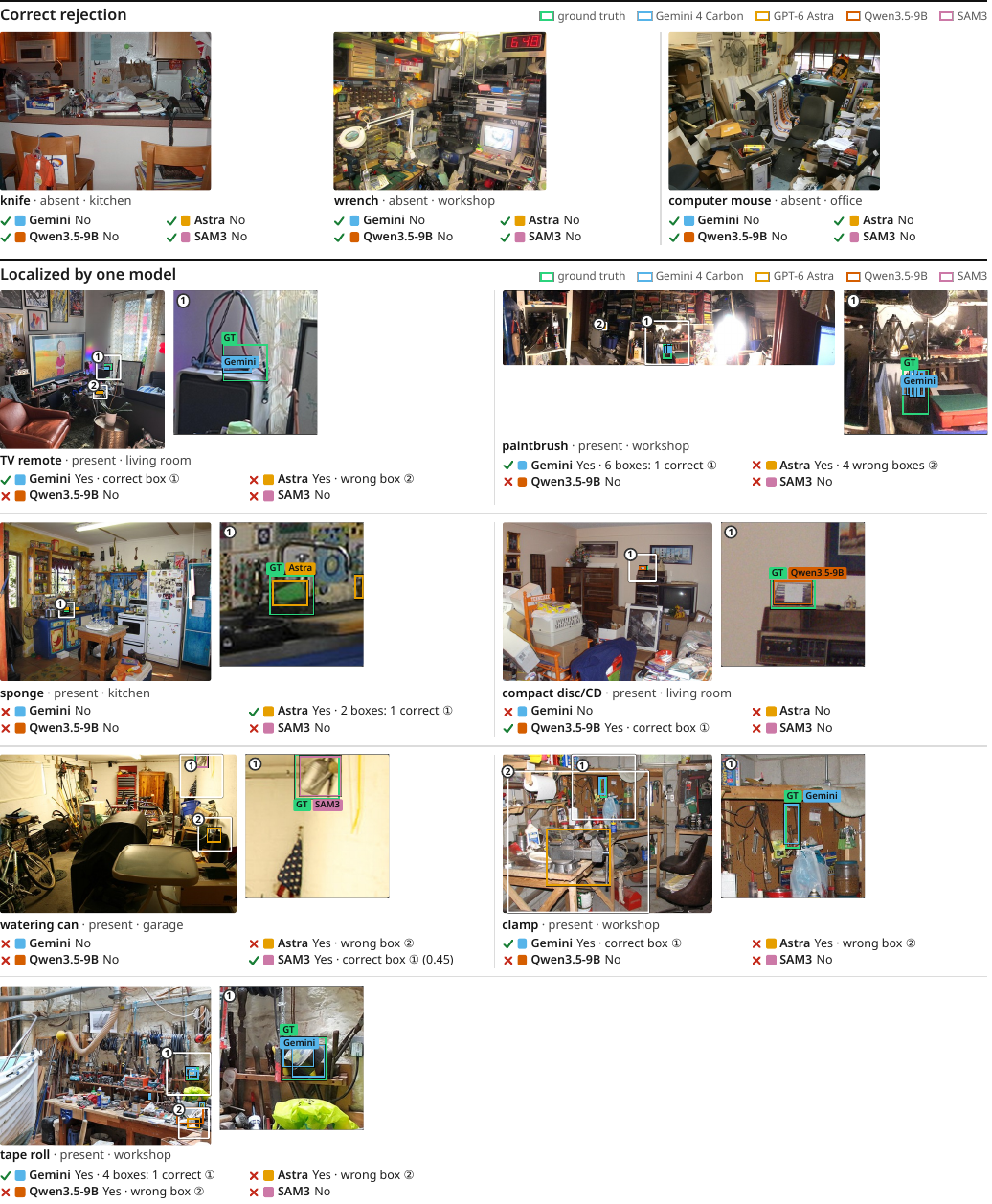}
    \caption{\textbf{Correct rejection} (top): absent objects that every model says
    are not there. \textbf{Localized by one model} (bottom). Format as in \cref{fig:supp_examples_success}.}
    \label{fig:supp_examples_onlyone}
\end{figure*}

\FloatBarrier

\end{document}